\documentclass[10pt,twocolumn,letterpaper]{article}

\usepackage[pagenumbers]{cvpr} 

\makeatletter
\renewcommand\paragraph{\@startsection{paragraph}{4}{\z@}{.5em \@plus .2em \@minus .1em}{-1em}{\normalfont\normalsize\bfseries}}
\makeatother

\usepackage{multirow}
\usepackage{tikz}  
\usepackage{fontawesome5}  

\definecolor{cvprblue}{rgb}{0.21,0.49,0.74}
\usepackage[pagebackref,breaklinks,colorlinks,allcolors=cvprblue]{hyperref}
\usepackage{etoc}  

\def\confName{CVPR}
\def\confYear{2027}

\title{LoopT\textsuperscript{3}: Looped Test-Time Training as a Neural Optimizer\\for Feed-forward 3DGS Reconstruction}

\author{
Xujie Song$^{1}$ \quad Haowei Sun$^{1}$ \quad Jun Gao$^{1}$ \\
Xintao Yan$^{2}$ \quad Jiawei Wang$^{1,*}$ \quad Henry X. Liu$^{1,*}$ \\[4pt]
$^{1}$University of Michigan \qquad $^{2}$The University of Hong Kong \\[2pt]
{\normalsize \faGithub\ \url{https://michigan-traffic-lab.github.io/LoopT3}}
}

\makeatletter
\iftoggle{cvprfinal}{\patchcmd{\@maketitle}{\vspace*{24pt}}{\vspace*{10pt}}{}{\PackageWarning{main}{Title spacing patch failed}}}{}
\makeatother

\begin{document}
\twocolumn[{%
\renewcommand\twocolumn[1][]{#1}%
\iftoggle{cvprfinal}{\vspace*{-54pt}}{}
\maketitle
\vspace{-12pt}
\begin{center}
\captionsetup{type=figure}
\begin{minipage}[c]{0.6\textwidth}
\centering
\raisebox{6pt}[\height][0pt]{\includegraphics[width=\linewidth]{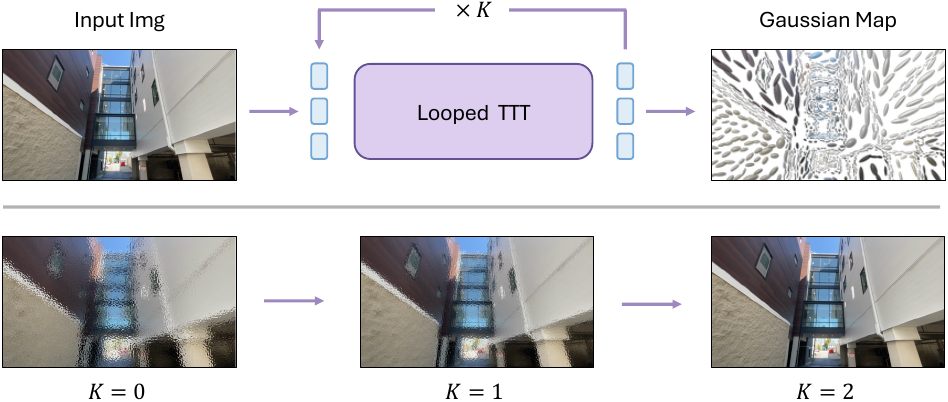}}
\end{minipage}\hfill
\begin{minipage}[c]{0.37\textwidth}
\centering
\includegraphics{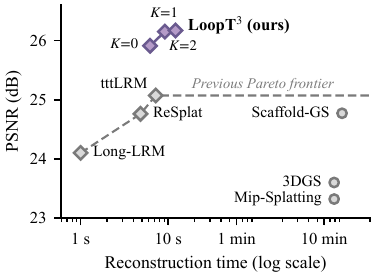}
\end{minipage}
\vspace{-4pt}
\captionof{figure}{\textbf{Left:} LoopT\textsuperscript{3} maps the input images to Gaussians and refines them by running its TTT network in a loop for $K$ steps. The renderings sharpen from $K\!=\!0$ to $K\!=\!2$. \textbf{Right:} PSNR versus reconstruction time on DL3DV-140 benchmark with 32 input views. Feed-forward methods are shown as diamonds and optimization-based methods as circles. The dashed line marks the previous Pareto frontier. LoopT\textsuperscript{3} lies above it and advances the frontier, reaching higher PSNR than previous methods at the same reconstruction time.}
\label{fig:psnr-time}
\end{center}
\vspace{6pt}
}]
\iftoggle{cvprfinal}{\begin{NoHyper}\renewcommand{\thefootnote}{*}\footnotetext{Corresponding authors.}\end{NoHyper}}{}
\begin{abstract}
Feed-forward 3D Gaussian Splatting (3DGS) methods reconstruct scenes within seconds, but they predict the Gaussians in a single pass without feedback. As a result, they fall behind optimization-based methods in reconstruction quality with long input sequences. To this end, we propose \textbf{LoopT\textsuperscript{3}}, a linear-time feed-forward 3DGS method that uses a looped test-time training (TTT) network as a neural optimizer to refine the Gaussians iteratively. In each loop, it feeds the residuals between its renderings and the input views back into the same network to correct the Gaussians. To improve the quality at extrapolated views, LoopT\textsuperscript{3} uses a unified optimization framework that treats views imagined by a video diffusion model as additional constraints and cross-checks them against the captured views. On DL3DV-140 and Tanks\&Temples with 16 to 64 input views, LoopT\textsuperscript{3} achieves the highest PSNR among all compared methods and outperforms the previous state-of-the-art linear-time method by up to 1.25\,dB. To the best of our knowledge, it is the first linear-time feed-forward 3DGS method that surpasses optimization-based methods in PSNR with 64 input views, while running over 30$\times$ faster. Adding the imagined views further improves PSNR at extrapolated views by up to 0.8\,dB, and the final renderings even surpass the images produced by the diffusion model alone.
\vspace{-12pt}
\end{abstract}
    
\section{Introduction}
\label{sec:intro}

Reconstructing a 3D scene from images and rendering it from novel viewpoints is a long-standing problem in computer vision, with applications in virtual reality~\cite{xu2023vrnerf} and simulation for autonomous driving~\cite{yang2023unisim,yan2024street,chen2025omnire,chen2026dggt}. 3D Gaussian Splatting (3DGS)~\cite{kerbl2023gaussian} is a popular representation that models a scene as millions of 3D Gaussians with center, scale, rotation, opacity, and color attributes. By projecting and blending the Gaussians onto the image plane, 3DGS renders photorealistic images in real time. Optimization-based methods~\cite{kerbl2023gaussian,yu2024mip,lu2024scaffold,huang20242dgs,kheradmand2024mcmc,chen2025omnire} fit the Gaussians of each scene by gradient descent on the rendering loss of the input views. They achieve high quality with dense views but take minutes to hours per scene. Feed-forward methods~\cite{charatan2024pixelsplat,chen2024mvsplat,zhang2024gslrm,xu2025depthsplat,ye2025noposplat,jiang2025anysplat,chen2026dggt} instead learn priors from large datasets and predict the Gaussians in a single forward pass within seconds.

However, scaling feed-forward methods to many input views is challenging because most of these methods exchange information across views with global attention~\cite{zhang2024gslrm,jiang2025anysplat,chen2026dggt}. Global attention relates each token to the tokens of all views, so its computational cost grows quadratically with the number of views. Long-LRM~\cite{ziwen2025longlrm} reduces this cost by mixing Mamba~\cite{gu2024mamba} layers with only a few attention layers. ZipMap~\cite{jin2026zipmap} and tttLRM~\cite{wang2026tttlrm} go further with test-time training (TTT) layers~\cite{sun2025ttt,zhang2026lact}, which compress all input views into fast weights in linear time. These models reconstruct a scene from tens of views within seconds, yet their renderings are still blurry in fine details. When the number of input views increases to 64, Long-LRM and tttLRM fall behind optimization-based methods~\cite{wang2026tttlrm}.

We argue that the reason for this gap is the single-pass inference of feed-forward methods, which do not check whether their prediction reproduces the input views and thus cannot correct their errors. Optimization-based methods instead render the current Gaussians at the input views, which is a fast and exact process, and use the rendering error as feedback to correct the Gaussians iteratively. Feeding this rendering error into feed-forward methods would combine their learned prior with feedback from the input views.

Learned optimization realizes this combination through update rules that are learned from data and take the current error as input. Such rules can outperform hand-designed ones~\cite{gregor2010learning,andrychowicz2016learning,adler2017solving,adler2018learned} and have also proven effective for view synthesis~\cite{flynn2019deepview,chen2024g3r}. Looped networks are a natural way to implement such rules, because they can emulate iterative algorithms by applying the same blocks repeatedly~\cite{dehghani2019universal,giannou2023looped,yang2024looped}. Following these ideas, we propose LoopT\textsuperscript{3}, a looped TTT network that works as a neural optimizer for feed-forward 3DGS reconstruction. Like an optimizer step, each loop renders the current Gaussians at the input views and feeds the residuals back into the same network to predict an update to these Gaussians. The TTT design keeps the loop efficient, because the network memorizes all input views in the fast weights only once and reuses these weights in every loop. The time and memory of LoopT\textsuperscript{3} therefore grow linearly with the number of views.

Furthermore, feedback from the input views cannot correct regions that these views barely observe, so renderings at novel views far from the inputs remain blurry. Video diffusion models~\cite{blattmann2023stable} learn priors of real-world scenes from large-scale videos and can restore such renderings with plausible details~\cite{liu2024enhancer,delutio2026artifixer}, but these details can be inconsistent with the captured views. We therefore provide a view that places feed-forward reconstruction models and video diffusion models in a unified optimization framework, where the restored views serve only as additional constraints. LoopT\textsuperscript{3} combines the imagination of the diffusion model with the captured views and cross-checks them in its loop. The diffusion model fills in regions that the captured views barely observe, while the captured views check what it imagines.

\textbf{Experimental results.}
We evaluate LoopT\textsuperscript{3} on DL3DV-140~\cite{ling2024dl3dv} and Tanks\&Temples~\cite{knapitsch2017tanks} datasets with 16 to 64 input views. It achieves the highest PSNR among all compared methods and outperforms the state-of-the-art linear-time model by up to 1.25\,dB. Most notably, LoopT\textsuperscript{3} surpasses all optimization-based methods in PSNR with 64 views on both datasets. To the best of our knowledge, LoopT\textsuperscript{3} is the first linear-time feed-forward 3DGS method that surpasses optimization-based methods in PSNR with long input views, and meanwhile it is also over 30$\times$ faster. Adding restored views as additional constraints further improves the PSNR by up to 0.8\,dB, and the resulting renderings surpass the diffusion-restored images themselves.

\textbf{Technical contributions.}
The contribution is threefold:
\begin{itemize}
\item We propose LoopT\textsuperscript{3}, a linear-time feed-forward 3DGS method with state-of-the-art reconstruction quality. It is the first such method that surpasses optimization-based methods in PSNR with long input views.
\item We design a looped TTT network with residual feedback to turn a feed-forward model into a neural optimizer that iteratively refines the Gaussians to fit the input views.
\item We provide a unified optimization framework for feed-forward reconstruction and video diffusion models, in which LoopT\textsuperscript{3} treats restored views as additional constraints and cross-checks them against the captured views.
\end{itemize}

\section{Related Work}
\label{sec:related}

\paragraph{Optimization-based reconstruction.}
Classical pipelines recover camera poses and geometry with structure-from-motion and multi-view stereo~\cite{schoenberger2016sfm,schoenberger2016mvs}. NeRF~\cite{mildenhall2020nerf} and its variants~\cite{barron2022mipnerf360,barron2023zipnerf,fridovichkeil2022plenoxels,mueller2022instant} optimize a radiance field until its renderings match the input views. 3DGS~\cite{kerbl2023gaussian} replaces the radiance field with explicit Gaussians by per-scene optimization and reaches comparable quality while rendering in real time. Follow-up works make 3DGS alias-free~\cite{yu2024mip}, organize Gaussians with anchors~\cite{lu2024scaffold}, improve its densification~\cite{kheradmand2024mcmc} and geometry~\cite{huang20242dgs}, and extend it to dynamic urban scenes~\cite{yan2024street,chen2025omnire}. These methods are accurate with dense views but take minutes to hours per scene.

\paragraph{Feed-forward reconstruction.}
Feed-forward methods learn priors from large datasets and reconstruct a scene in a single forward pass~\cite{yu2021pixelnerf}. MVSplat~\cite{chen2024mvsplat}, pixelSplat~\cite{charatan2024pixelsplat} and DepthSplat~\cite{xu2025depthsplat} predict pixel-aligned Gaussians from a few views, and GS-LRM~\cite{zhang2024gslrm} scales this approach with a large reconstruction model~\cite{hong2024lrm}. NoPoSplat~\cite{ye2025noposplat} and AnySplat~\cite{jiang2025anysplat} reconstruct scenes from unposed images, and DGGT~\cite{chen2026dggt} reconstructs dynamic driving scenes. Feed-forward geometry models~\cite{wang2024dust3r,wang2025vggt,wang2026pi3} regress point maps and cameras from images. Most of these models exchange information across views with attention, whose computational cost grows quadratically with the number of views. Long-LRM~\cite{ziwen2025longlrm} reduces this cost by mixing Mamba layers with a few attention layers, and VGGT-$\Omega$~\cite{wang2026vggtomega} exchanges information across frames through a small set of scene tokens. ZipMap~\cite{jin2026zipmap}, TTT3R~\cite{chen2026ttt3r} and tttLRM~\cite{wang2026tttlrm} build on test-time training and scale linearly. Yet all these models predict the result in a single pass. LoopT\textsuperscript{3} instead loops a TTT network with residual feedback to refine its prediction.

\paragraph{Test-time training and looped networks.}
Linear attention~\cite{katharopoulos2020transformers,schlag2021linear} and state-space models~\cite{gu2024mamba} avoid the quadratic cost of attention by compressing the context into a fixed-size state. TTT~\cite{sun2025ttt} makes this state the fast weights of a small network and updates them at test time by gradient steps on a self-supervised objective. LaCT~\cite{zhang2026lact} scales TTT with large chunks and Muon~\cite{jordan2024muon} updates. Looped transformers~\cite{giannou2023looped,yang2024looped, dehghani2019universal} apply the same blocks repeatedly, increasing their effective depth without adding parameters and emulating iterative algorithms. Deep equilibrium models~\cite{bai2019deep} take this to the limit and solve directly for the fixed point of a weight-tied layer. LoopT\textsuperscript{3} combines the two ideas by updating the fast weights once from the input views and reusing these weights in every refinement loop.

\paragraph{Learned optimization.}
Learning to optimize~\cite{andrychowicz2016learning} trains a network on similar problems to predict each update, and it outperforms hand-designed optimizers such as gradient descent. Unrolled networks learn the steps of iterative solvers for sparse coding~\cite{gregor2010learning} and tomography~\cite{adler2017solving,adler2018learned}. Iterative error feedback~\cite{carreira2016human} and RAFT~\cite{teed2020raft} refine pose and flow estimates by repeatedly feeding the current estimate back into the network. For view synthesis, DeepView~\cite{flynn2019deepview} and G3R~\cite{chen2024g3r} apply learned gradient descent to multiplane images and 3D Gaussians, respectively. \iftoggle{cvprfinal}{iLRM~\cite{kang2026ilrm} refines a compact set of Gaussians through stacked update layers that attend to the input views. GIFSplat~\cite{chen2026gifsplat} updates the Gaussians in a few forward steps with feature differences between their renderings and the input views, aided by a diffusion prior. }{}ReSplat~\cite{xu2026resplat} instead feeds the rendering errors into a recurrent network, whose global attention over all views makes its computational cost grow quadratically with the number of views. LoopT\textsuperscript{3} makes this feedback scale to long inputs at linear cost. It memorizes the input views only once in the fast weights and reuses these weights in every loop.

\paragraph{Diffusion priors for reconstruction.}
Since reconstruction degrades in regions that few views observe, recent works fill these regions with diffusion models~\cite{wu2024reconfusion,gao2024cat3d}. ReconX~\cite{liu2024reconx} generates a video from sparse views with a video diffusion model and fits 3DGS to its frames. 3DGS-Enhancer~\cite{liu2024enhancer}, Difix3D+~\cite{wu2025difix3d} and ArtiFixer~\cite{delutio2026artifixer} restore the renderings at novel views and use them as pseudo ground truth. Wonderland~\cite{liang2025wonderland} and Lyra~\cite{bahmani2026lyra} decode 3DGS from the latents of video diffusion models and generate scenes from a single image. These methods either see one or a few images and let the diffusion model imagine most of the scene, or trust restored views as ground truth. LoopT\textsuperscript{3} instead starts from many captured views and treats restored views only as additional constraints, which it cross-checks against the captured views in its loop.

\section{Method}
\label{sec:method}

\subsection{Reconstruction as Optimization}
\label{sec:formulation}
\begin{figure}[htbp]
    \centering
    \includegraphics[width=\linewidth]{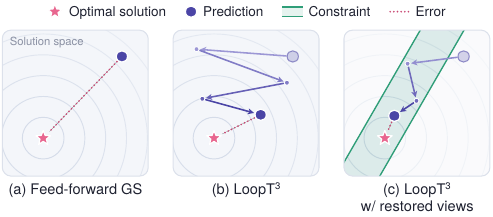}
    \caption{\textbf{Single-pass prediction versus looped refinement.} (a) A feed-forward 3DGS model predicts the solution in a single pass and leaves a large error to the optimum. (b) LoopT\textsuperscript{3} iteratively refines its prediction and moves closer to the optimum. (c) Restored views add constraints that narrow the feasible region, guiding LoopT\textsuperscript{3} even closer to the optimal solution.}
    \label{fig:solution-path}
\end{figure}

Given $V$ input images $I_v$ with camera poses $P_v$, the input $\mathcal{I}=\{(I_v,P_v)\}_{v=1}^{V}$, 3DGS reconstruction solves for a set of Gaussians $\mathcal{G}=\{(\boldsymbol{\mu}_i,\mathbf{s}_i,\boldsymbol{\omega}_i,\alpha_i,\mathbf{c}_i)\}_{i=1}^{N}$ with centers $\boldsymbol{\mu}_i$, scales $\mathbf{s}_i$, rotations $\boldsymbol{\omega}_i$, opacities $\alpha_i$, and colors $\mathbf{c}_i$. These parameters are the optimization variables. Ideally, the reconstruction should be as close as possible to the true scene $\mathcal{S}$ while staying plausible:
\begin{equation}
    \min_{\mathcal{G}}\;\; d(\mathcal{G},\mathcal{S})+\Omega(\mathcal{G}),
    \label{eq:ideal}
\end{equation}
where $d$ measures the gap between the two scenes and $\Omega$ is a prior on the Gaussians, \eg, sparse opacities and compact scales. Its solution $\mathcal{G}^\star$ is the optimum in \cref{fig:solution-path}. The true scene $\mathcal{S}$ is unknown, so the gap can only be measured by comparing the renderings of $\mathcal{G}$ with the input views $I_v$. Treating the input views as constraints turns \cref{eq:ideal} into
\begin{equation}
    \begin{aligned}
        \min_{\mathcal{G}}\;\;& \Omega(\mathcal{G})\\
        \text{s.t.}\;\;& \ell\big(\mathcal{R}(\mathcal{G},P_v),\,I_v\big)\le\epsilon,\quad v=1,\dots,V,
    \end{aligned}
    \label{eq:problem}
\end{equation}
where $\mathcal{R}$ is the Gaussian rasterizer, $\ell$ is a photometric loss, and the threshold $\epsilon$ tolerates image noise and effects that the Gaussians cannot model. With sparse inputs, the problem becomes under-constrained because many Gaussian sets satisfy the constraints and form a large feasible region.

\paragraph{Feed-forward GS.}
To solve the optimization problem (\ref{eq:problem}), a feed-forward 3DGS model learns a solver $F_\theta$, with the prior $\Omega$ implicitly learned from training scenes, and predicts the solution in a single step,
\begin{equation}
    \mathcal{G}=F_\theta(\mathcal{I}).
    \label{eq:feedforward}
\end{equation}
Without checking how well its prediction satisfies the constraints, such a model leaves a large error to the optimum $\mathcal{G}^\star$, as shown in \cref{fig:solution-path} (a).

\begin{figure*}[t]
    \centering
    \includegraphics[width=\textwidth,trim=68.48 217.66 79.64 154.01,clip]{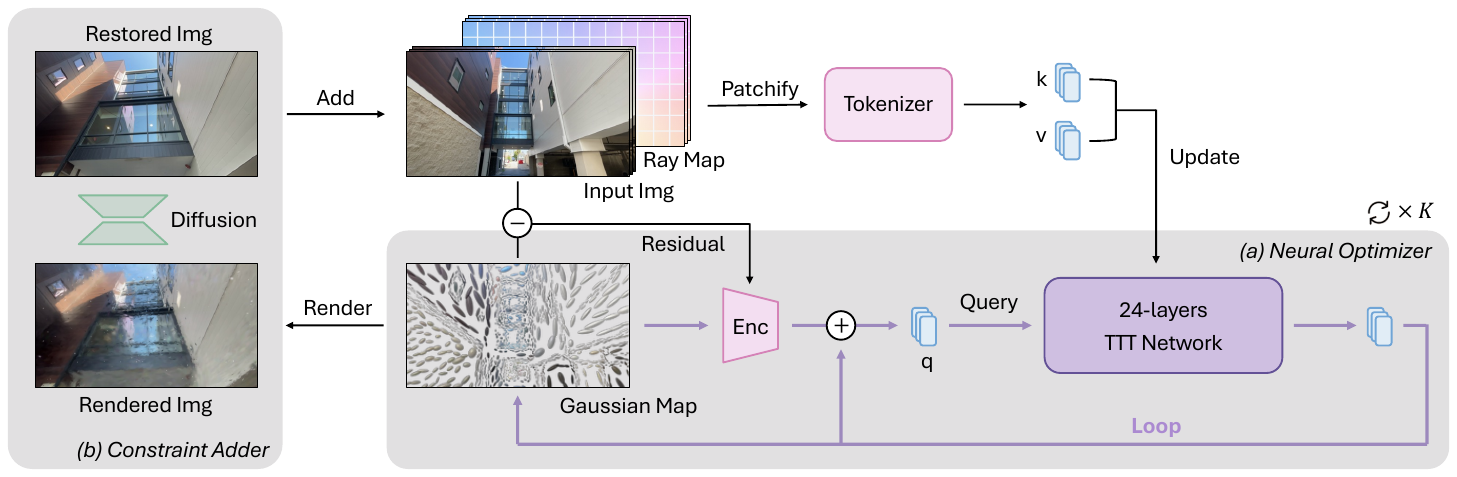}
    \caption{\textbf{Overview of LoopT\textsuperscript{3}.} (a) Neural optimizer: input images and their ray maps are patchified into tokens, whose keys and values update the fast weights of the 24 TTT layers once. In every loop, $\mathrm{Enc}$ encodes the Gaussian map, the input views and the residual between each input view and its rendering. The result is added to the output tokens of the previous loop to form the queries. A decoder maps the new output tokens to an update of the Gaussian map. (b) Constraint adder: blurry renderings of the Gaussian map at extrapolated poses are restored by a diffusion model and added to the input images as extra views that serve as additional constraints.}
    \label{fig:structure}
\end{figure*}

\paragraph{LoopT\textsuperscript{3}.}
In our method, we turn $F_\theta$ into an iterative neural optimizer that reuses the same network at every step. Starting from the initial solution $\mathcal{G}^{(0)}=F_\theta(\mathcal{I})$, each step reads the constraint violation, \ie, the residual $\mathbf{r}_v^{(k)}$ between $I_v$ and the rendering of $\mathcal{G}^{(k)}$ at $P_v$, and updates the Gaussians for $k=0,\dots,K-1$:
\begin{equation}
    \mathcal{G}^{(k+1)}=F_\theta\big(\mathcal{I},\,\mathcal{G}^{(k)},\,\{\mathbf{r}_v^{(k)}\}_{v=1}^{V}\big),
    \label{eq:loop}
\end{equation}
where $k$ is the loop index.
This iterative process moves the solution $\mathcal{G}^{(k)}$ closer to the optimum $\mathcal{G}^\star$ by refining the Gaussians to satisfy the constraints, as shown in \cref{fig:solution-path} (b).

\paragraph{Restored views as constraints.}
We render $\mathcal{G}^{(K)}$ at $U$ novel poses $\tilde{P}_u$ and obtain the blurry renderings.
Then, we restore the renderings with a diffusion model $\mathcal{D}$ that also sees the input views to obtain the restored renderings $\tilde{I}_u=\mathcal{D}\big(\mathcal{R}(\mathcal{G}^{(K)},\tilde{P}_u),\,\mathcal{I}\big)$.
These restored views provide additional information of the scene that the original input views do not capture based on the pretrained knowledge in the diffusion model $\mathcal{D}$.
To use the additional information, we add them as extra views and append the constraints
\begin{equation}
    \ell\big(\mathcal{R}(\mathcal{G},\tilde{P}_u),\,\tilde{I}_u\big)\le\epsilon,\quad u=1,\dots,U,
    \label{eq:restored}
\end{equation}
to the problem (\ref{eq:problem}).
These additional constraints narrow the feasible region and guide LoopT\textsuperscript{3} closer to the optimum $\mathcal{G}^\star$,
as shown in \cref{fig:solution-path} (c).

\subsection{Looped TTT Network}
\label{sec:network}

\begin{figure}[htbp]
    \centering
    \includegraphics[width=\linewidth]{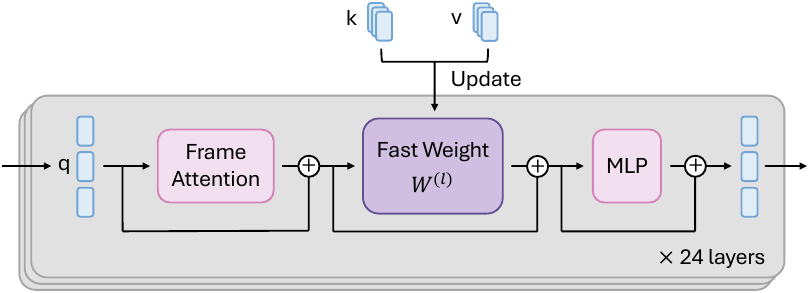}
    \caption{\textbf{Structure of a TTT layer.} In each of the 24 layers, the projected keys and values update the fast weights $W^{(l)}$. The queries pass through frame attention within each view, a fast-weight query and an MLP, each with a skip connection.}
    \label{fig:layer}
    \vspace{-0.1cm}
\end{figure}

We instantiate $F_\theta$ in \cref{eq:loop} with a 24-layer looped test-time-training (TTT) network $\Phi$,
as shown in \cref{fig:structure} and \cref{fig:layer}.
Its fast weights memorize the scene from all input views, and its queries read them.

\paragraph{Tokenization.}
We describe each pixel $\mathbf{p}$ of view $v$ by its color and the ray from the camera center $\mathbf{o}_v$ through the pixel, with unit direction $\mathbf{d}_v(\mathbf{p})$. Each image is patchified into $8\times8$ patches, and the 12-channel map $\mathbf{X}_v$ in each patch is tokenized into an input token $\mathbf{x}_t$ by a linear layer,
\begin{equation}
\begin{aligned}
    \mathbf{X}_v(\mathbf{p})&=\big[\mathbf{o}_v,\ \mathbf{d}_v(\mathbf{p}),\ \mathbf{o}_v\times\mathbf{d}_v(\mathbf{p}),\ 2I_v(\mathbf{p})-1\big],\\
    \mathbf{x}_t&=\mathrm{Tokenizer}\big(\mathrm{patch}_t(\mathbf{X}_v)\big),
\end{aligned}
\label{eq:tokenize}
\end{equation}
where $\mathbf{d}_v(\mathbf{p})$ and $\mathbf{o}_v\times\mathbf{d}_v(\mathbf{p})$ form the Pl\"{u}cker coordinates~\cite{sitzmann2021light} of the ray. All $V$ views give $T$ input tokens $\{\mathbf{x}_t\}_{t=1}^{T}$. Without positional encoding, the rays carry all geometric information and the input views form an unordered set.
In each TTT layer, every token $\mathbf{x}_t$ is later projected into a key $\mathbf{k}_t$ and a value $\mathbf{v}_t$ for updating the fast weights, and a query $\mathbf{q}_t$ for reading the updated weights.

\paragraph{TTT layer.}
As shown in \cref{fig:layer}, each layer $\Phi_l$ applies frame attention, a fast-weight layer and an MLP in turn. The frame attention only attends to tokens of the same view, so its cost grows linearly rather than quadratically with the number of views. As in LaCT~\cite{zhang2026lact}, the fast weights $W=\{W_1,W_2,W_3\}$ form a SwiGLU network~\cite{shazeer2020glu}
\begin{equation}
    f_W(\mathbf{x})=W_2\big[\mathrm{SiLU}(W_1\mathbf{x})\circ(W_3\mathbf{x})\big].
    \label{eq:fastweight}
\end{equation}
The keys and values of all input tokens define an update loss that trains $f_W$ to map each key to its value,
\begin{equation}
    \mathcal{L}_{\mathrm{update}}(W)=-\textstyle\sum_{t=1}^{T}\eta_t\,f_W(\mathbf{k}_t)^{\top}\mathbf{v}_t,
    \label{eq:update-loss}
\end{equation}
where $\eta_t$ is a per-token learning rate predicted from the token. One gradient step on $\mathcal{L}_{\mathrm{update}}$ from the learned initialization $\bar{W}^{(l)}$ stores all input tokens in $W^{(l)}$. The step is orthogonalized as in Muon~\cite{jordan2024muon}, and each row of the result is rescaled to its initial norm,
\begin{equation}
\begin{aligned}
    \Delta^{(l)}&=\mathrm{NewtonSchulz}\big(\nabla_W\mathcal{L}_{\mathrm{update}}(\bar{W}^{(l)})\big),\\
    W^{(l)}&=\|\bar{W}^{(l)}\|\,\frac{\bar{W}^{(l)}-\Delta^{(l)}}{\|\bar{W}^{(l)}-\Delta^{(l)}\|}.
\end{aligned}
\label{eq:update}
\end{equation}
Each query then reads the updated weights as $f_{W^{(l)}}(\mathbf{q}_t)$. Information is exchanged across views only through the fast weights, and both their update and read also scale linearly with the number of views.

\subsection{Solving with \texorpdfstring{LoopT\textsuperscript{3}}{LoopT3}}
\label{sec:solver}

To solve problem (\ref{eq:problem}), we use the looped TTT network as a neural optimizer and the diffusion model as a constraint adder. In each loop, a query carries per-view information and the residual, which measures how much the constraints are violated. The query reads cross-view information from the fast weights to correct the Gaussians of its view.

\paragraph{Neural optimizer.}
As shown in \cref{fig:structure} (a), the neural optimizer predicts the Gaussians and refines them in $K$ loops. The first pass runs the TTT network $\Phi$ on the input tokens and obtains the output tokens $\mathbf{h}^{(0)}$. A linear decoder maps each output token to one Gaussian per pixel of its $8\times8$ patch, which gives the initial Gaussians $\mathcal{G}^{(0)}$. Each of the Gaussian centers lies at a predicted depth along the pixel ray plus a free 3D offset, so it can later move off the ray.

Each loop first checks every input view against the other views. Since the pixel-aligned Gaussians of a view can reproduce that view almost perfectly, we render view $v$ only from the Gaussians $\mathcal{G}^{(k)}_{\setminus v}$ predicted by the other views. The residual $\mathbf{r}_v^{(k)}=I_v-\mathcal{R}(\mathcal{G}^{(k)}_{\setminus v},P_v)$ thus shows how well the other views explain $I_v$. We also compute the accumulated opacity $\mathbf{a}_v^{(k)}$ of this rendering. A value close to zero indicates that the pixel is not covered by the Gaussians of the other views. From $\mathbf{h}^{(0)}$ and $\mathcal{G}^{(0)}$, each loop computes
\begin{equation}
\begin{aligned}
    \mathbf{h}^{(k+1)}&=\Phi\big(\mathbf{h}^{(k)}+\mathrm{Enc}(\mathcal{G}^{(k)},\mathbf{r}^{(k)},\mathbf{a}^{(k)}, \mathbf{X})\big),\\
    \mathcal{G}^{(k+1)}&=\mathcal{G}^{(k)}+\tfrac{1}{K}\,\mathrm{Dec}\big(\mathbf{h}^{(k+1)}\big),
\end{aligned}
\label{eq:refine}
\end{equation}
where $\mathbf{X}$, $\mathbf{r}^{(k)}$ and $\mathbf{a}^{(k)}$ stack all views. \Cref{eq:refine} is the concrete form of the update in \cref{eq:loop}. Like $\mathrm{Tokenizer}$ in \cref{eq:tokenize}, the encoder $\mathrm{Enc}$ concatenates its inputs at each pixel and linearly maps each $8\times8$ patch to a token.

The $K$ loops share the same layers of $\Phi$. To let these layers take a different step in each loop, a small MLP maps the loop index $k$ to channel-wise gates. The gates scale the outputs of the frame attention, the fast-weight query and the MLP in every layer. Since the input tokens do not depend on $\mathcal{G}$, the fast weights are computed once and reused in all $K$ loops. Each loop only renders the residuals and runs $\Phi$ again, which reads these fast weights. Rendering the residuals is the only step whose cost grows faster than linearly. Thanks to fast Gaussian rasterization, this step does not dominate. With 64 views and $K\!=\!2$, this residual rendering takes only 9\% of the inference time, so the total time still grows linearly. The network solves two nested problems, where the fast-weight update fits $f_W$ to the input views and the loop refines the Gaussians toward the optimum.

\paragraph{Constraint adder.}
As shown in \cref{fig:structure} (b), we use the video diffusion model ArtiFixer~\cite{delutio2026artifixer} as $\mathcal{D}$, which is conditioned on all input images. The restored renderings $\tilde{I}_u$ are added to the inputs as extra views with poses $\tilde{P}_u$, and LoopT\textsuperscript{3} reconstructs the scene again from all $V+U$ views without retraining. Every TTT layer recomputes its fast weights from the learned initialization $\bar{W}^{(l)}$ with all views, so the fast weights memorize the restored views as well. Each restored view also yields its own Gaussians and gives a residual in every loop, so the loop cross-checks the restored views against the captured views.

\subsection{Training Objective}
\label{sec:training}

We train LoopT\textsuperscript{3} by supervising the renderings of every state $\mathcal{G}^{(0)},\dots,\mathcal{G}^{(K)}$ at a set of target views $\mathcal{T}$. For each training scene, $\mathcal{T}$ contains 8 input views and 24 novel views from the same video, so the loss covers both the fit to the inputs and the quality at unseen poses. Each state is supervised by the mean squared error and SSIM~\cite{wang2004ssim} between its renderings $\hat{I}^{(k)}$ and the target images $I$,
\begin{equation}
    \mathcal{L}^{(k)}=\mathrm{MSE}\big(\hat{I}^{(k)},I\big)+\lambda_{\mathrm{s}}\big(1-\mathrm{SSIM}(\hat{I}^{(k)},I)\big).
    \label{eq:state-loss}
\end{equation}
The total loss weights later states more and adds a perceptual loss and an opacity penalty on the final state,
\begin{equation}
    \mathcal{L}=\sum_{k=0}^{K}w_k\,\mathcal{L}^{(k)}+\lambda_{\mathrm{p}}\,\mathcal{L}_{\mathrm{LPIPS}}^{(K)}+\frac{\lambda_{\mathrm{o}}}{N}\sum_{i=1}^{N}\alpha_i^{(K)},
    \label{eq:loss}
\end{equation}
where $w_k\propto0.8^{K-k}$ are normalized to sum to one, $\mathcal{L}_{\mathrm{LPIPS}}^{(K)}$ is the LPIPS distance~\cite{zhang2018lpips} of the final renderings, and $\lambda_{\mathrm{s}}=\lambda_{\mathrm{p}}=\lambda_{\mathrm{o}}=0.01$. The opacity penalty is an explicit form of the sparsity prior $\Omega$ in \cref{eq:ideal}. Gradients flow through all loops and the fast-weight update, but not through the residuals, which we treat as constants. We initialize the TTT network and the decoder from a pretrained tttLRM~\cite{wang2026tttlrm} and zero-initialize all new output layers, so training starts exactly from its prediction. We use $K\!=\!2$ loops in both training and inference.

\section{Experiments}

We train LoopT\textsuperscript{3} on DL3DV-10K~\cite{ling2024dl3dv}, a large-scale dataset of over 10K real-world videos that cover diverse indoor and outdoor scenes. We use 10,303 of its scenes and exclude all scenes of DL3DV-140, a held-out set that provides a fair benchmark for all methods. \Cref{sec:suppl-data} describes both datasets. Starting from the pretrained tttLRM~\cite{wang2026tttlrm}, training takes about 7 days on 8 NVIDIA H100 GPUs. \Cref{sec:suppl-training} gives the implementation details and hyperparameters.

\subsection{Reconstruction Quality Comparison}
\label{sec:exp-quality}

We evaluate LoopT\textsuperscript{3} on the 140 test scenes of DL3DV-140~\cite{ling2024dl3dv} at $536\times960$ resolution. The experimental setting is exactly the same as in Long-LRM~\cite{ziwen2025longlrm} and tttLRM~\cite{wang2026tttlrm}, which use the input views released by Long-LRM for 16, 32 and 64 views and test on every eighth frame of each scene. We compare with the optimization-based methods 3DGS~\cite{kerbl2023gaussian}, Mip-Splatting~\cite{yu2024mip} and Scaffold-GS~\cite{lu2024scaffold}, and with the feed-forward methods Long-LRM, ReSplat~\cite{xu2026resplat} and tttLRM~\cite{wang2026tttlrm}. As shown in the DL3DV-140 columns of \cref{tab:scene}, LoopT\textsuperscript{3} achieves the best PSNR and SSIM with every number of input views and outperforms the previous state-of-the-art method tttLRM by 0.93 to 1.25\,dB in PSNR. With 64 views, it is the only feed-forward method that surpasses all optimization-based methods in PSNR, while being over 30$\times$ faster. ReSplat cannot complete the 64-view evaluation on DL3DV-140. Its time and memory grow quadratically with the number of views, and it runs out of GPU memory on 8 of the 140 scenes. \Cref{fig:psnr-time} shows that LoopT\textsuperscript{3} lies above the previous Pareto frontier of quality and time, and the top two rows of \cref{fig:qualitative} show that it recovers details that the baselines blur. These results show that LoopT\textsuperscript{3} outperforms both feed-forward and optimization-based methods in PSNR and SSIM, while running over 30$\times$ faster than optimization-based methods.

\begin{table}[htbp]
\centering
\scriptsize
\setlength{\tabcolsep}{1.65pt}
\renewcommand{\arraystretch}{1.2}
\caption{\textbf{Results on DL3DV-140 and Tanks\&Temples datasets.} Tanks\&Temples is a zero-shot test, since all the feed-forward methods are not trained on it. With 64 views, LoopT\textsuperscript{3} is the only feed-forward method that surpasses all optimization-based methods in PSNR on both datasets. Both LoopT\textsuperscript{3} and ReSplat~\cite{xu2026resplat} use $K\!=\!2$ refinement steps.}
\vspace{-10pt}
\begin{tabular}{ccccccccc}
\toprule
\multirow{2}{*}{\textbf{Views}} & \multirow{2}{*}{\textbf{Method}} & \multirow{2}{*}{\textbf{Time}$\downarrow$} &
\multicolumn{3}{c}{\textbf{DL3DV-140}} & \multicolumn{3}{c}{\textbf{Tanks\&Temples}} \\
\cmidrule(lr){4-6}\cmidrule(lr){7-9}
& & & PSNR$\uparrow$ & SSIM$\uparrow$ & LPIPS$\downarrow$ & PSNR$\uparrow$ & SSIM$\uparrow$ & LPIPS$\downarrow$ \\
\cmidrule{1-1}\cmidrule(lr){2-9}
\multirow{7}{*}{16}
& 3DGS & 13m & 21.20 & 0.708 & 0.264 & 16.76 & 0.598 & 0.334 \\
& Mip-Splatting & 13m & 20.88 & 0.712 & 0.274 & 16.82 & 0.616 & 0.332 \\
& Scaffold-GS & 16m & 22.13 & 0.738 & 0.250 & 17.02 & 0.634 & \textbf{0.321} \\
\cmidrule(lr){2-9}
& Long-LRM & \textbf{0.4s} & 22.66 & 0.740 & 0.292 & 17.51 & 0.555 & 0.408 \\
& ReSplat & 1.7s & 23.51 & 0.766 & 0.284 & 18.42 & 0.631 & 0.382 \\
& tttLRM & 3.6s & 23.60 & 0.784 & 0.255 & 18.15 & 0.613 & 0.360 \\
& LoopT\textsuperscript{3} (ours) & 5.9s & \textbf{24.53} & \textbf{0.810} & \textbf{0.232} & \textbf{18.74} & \textbf{0.648} & 0.336 \\
\toprule
\multirow{7}{*}{32}
& 3DGS & 13m & 23.60 & 0.779 & 0.213 & 18.10 & 0.688 & 0.269 \\
& Mip-Splatting & 13m & 23.32 & 0.784 & 0.217 & 18.39 & 0.700 & \textbf{0.262} \\
& Scaffold-GS & 16m & 24.77 & 0.805 & 0.205 & 18.41 & 0.691 & 0.290 \\
\cmidrule(lr){2-9}
& Long-LRM & \textbf{1.0s} & 24.10 & 0.783 & 0.254 & 18.38 & 0.601 & 0.363 \\
& ReSplat & 4.8s & 24.76 & 0.801 & 0.246 & 19.74 & 0.700 & 0.310 \\
& tttLRM & 7.2s & 25.07 & 0.822 & 0.215 & 19.22 & 0.662 & 0.305 \\
& LoopT\textsuperscript{3} (ours) & 12.1s & \textbf{26.17} & \textbf{0.848} & \textbf{0.195} & \textbf{19.93} & \textbf{0.711} & 0.279 \\
\toprule
\multirow{7}{*}{64}
& 3DGS & 13m & 26.55 & 0.852 & \textbf{0.164} & 20.78 & \textbf{0.778} & \textbf{0.205} \\
& Mip-Splatting & 13m & 26.29 & 0.850 & 0.166 & 20.08 & 0.759 & 0.220 \\
& Scaffold-GS & 16m & 27.07 & 0.857 & 0.173 & 20.96 & 0.768 & 0.240 \\
\cmidrule(lr){2-9}
& Long-LRM & \textbf{3.7s} & 24.63 & 0.799 & 0.243 & 19.11 & 0.627 & 0.346 \\
& ReSplat & 16.0s & \multicolumn{3}{c}{Out of GPU memory} & 20.66 & 0.733 & 0.276 \\
& tttLRM & 14.8s & 25.95 & 0.844 & 0.195 & 20.31 & 0.700 & 0.274 \\
& LoopT\textsuperscript{3} (ours) & 25.1s & \textbf{27.20} & \textbf{0.871} & 0.172 & \textbf{21.08} & 0.744 & 0.246 \\
\bottomrule
\end{tabular}
\label{tab:scene}
\vspace{-0.1cm}
\end{table}

\subsection{Zero-Shot Generalization}
\label{sec:exp-zeroshot}

\begin{figure*}[t]
\centering
\setlength{\tabcolsep}{1pt}
\newcommand{\qwidth}{0.1955\linewidth}
\newcommand{\redcircle}[4]{\draw[red!80!black, line width=1pt] ({#1-#3},{#2-#4}) rectangle ({#1+#3},{#2+#4});}
\newcommand{\glasscircle}{\redcircle{0.36}{0.46}{0.16}{0.23}}
\newcommand{\chaircircle}{\redcircle{0.51}{0.205}{0.16}{0.195}}
\newcommand{\atmcircle}{\redcircle{0.758}{0.322}{0.087}{0.270}}
\newcommand{\tablecircle}{\redcircle{0.525}{0.208}{0.169}{0.145}}
\newcommand{\leftwindowcircle}{\redcircle{0.105}{0.50}{0.10}{0.46}}
\newcommand{\truckcircle}{\redcircle{0.24}{0.40}{0.20}{0.16}}
\newcommand{\tirecircle}{\redcircle{0.525}{0.27}{0.065}{0.16}}
\newcommand{\reartirecircle}{\redcircle{0.395}{0.27}{0.105}{0.165}}
\newcommand{\groundcircle}{\redcircle{0.13}{0.165}{0.13}{0.16}}
\newcommand{\qimg}[3][]{\begin{tikzpicture}
  \node[anchor=south west, inner sep=0] (img) {\includegraphics[width=\qwidth]{figures/#2}};
  \begin{scope}[x={(img.south east)}, y={(img.north west)}] #1 \end{scope}
  \if\relax\detokenize{#3}\relax\else
  \node[anchor=north east, fill=white, fill opacity=0.85, text opacity=1, rounded corners=2pt,
        inner xsep=4.5pt, inner ysep=3pt, font=\scriptsize] at ([xshift=-2pt, yshift=-2pt]img.north east) {PSNR: #3};
  \fi
\end{tikzpicture}}
\begin{tabular}{ccccc}
GT & \textbf{Ours} & tttLRM & Long-LRM & 3DGS \\
\qimg{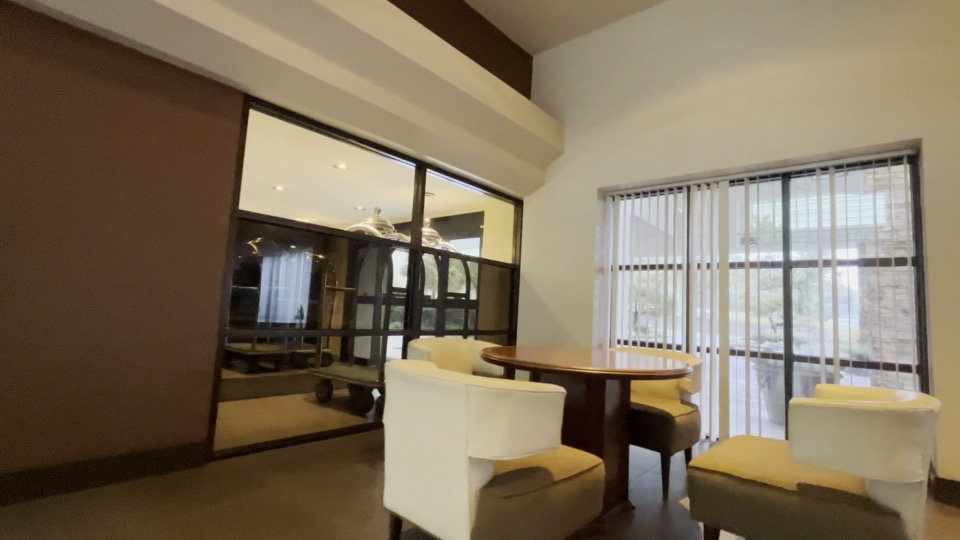}{} &
\qimg{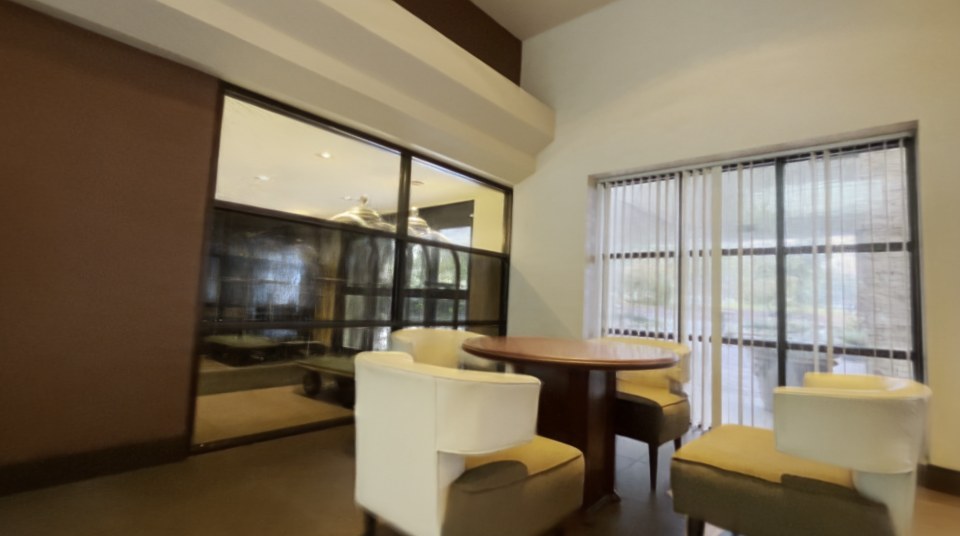}{\textbf{28.19}} & \qimg[\glasscircle]{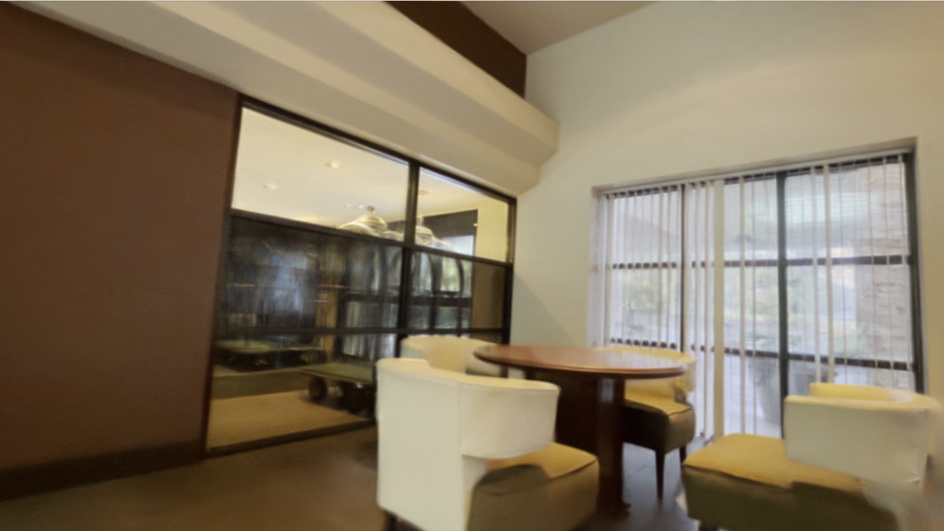}{26.00} &
\qimg[\glasscircle]{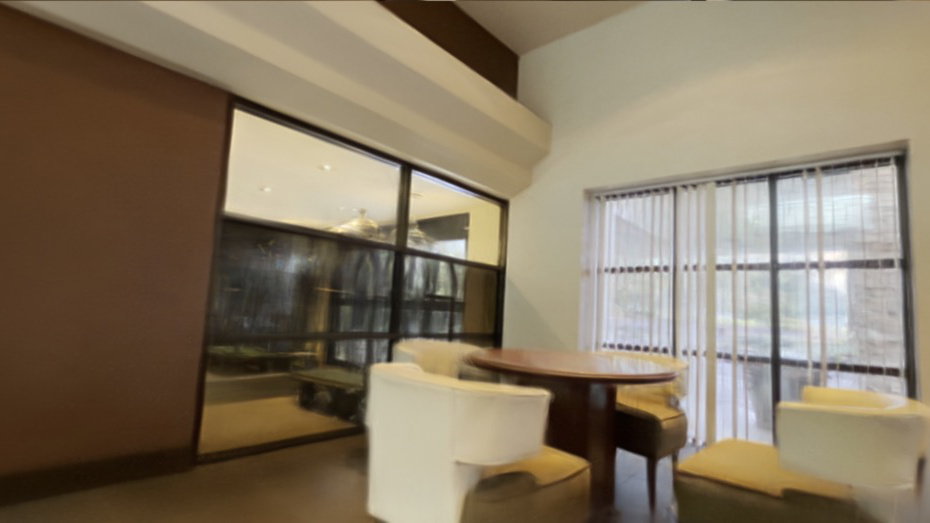}{24.48} & \qimg[\chaircircle]{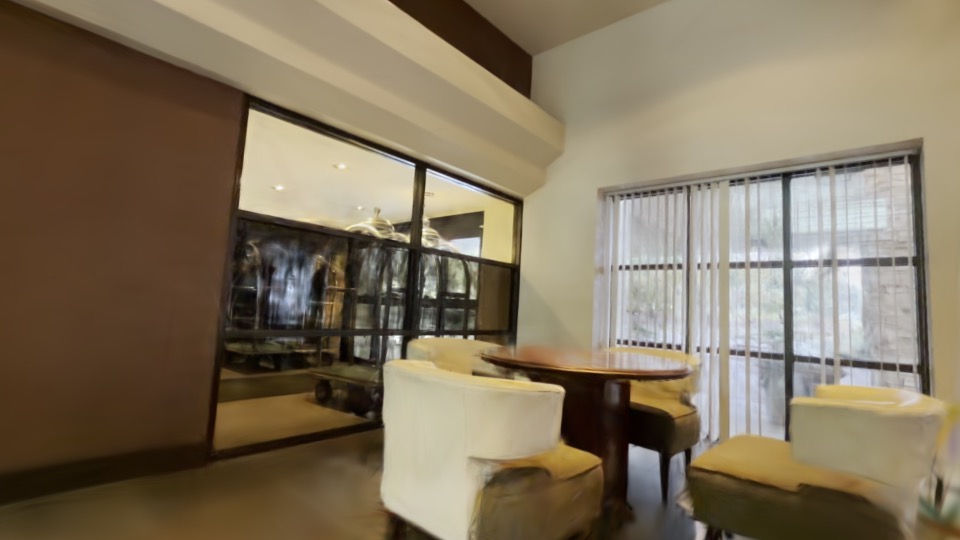}{24.93} \\
\qimg{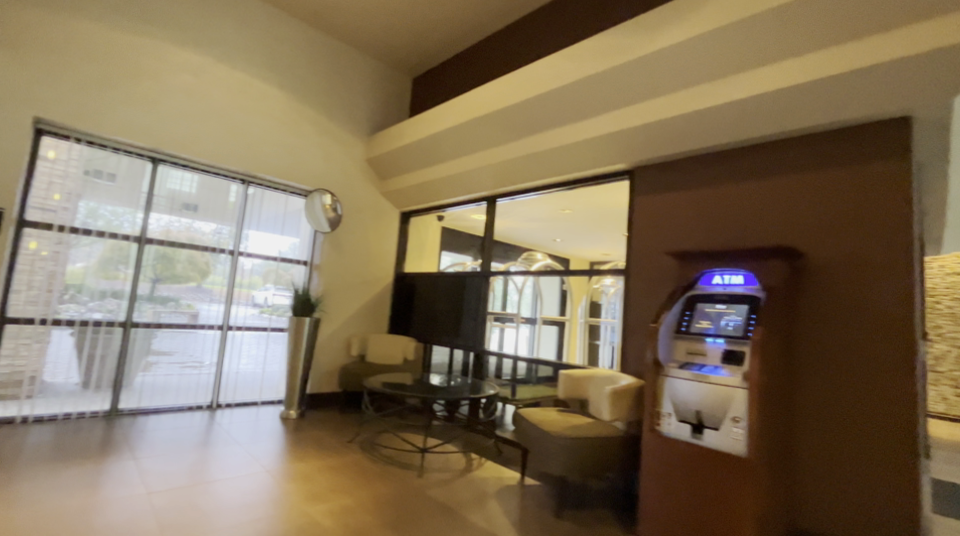}{} &
\qimg{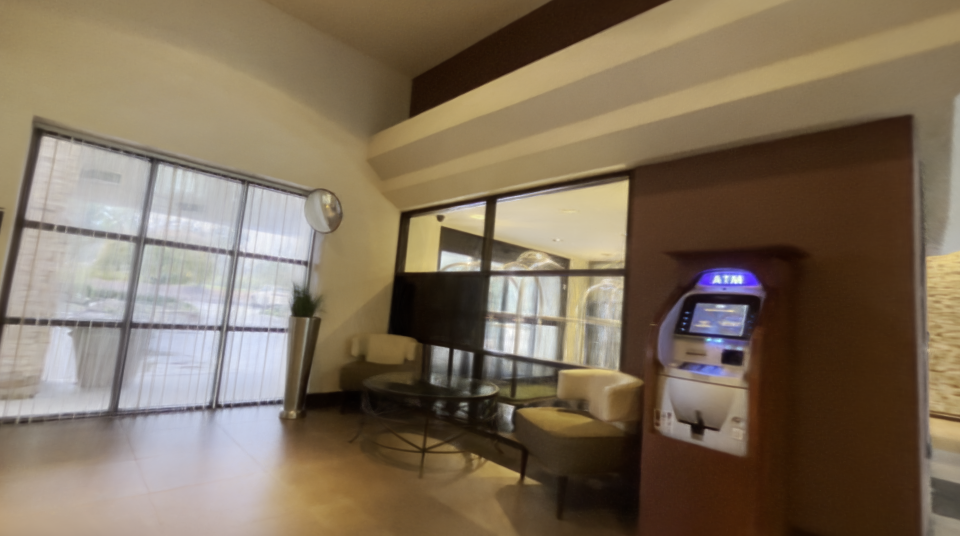}{\textbf{27.80}} & \qimg[\atmcircle]{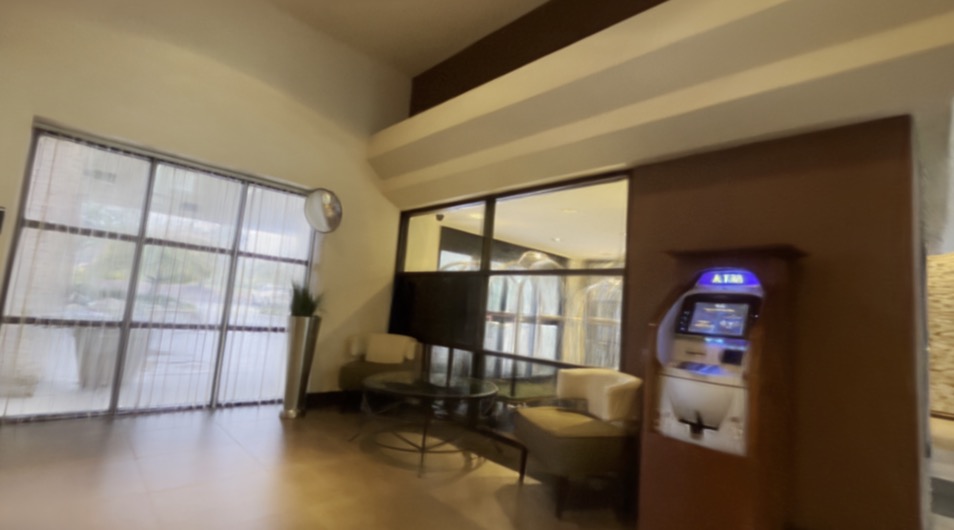}{26.97} &
\qimg[\atmcircle\tablecircle]{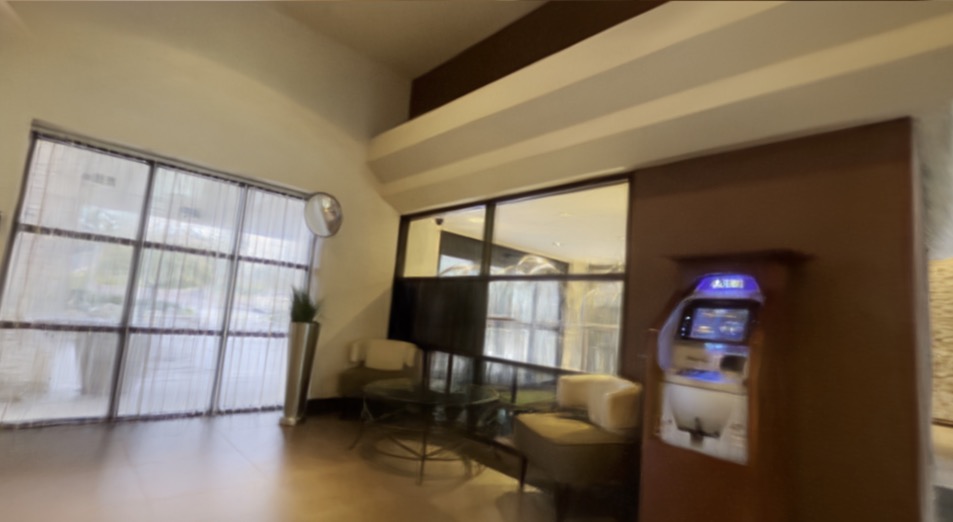}{25.21} & \qimg[\atmcircle\leftwindowcircle]{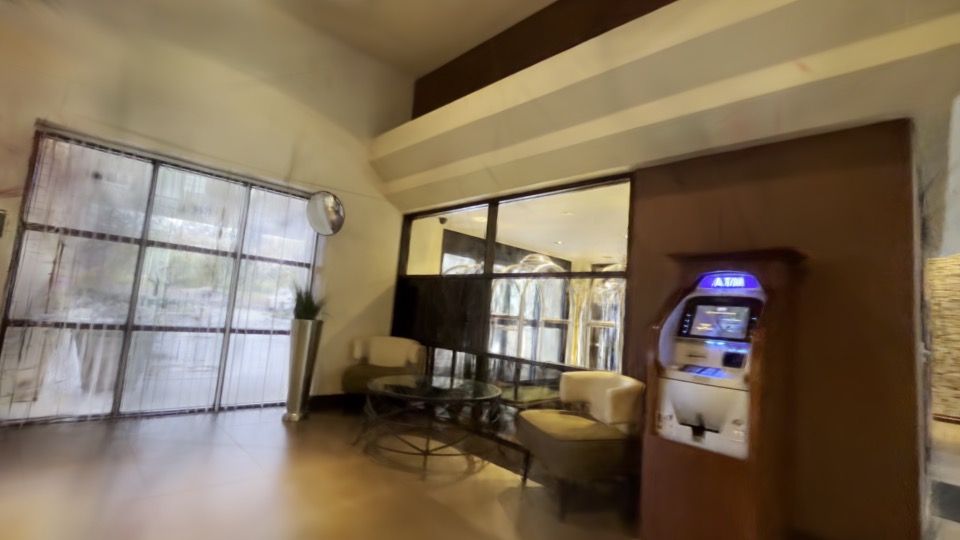}{24.56} \\
\qimg{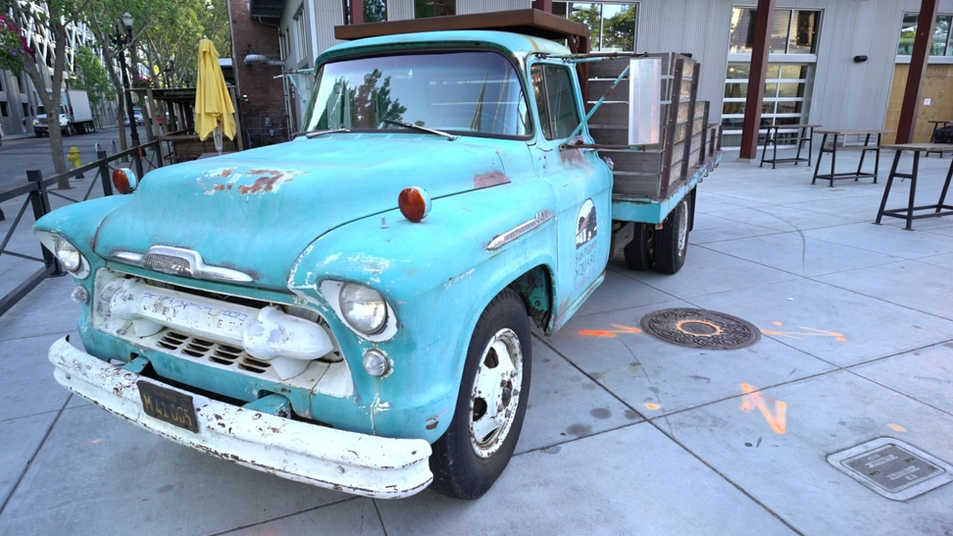}{} &
\qimg{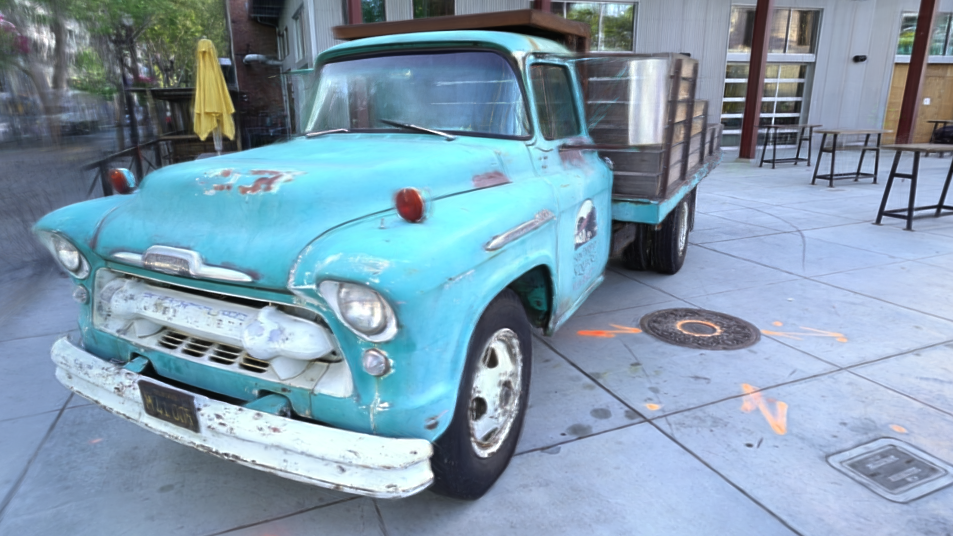}{\textbf{22.36}} & \qimg[\truckcircle\tirecircle]{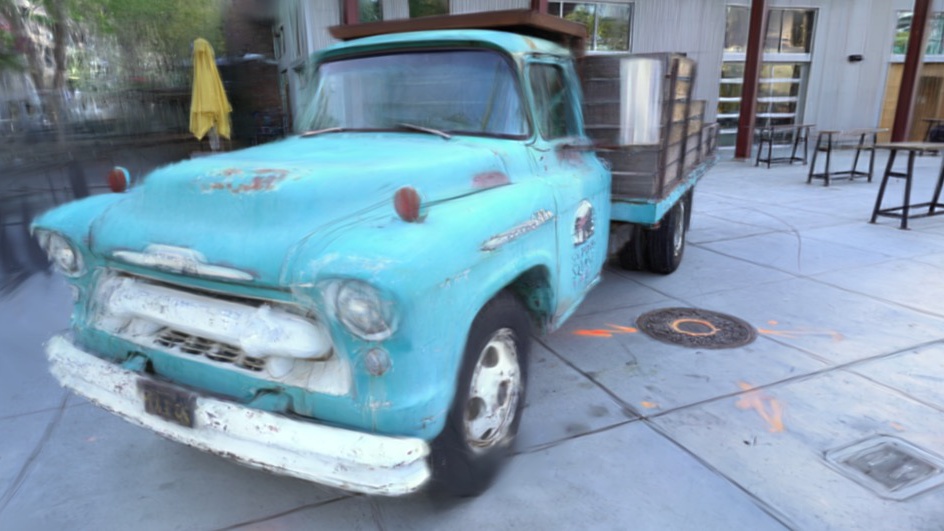}{19.18} &
\qimg[\truckcircle\tirecircle]{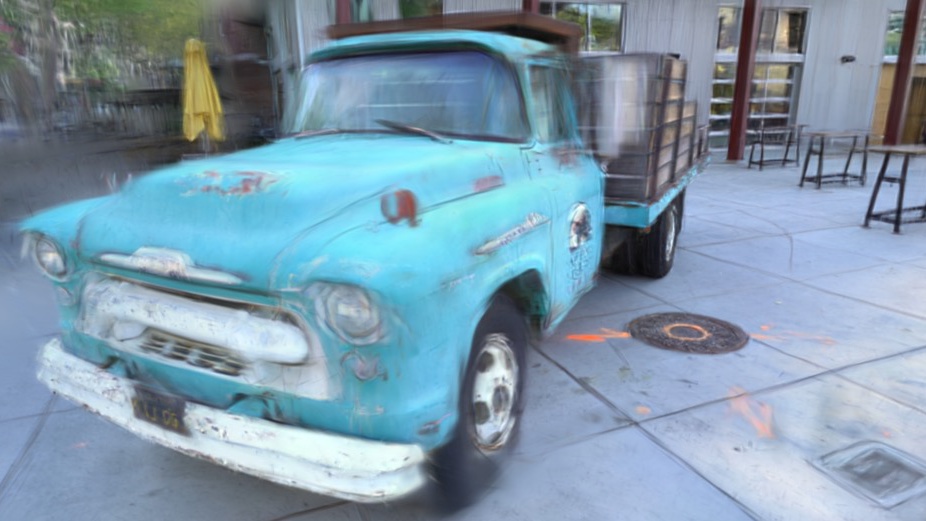}{17.88} & \qimg[\truckcircle\tirecircle]{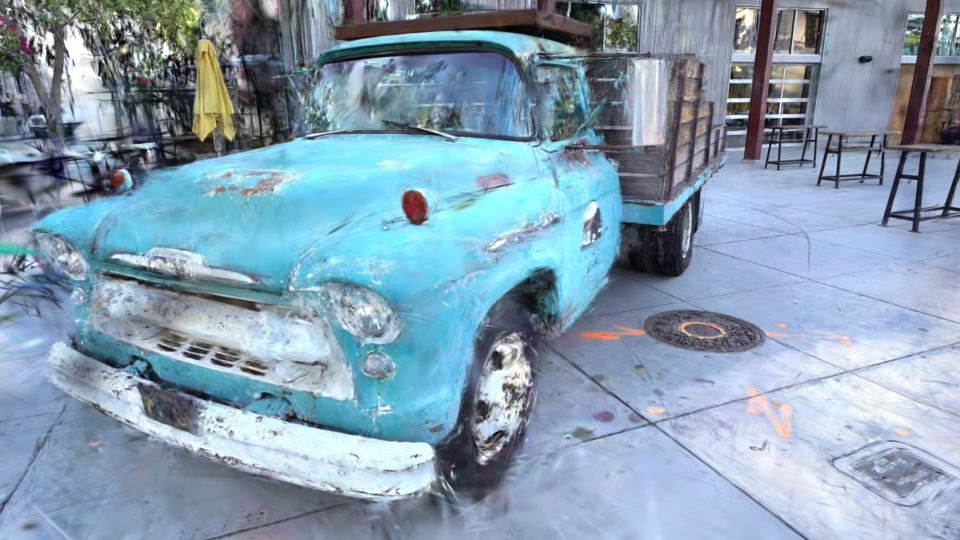}{17.43} \\
\qimg{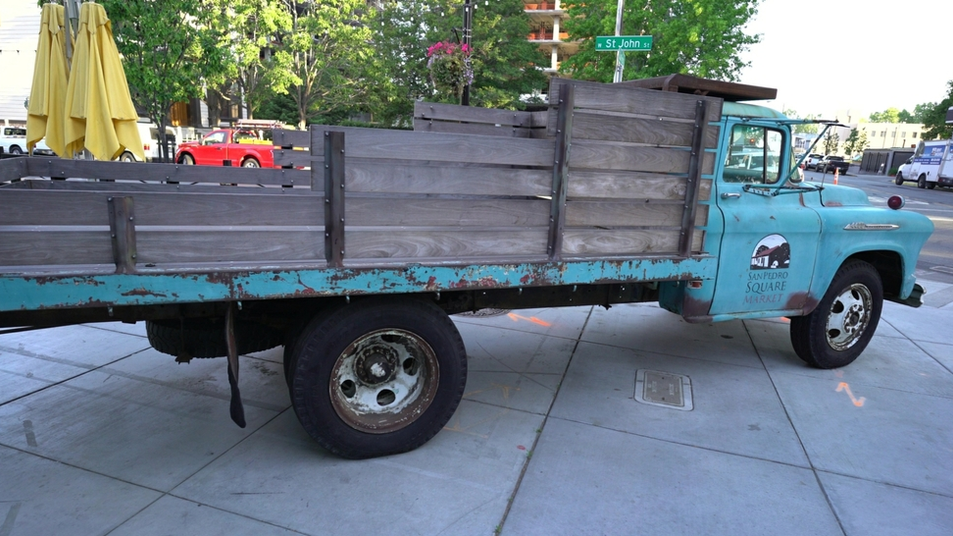}{} &
\qimg{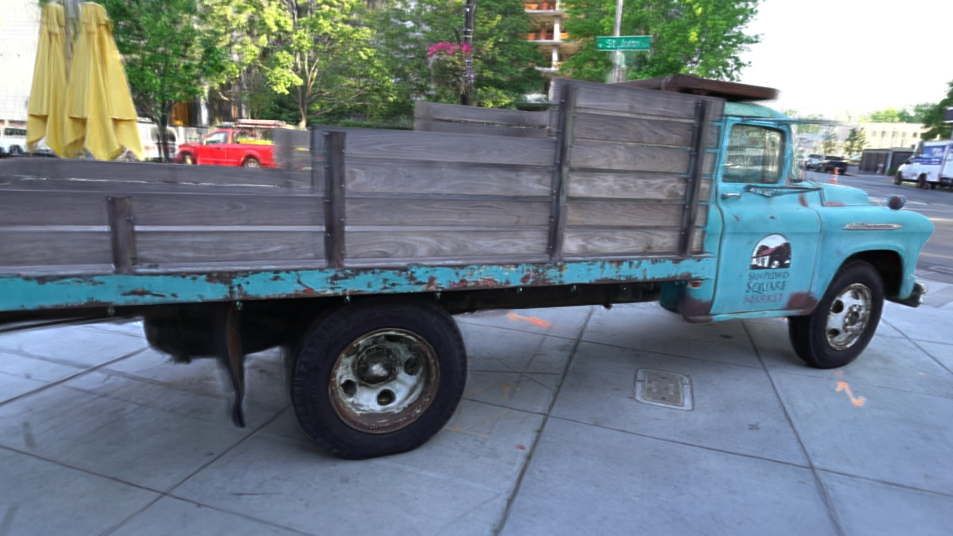}{\textbf{24.11}} & \qimg[\reartirecircle]{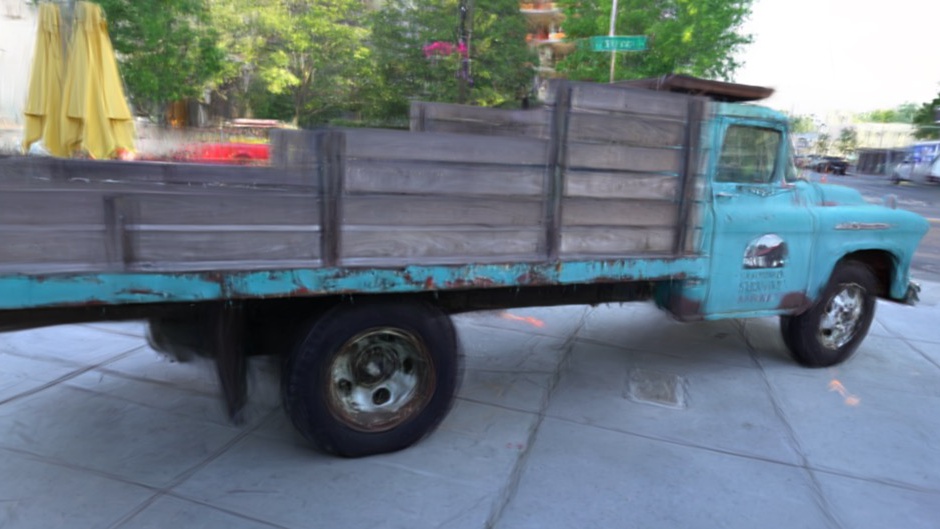}{20.43} &
\qimg[\reartirecircle]{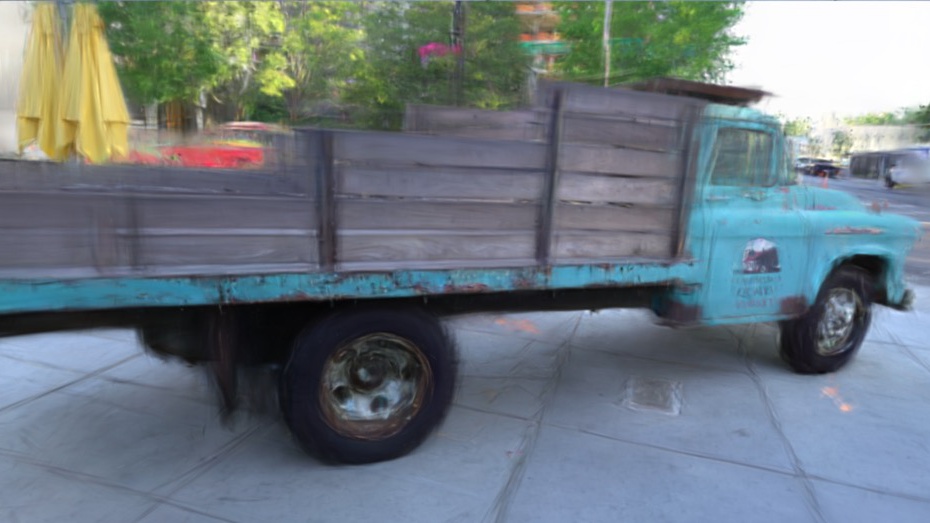}{19.76} & \qimg[\groundcircle]{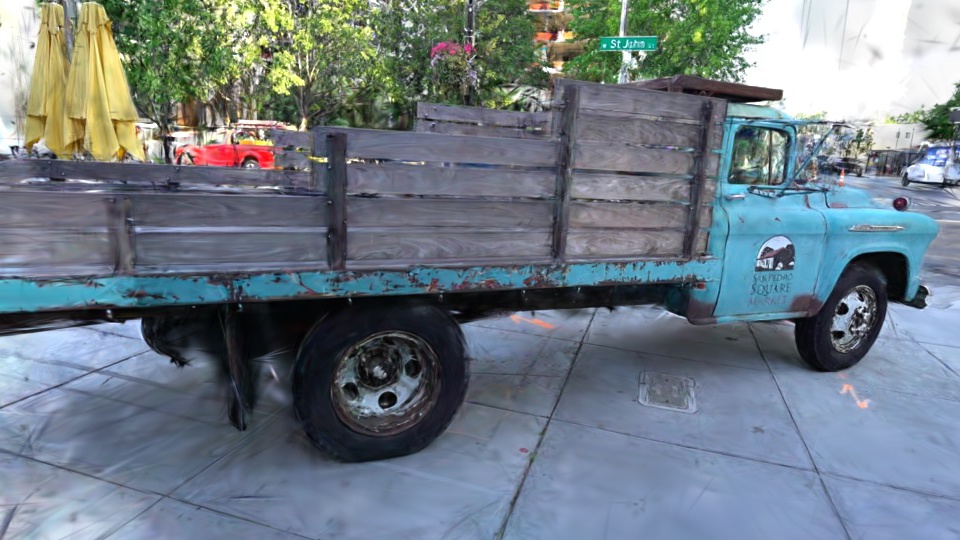}{19.51} \\
\end{tabular}
\vspace{-6pt}
\caption{\textbf{Qualitative comparison} on the DL3DV-140 test scenes (top two rows) and Tanks\&Temples test scenes (bottom two rows). From left to right: ground truth, LoopT\textsuperscript{3} (ours), tttLRM, Long-LRM, and 3DGS, with the PSNR of each rendering in the top-right corner. Red boxes highlight blurry regions and artifacts of the baselines. Please zoom in for details.}
\label{fig:qualitative}
\end{figure*}

To test generalization, we evaluate all feed-forward methods on the Train and Truck scenes of Tanks\&Temples~\cite{knapitsch2017tanks} without fine-tuning. The experimental setting is exactly the same as in Long-LRM~\cite{ziwen2025longlrm} and tttLRM~\cite{wang2026tttlrm}.
As shown in the Tanks\&Temples columns of \cref{tab:scene}, LoopT\textsuperscript{3} achieves the best PSNR with every number of input views and outperforms the previous best linear-time method tttLRM by 0.59 to 0.77\,dB. With 64 views, it remains the only feed-forward method that surpasses all optimization-based methods in PSNR. Unlike on DL3DV-140, ReSplat completes the 64-view evaluation here, since its memory grows with the number of input views that see each Gaussian and thus depends on the camera trajectory. The bottom two rows of \cref{fig:qualitative} compare the renderings on these two unseen scenes. These results show that the gains of LoopT\textsuperscript{3} carry over to unseen scenes. Its loop checks the Gaussians against the input views, so it does not rely on the learned prior alone. LoopT\textsuperscript{3} thus generalizes well beyond its training data.

\begin{figure*}[t]
\centering
\begin{subfigure}[b]{0.31\textwidth}
\centering
\includegraphics[width=\linewidth]{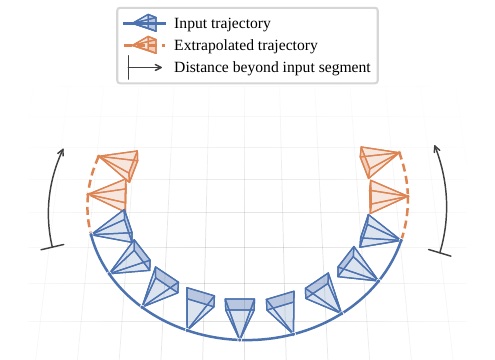}
\caption{Selection of extrapolated views}
\label{fig:traj}
\end{subfigure}\hfill
\begin{subfigure}[b]{0.33\textwidth}
\centering
\includegraphics{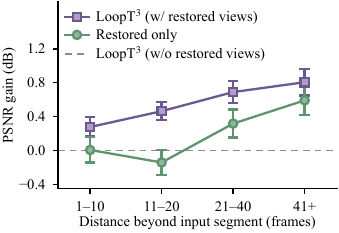}
\caption{PSNR gain}
\label{fig:extrapolation-gain}
\end{subfigure}\hfill
\begin{subfigure}[b]{0.33\textwidth}
\centering
\includegraphics{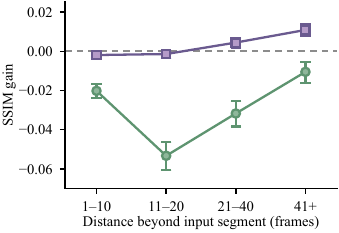}
\caption{SSIM gain}
\label{fig:extrapolation-ssim}
\end{subfigure}
\caption{\textbf{Extrapolation with restored views on DL3DV-140.} (a) The input views are sampled from the central segment of test trajectory (blue), and the held-out views beyond both ends are used as extrapolated views (orange). (b, c) Feeding the restored views back into LoopT\textsuperscript{3} improves PSNR at every distance and surpasses the restored images themselves. The views are grouped by distance beyond the input segment. Gains are relative to LoopT\textsuperscript{3} without restored views, and error bars show 95\% scene-level bootstrap confidence intervals.}
\label{fig:extrapolation}
\end{figure*}

\begin{figure*}[t]
  \centering
  \includegraphics{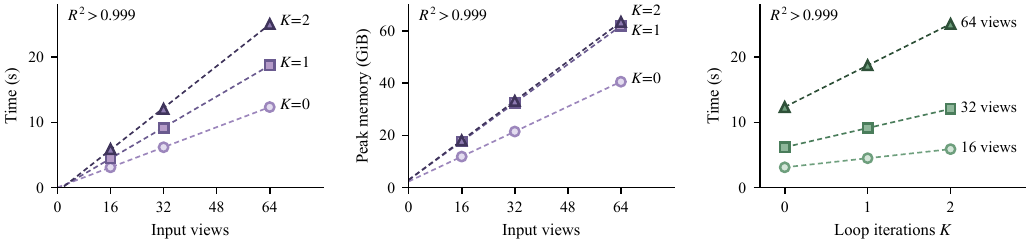}
  \caption{\textbf{Inference cost of LoopT\textsuperscript{3}.} Left: time versus the number of input views for $K$ looped refinement steps. Middle: peak GPU memory versus the number of input views for each $K$. Right: time versus $K$ for each number of input views. Dashed lines are least-squares linear fits. Both time and memory grow linearly with the number of input views, and time grows linearly with $K$. The first loop adds memory for the fast weights and intermediate tensors of the refinement, while the second reuses this memory and adds almost none.}
  \label{fig:scaling}
\end{figure*}

\subsection{Extrapolation with Restored Views}
\label{sec:exp-extrapolation}

\begin{figure}[htbp]
\centering
\setlength{\tabcolsep}{1pt}
\renewcommand{\arraystretch}{0.6}
\newcommand{\rwidth}{0.323\linewidth}
\newcommand{\rimg}[1]{\includegraphics[width=\rwidth]{figures/with_restored/#1}}
\newcommand{\redcircle}[4]{\draw[red!80!black, line width=0.8pt] ({#1-#3},{#2-#4}) rectangle ({#1+#3},{#2+#4});}
\newcommand{\rimgx}[3][]{\begin{tikzpicture}
  \node[anchor=south west, inner sep=0] (img) {\rimg{#2}};
  \begin{scope}[x={(img.south east)}, y={(img.north west)}] #1 \end{scope}
  \if\relax\detokenize{#3}\relax\else
  \node[anchor=north east, fill=white, fill opacity=0.85, text opacity=1, rounded corners=1.5pt,
        inner xsep=2.5pt, inner ysep=1.5pt, font=\tiny] at ([xshift=-1.5pt, yshift=-1.5pt]img.north east) {PSNR: #3};
  \fi
\end{tikzpicture}}
\begin{tabular}{ccc}
\scriptsize GT & \scriptsize Extrapolated view & \scriptsize LoopT\textsuperscript{3} (w/ restored views) \\[2pt]
\rimg{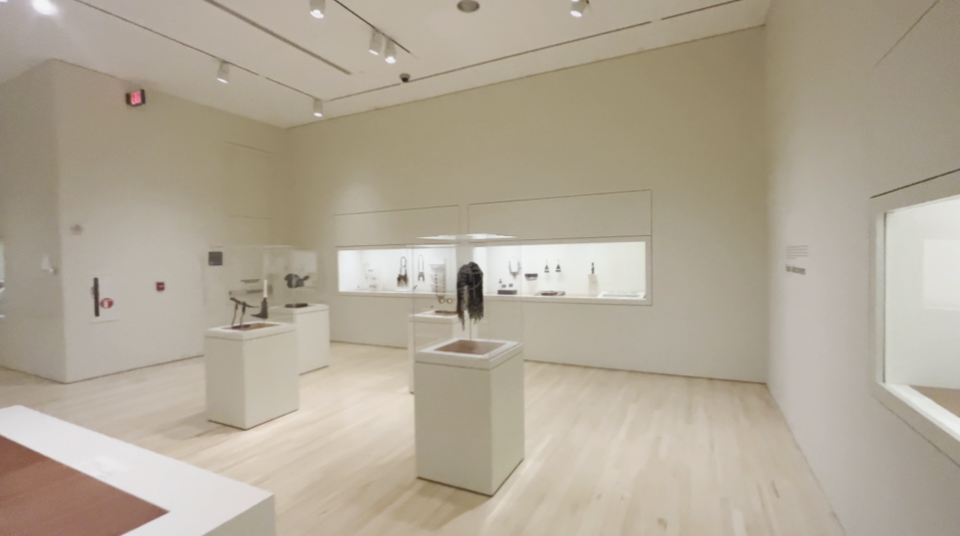} &
\rimgx[\redcircle{0.15}{0.16}{0.145}{0.155}\redcircle{0.87}{0.475}{0.125}{0.425}]{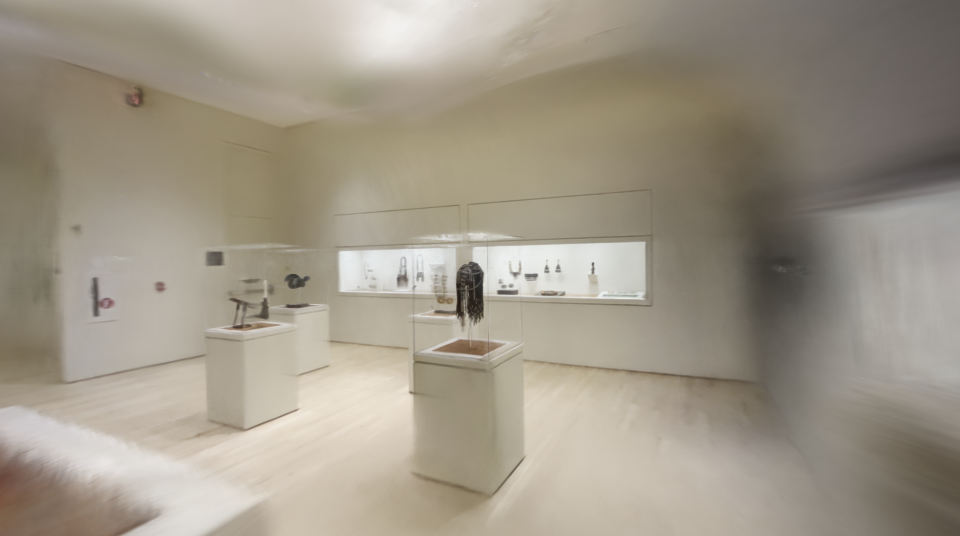}{18.82} &
\rimgx{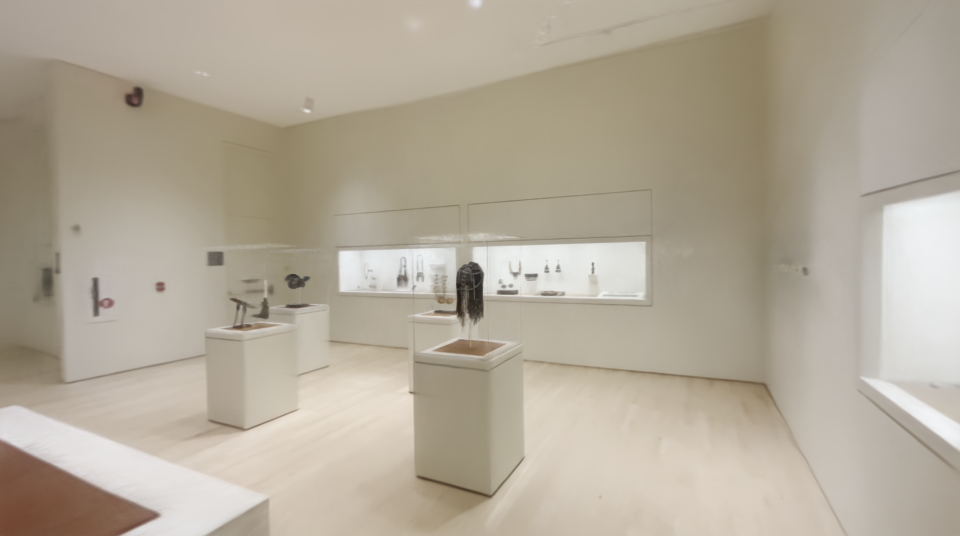}{\textbf{25.58}} \\
\rimg{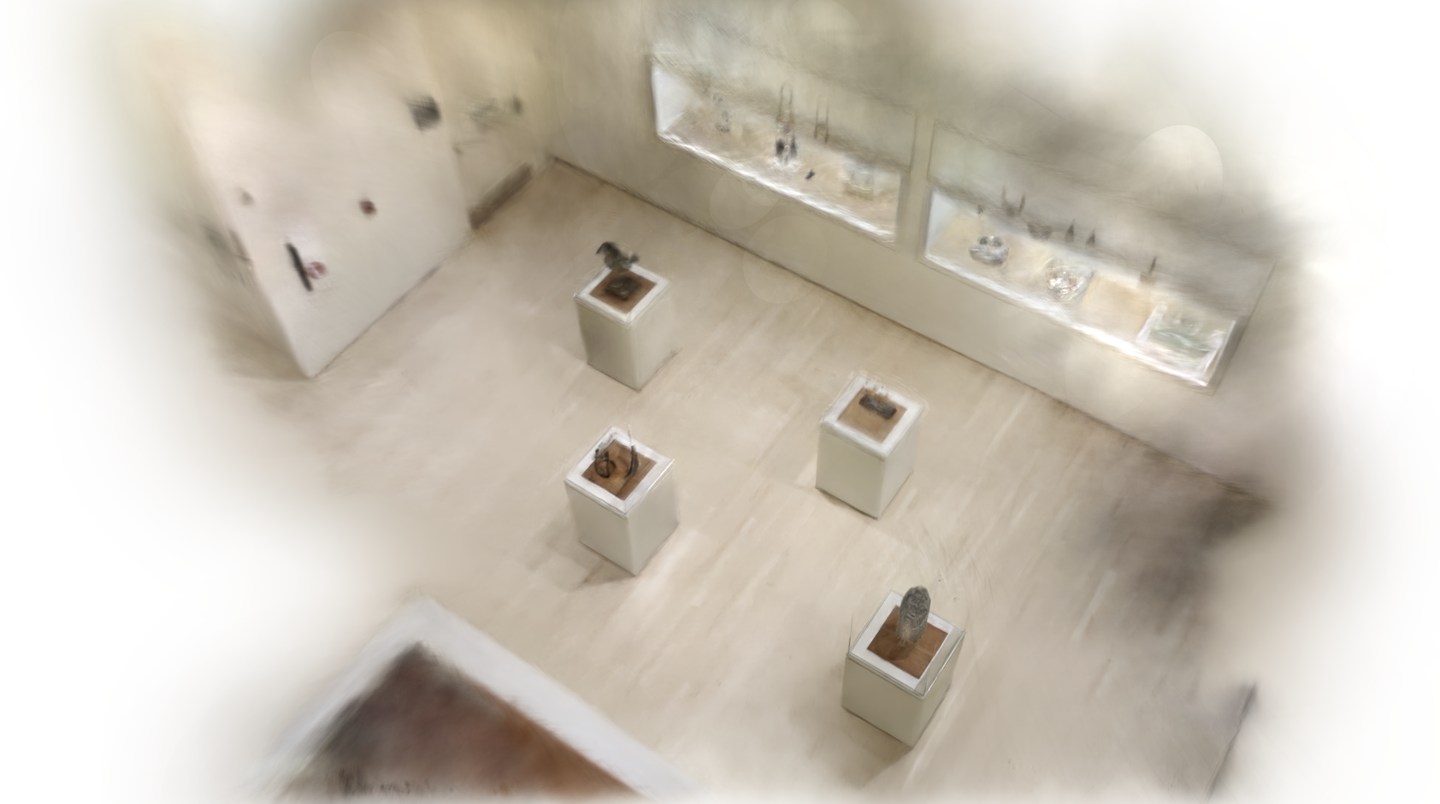} &
\rimgx[\redcircle{0.43}{0.90}{0.12}{0.10}\redcircle{0.49}{0.24}{0.10}{0.24}\redcircle{0.87}{0.50}{0.12}{0.42}]{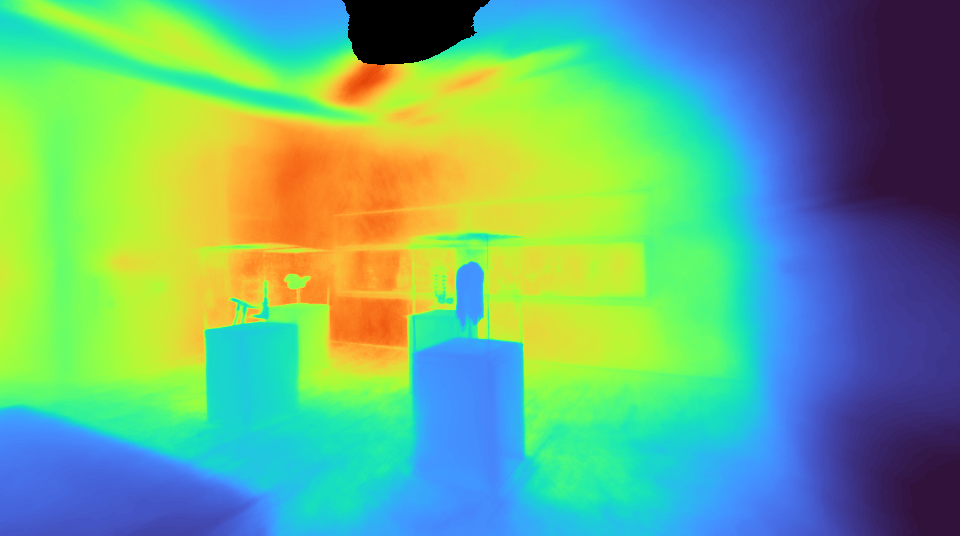}{} &
\rimg{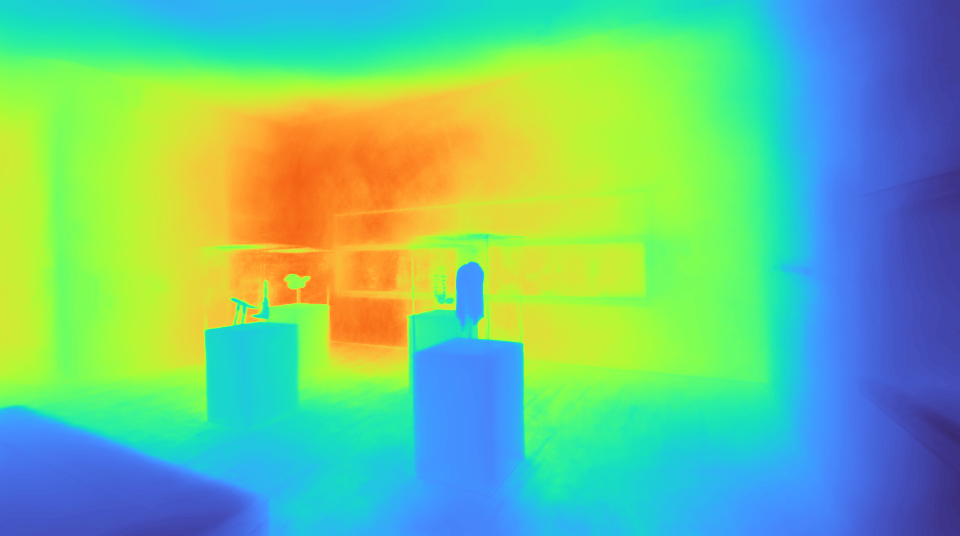} \\
\end{tabular}
\vspace{-6pt}
\caption{Restored views on a DL3DV-140 test scene with 32 input views. \textbf{GT}: the ground truth at an extrapolated view (top) and an overhead rendering (bottom). \textbf{Extrapolated view}: the rendering (top) and depth (bottom) at this view, reconstructed by LoopT\textsuperscript{3} from the inputs alone. \textbf{LoopT\textsuperscript{3} (w/ restored views)}: the same after adding the restored views. LoopT\textsuperscript{3} with restored views removes the blur in the rendering and the wrong geometry in the depth, both marked by red boxes. Please zoom in for more details.}
\label{fig:restored}
\end{figure}

We sample the 32 input views from the central segment of each DL3DV-140 trajectory and test on the 1,889 held-out views beyond both ends, as shown in \cref{fig:traj}. The reconstructions at these extrapolated views are blurry, since these views are poorly constrained by the inputs. We restore the renderings at these views with ArtiFixer-14B~\cite{delutio2026artifixer} and add them back as extra views (\cref{sec:solver}). As shown in \cref{fig:extrapolation-gain}, the restored views improve PSNR by 0.60\,dB on average, and the gain grows from 0.28 to 0.81\,dB as the views move farther from the inputs. The restored images alone give no significant gain within 20 frames of the inputs, while the final renderings surpass them by 0.37\,dB on average and by 0.2 to 0.6\,dB at every distance. As shown in \cref{fig:extrapolation-ssim}, restoration alone lowers SSIM from 0.724 to 0.694, while writing the restored views back raises it to 0.728. This shows that the loop corrects the inconsistencies of the diffusion model. The full results and costs are in \cref{sec:suppl-extrapolation}. \Cref{fig:restored} shows that restored views remove blur and wrong geometry. Without them, the extrapolated view has a blurry pedestal and a smeared right wall in its rendering, and its depth has a hole at the top and wrong geometry on the right. With restored views, LoopT\textsuperscript{3} recovers sharp details and plausible depth, raising PSNR from 18.82 to 25.58\,dB in this view. LoopT\textsuperscript{3} thus combines what the diffusion model imagines with what the captured views observe and cross-checks the two in its loop to recover regions the inputs miss.

\subsection{Loop Iterations and Inference Cost}
\label{sec:exp-ablation}

\begin{figure}[htbp]
  \centering
  \includegraphics[width=0.75\linewidth]{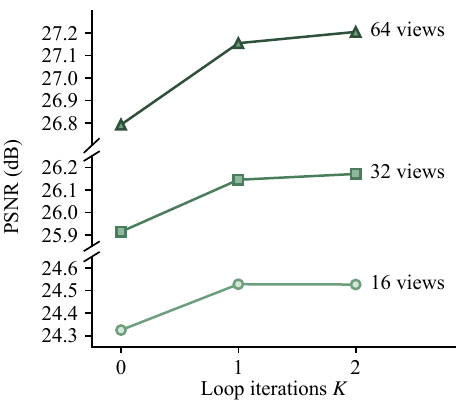}
  \caption{\textbf{PSNR versus looped refinement steps $K$} on DL3DV-140. Each point is the mean PSNR of LoopT\textsuperscript{3} over all test views, and $K\!=\!0$ is the single-pass initial prediction. As $K$ grows, PSNR increases over this initial prediction with every number of input views, which shows the effectiveness of the looped refinement.}
  \label{fig:psnr-k}
  \vspace{-0.1cm}
\end{figure}  

We study how the number of looped refinement steps $K$ affects the reconstruction quality and the inference cost. As shown in \cref{fig:psnr-k}, the first loop improves PSNR by 0.20, 0.23 and 0.36\,dB with 16, 32 and 64 views, while the second loop adds at most 0.05\,dB. The gain of the loop thus grows with the number of input views, likely because more views give the loop more residuals to check the Gaussians against. With 64 views, the loop raises PSNR from 26.79 to 27.20\,dB and lifts LoopT\textsuperscript{3} above the strongest optimization-based method Scaffold-GS (27.07\,dB). \Cref{tab:psnr-k} in \cref{sec:suppl-k} gives the full results, where SSIM and LPIPS follow the same trend as PSNR for every view count. These results confirm the effectiveness of the loop iterations.

\Cref{fig:scaling} shows that the time and peak memory of LoopT\textsuperscript{3} grow linearly with the number of input views for every $K$, and that the time also grows linearly with $K$. All least-squares linear fits reach $R^2>0.999$. From 16 to 32 and from 32 to 64 views, the time with $K\!=\!2$ grows by 2.05$\times$ and 2.08$\times$, while that of ReSplat grows by 2.8$\times$ and 3.3$\times$ (\cref{tab:scene}). Each loop adds about half of the time of the first pass, because it reuses the fast weights and only renders the residuals and runs $\Phi$. The first loop increases the peak memory by about 50\% for the fast weights and intermediate tensors of the refinement, while the second loop reuses this memory and adds at most 1.5\,GiB. \Cref{tab:cost,tab:cost-breakdown} in \cref{sec:suppl-cost} list the measured time and memory and break down the time of each loop. We use $K\!=\!2$ in all other experiments to balance quality and time, since the second loop still adds 0.03 to 0.05\,dB with 32 and 64 views. These results show that the loop keeps the time and memory of LoopT\textsuperscript{3} linear in the number of input views.

\section{Conclusion}
\label{sec:conclusion}

In this paper, we propose LoopT\textsuperscript{3}, a linear-time feed-forward 3DGS method that loops a test-time training network as a neural optimizer. In each loop, it feeds the residuals between its renderings and the input views back into the same network to correct the Gaussians. Its fast weights memorize the input views only once and are reused in every loop, so its time and memory grow linearly with the number of views. We also place feed-forward reconstruction and video diffusion models in a unified optimization framework, where LoopT\textsuperscript{3} treats restored novel views as additional constraints and cross-checks them against the captured views. On DL3DV-140 and Tanks\&Temples, LoopT\textsuperscript{3} achieves the highest PSNR among all compared methods. With 64 views, it surpasses all compared optimization-based methods in PSNR while running over 30$\times$ faster. These results suggest that feeding the rendering error back into a feed-forward network combines its learned prior with feedback from the input views. \Cref{sec:suppl-limitations} discusses the limitations and future directions, such as adaptive loop counts and a closer coupling with diffusion models.

\clearpage
\section*{LLM Usage Statement}

We used Claude Opus~5.5 (Anthropic) to check, revise, and polish the language of this paper and to organize the code provided in the supplementary materials. All technical content and data reflect the authors' own work. The authors reviewed all revised content.

{
    \small
    \bibliographystyle{ieeenat_fullname}
    \bibliography{main}
}

\appendix
\crefalias{section}{appendix}
\crefname{appendix}{Appendix}{Appendices}
\Crefname{appendix}{Appendix}{Appendices}
\clearpage
\setcounter{page}{1}
\maketitlesupplementary

\etoctoccontentsline{part}{Appendix}
\localtableofcontents

\section{Datasets and Baselines}
\label{sec:suppl-data}

\begin{figure*}[htbp]
\centering
\setlength{\tabcolsep}{1pt}
\renewcommand{\arraystretch}{0.5}
\newcommand{\dimg}[1]{\includegraphics[width=0.245\textwidth]{figures/dl3dv_samples/#1}}
\begin{tabular}{cccc}
\dimg{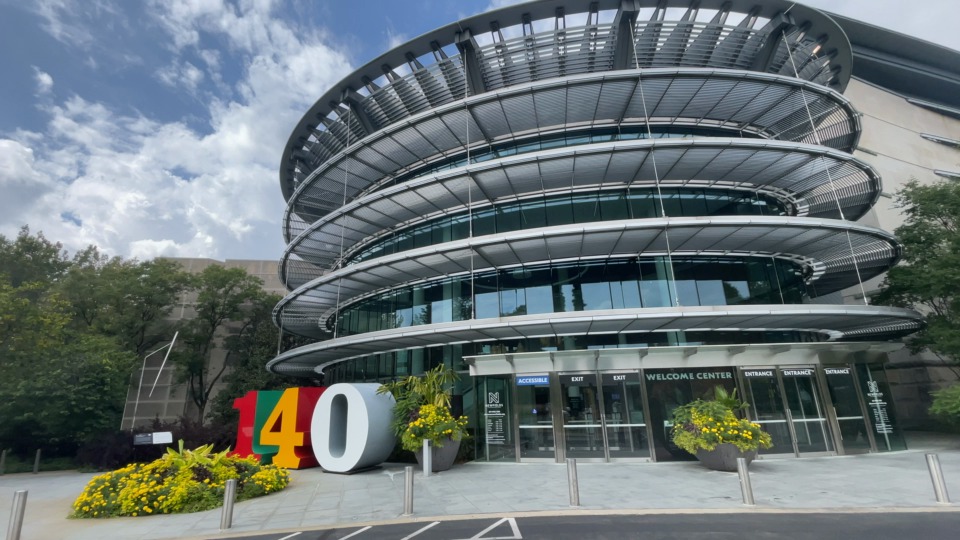} & \dimg{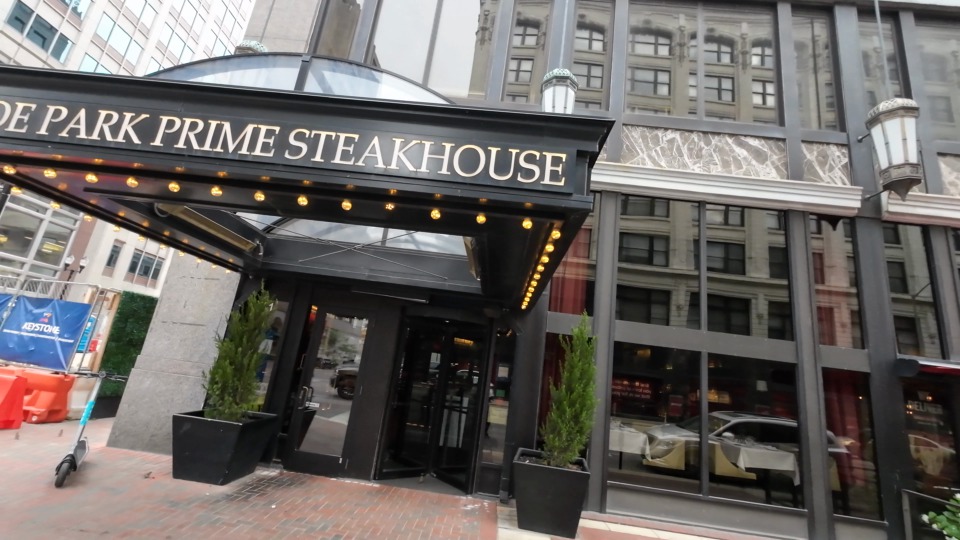} & \dimg{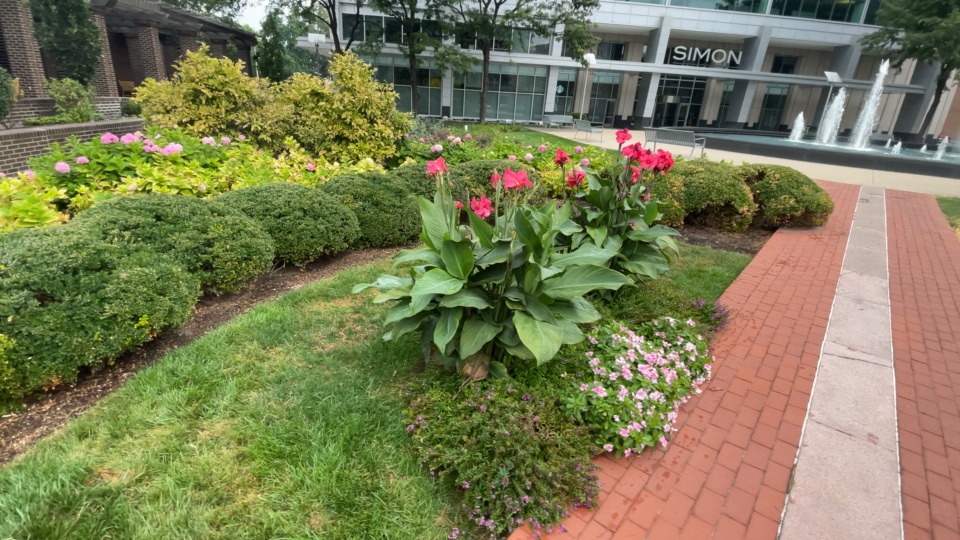} & \dimg{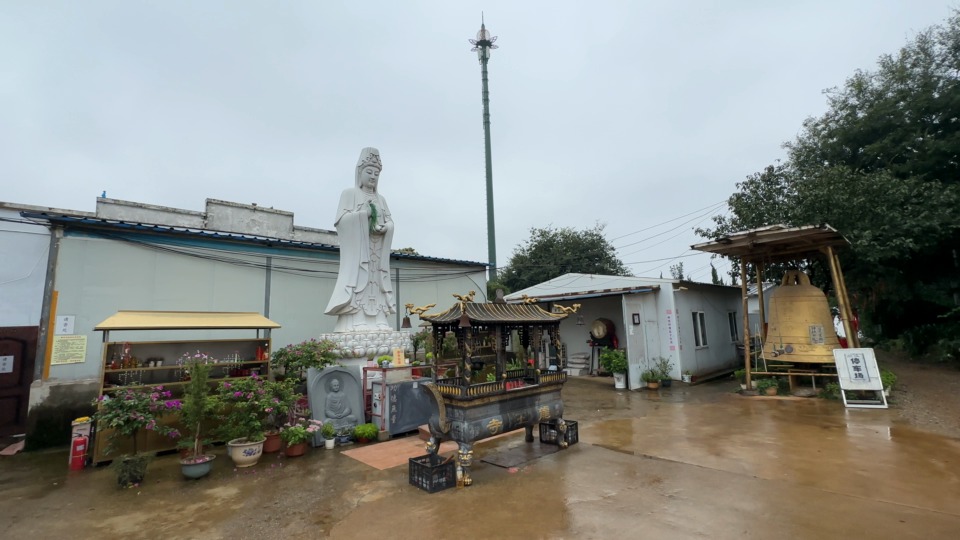} \\
\dimg{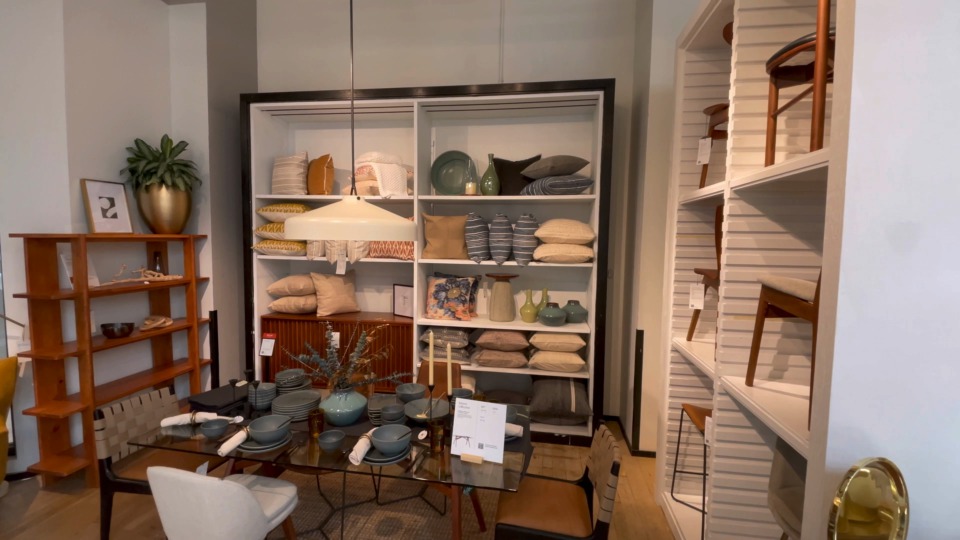} & \dimg{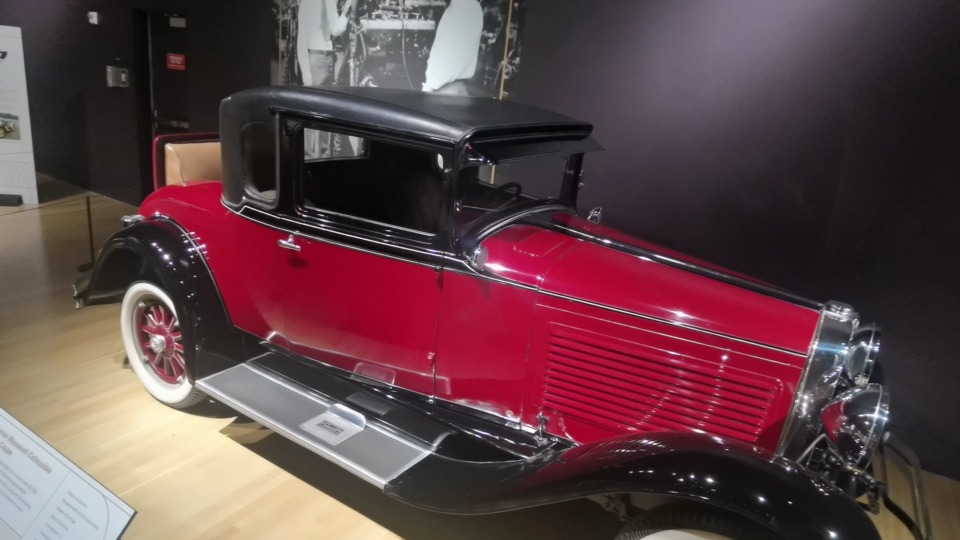} & \dimg{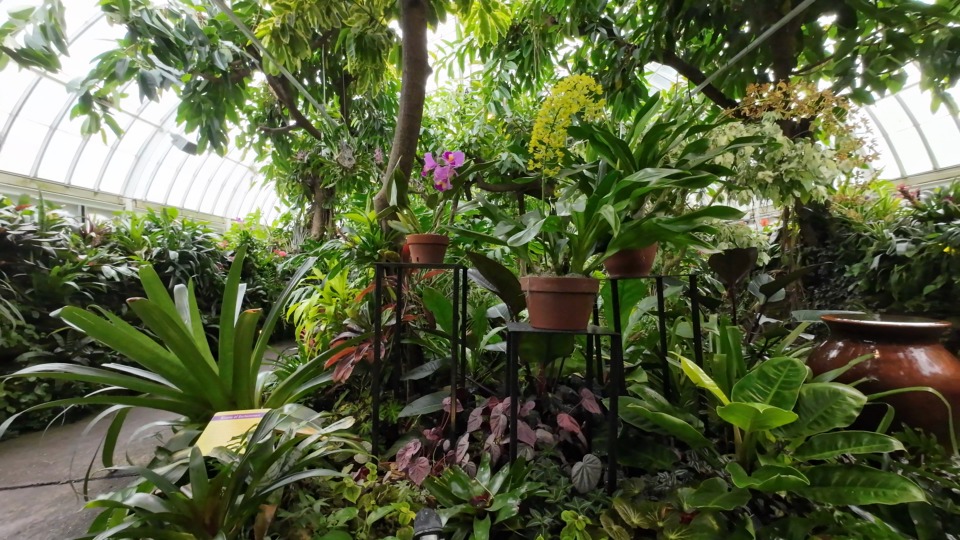} & \dimg{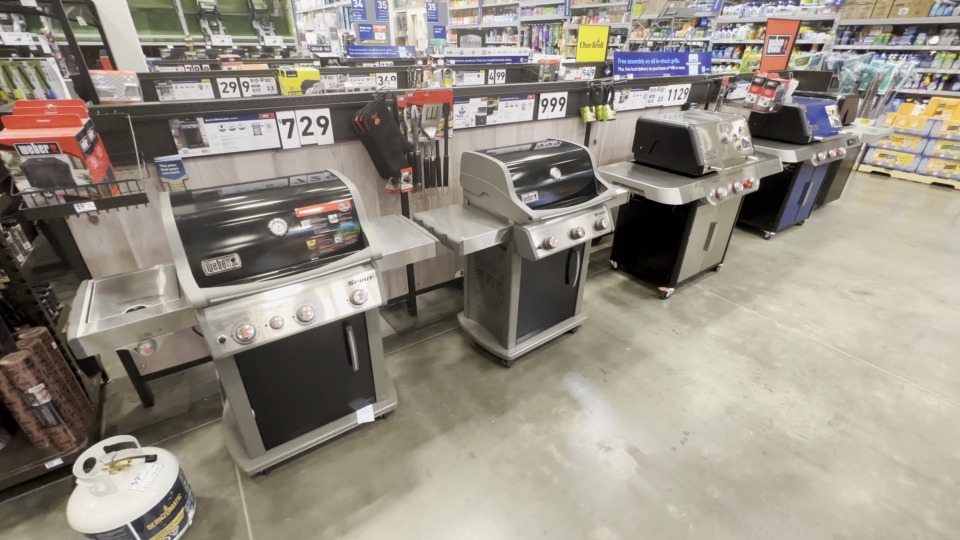} \\
\end{tabular}
\vspace{-6pt}
\caption{\textbf{Example scenes of DL3DV-10K}~\cite{ling2024dl3dv}. The top row shows outdoor scenes and the bottom row shows indoor scenes, which range from streets and gardens to stores, museums and greenhouses.}
\label{fig:suppl-dl3dv}
\end{figure*}

\paragraph{DL3DV-10K.}
DL3DV-10K~\cite{ling2024dl3dv} contains 10,510 videos with 51.2 million frames at 4K resolution. The videos are captured with consumer mobile devices and drones at 65 types of points of interest, which cover both bounded indoor scenes and unbounded outdoor scenes. \Cref{fig:suppl-dl3dv} shows example scenes. Each scene is annotated with its point-of-interest category, indoor or outdoor setting, lighting condition, reflection, transparency and texture frequency. \Cref{sec:suppl-training} describes how we select its 10,303 training scenes.

\paragraph{DL3DV-140.}
DL3DV-140 is the novel view synthesis benchmark of DL3DV-10K~\cite{ling2024dl3dv}. It contains 140 static scenes from diverse points of interest. The scenes are balanced between indoor and outdoor settings, high and low texture frequency, and more and less reflection and transparency. We follow the setting of Long-LRM~\cite{ziwen2025longlrm} and tttLRM~\cite{wang2026tttlrm}, which takes the 16, 32 or 64 input views released by Long-LRM and tests on every eighth frame of each scene. This gives 6,187 test views at $536\times960$ resolution, with 38 to 55 views per scene. For the extrapolation experiment in \cref{sec:exp-extrapolation}, we instead sample the 32 input views from the central segment of each trajectory and test on the 1,889 held-out views beyond both ends.

\paragraph{Baselines.}
The results of 3DGS~\cite{kerbl2023gaussian}, Mip-Splatting~\cite{yu2024mip}, Scaffold-GS~\cite{lu2024scaffold}, Long-LRM~\cite{ziwen2025longlrm} and tttLRM in \cref{tab:scene} are taken from the tttLRM paper~\cite{wang2026tttlrm}, which uses the same setting on both datasets. In its comparison, the optimization-based methods run 30k iterations per scene, and Long-LRM uses a separate model for each number of input views. The times of these methods are also taken from that paper. We run ReSplat~\cite{xu2026resplat} ourselves on the same input and test views, using the released $540\times960$ model trained with 16 input views. It uses $K\!=\!2$ refinement steps.

\section{Training Details}
\label{sec:suppl-training}

\paragraph{Data.}
We use the 960P version of DL3DV-10K~\cite{ling2024dl3dv}. The images are undistorted with the official camera parameters and resized to $536\times960$. Portrait videos and scenes with fewer than 129 frames are skipped, and all scenes of the DL3DV-140 benchmark are excluded, which leaves 10,303 training scenes. For each sample, we pick a random segment of 128 to 512 frames from a video and draw 64 frames from it, including its first and last frames. The first 32 frames serve as input views, and the other 32 frames provide candidates for novel views. The target views $\mathcal{T}$ contain 8 input views and 24 of these candidates. We use no photometric or geometric data augmentation.

\paragraph{Optimization.}
We initialize LoopT\textsuperscript{3} from the released tttLRM model~\cite{wang2026tttlrm}, and all new output layers start at zero. \Cref{tab:hyper} lists the hyperparameters. Each scene is split across 2 GPUs by sequence parallelism, and the 8 GPUs form 4 data-parallel groups with 8 steps of gradient accumulation.
For the 64-view results, we continue training from the final 32-view model with 64 input views. Each sample then draws 96 frames, and the targets still contain 8 input views and 24 novel views. Without this further training, the 32-view model already reaches 27.17 and 21.10\,dB with 64 views on DL3DV-140 and Tanks\&Temples, so it also surpasses all optimization-based methods in \cref{tab:scene} in PSNR.

\begin{table}[htbp]
\centering
\footnotesize
\setlength{\tabcolsep}{4pt}
\renewcommand{\arraystretch}{1.15}
\caption{Training hyperparameters of LoopT\textsuperscript{3}.}
\vspace{-6pt}
\begin{tabular}{ll}
\toprule
\textbf{Setting} & \textbf{Value} \\
\midrule
Optimizer & AdamW~\cite{loshchilov2019decoupled}, $\beta=(0.9, 0.95)$, $\epsilon=10^{-8}$ \\
Weight decay & 0.05 (weight matrices only) \\
Learning rate & $5\times10^{-6}$ (backbone) \\
 & $10^{-5}$ (decoders and looped layers) \\
 & $10^{-4}$ (residual encoding in $\mathrm{Enc}$) \\
Schedule & 100-step linear warmup, then constant \\
Gradient clipping & global norm 1.0 \\
Batch size & 32 scenes \\
Precision & bf16, with rendering and losses in fp32 \\
Input and target views & 32 inputs, 8 input and 24 novel targets \\
Loops & $K\!=\!2$ \\
Loss weights & $\lambda_{\mathrm{s}}=\lambda_{\mathrm{p}}=\lambda_{\mathrm{o}}=0.01$ \\
Hardware & 8 NVIDIA H100 (80\,GB) \\
\bottomrule
\end{tabular}
\label{tab:hyper}
\end{table}

\section{Looped Refinement Steps}
\label{sec:suppl-k}

\paragraph{Gains over the single pass.}
\Cref{tab:psnr-k} lists the results of LoopT\textsuperscript{3} with 16, 32 and 64 input views for different numbers of looped refinement steps $K$, as plotted in \cref{fig:psnr-k}. With $K\!=\!2$, the loop improves PSNR in 138 of the 140 scenes with 16 views and in all 140 scenes with 32 and 64 views. It also improves 81.0\%, 88.9\% and 92.4\% of the 6,187 test views with 16, 32 and 64 views. The median gain per scene grows from 0.16\,dB with 16 views to 0.23 and 0.38\,dB with 32 and 64 views, and the largest gain reaches 1.19\,dB. SSIM and LPIPS improve with every number of views as well, so the gain does not come at the cost of another metric. The single pass with $K\!=\!0$ is initialized from tttLRM but trained further together with the loop (\cref{sec:suppl-training}), so its gain over tttLRM in \cref{tab:scene} also includes this training. The gain of the loop itself is measured against $K\!=\!0$ here and against a model trained without the loop in \cref{sec:suppl-ablation}.

\begin{table}[htbp]
\centering
\small
\setlength{\tabcolsep}{5pt}
\renewcommand{\arraystretch}{1.2}
\caption{Results of LoopT\textsuperscript{3} on DL3DV-140 with 16, 32 and 64 input views for different numbers of looped refinement steps $K$. The 64-view rows use the model trained further with 64 input views (\cref{sec:suppl-training}). Metrics are averaged within each scene, then equally across the 140 scenes. $\Delta$PSNR: gain over $K\!=\!0$, with its 95\% scene-level bootstrap confidence interval. $K\!=\!2$ is the setting used in \cref{tab:scene}.}
\vspace{-6pt}
\begin{tabular}{cccccc}
\toprule
\textbf{Views} & $\boldsymbol{K}$ & \textbf{PSNR}$\uparrow$ & \textbf{SSIM}$\uparrow$ & \textbf{LPIPS}$\downarrow$ & $\boldsymbol{\Delta}$\textbf{PSNR} \\
\midrule
\multirow{3}{*}{16}
& 0 & 24.32 & 0.807 & 0.233 & -- \\
& 1 & 24.53 & 0.810 & 0.232 & +0.20 {\scriptsize[0.18, 0.23]} \\
& 2 & \textbf{24.53} & \textbf{0.810} & \textbf{0.232} & +0.20 {\scriptsize[0.18, 0.23]} \\
\midrule
\multirow{3}{*}{32}
& 0 & 25.91 & 0.845 & 0.197 & -- \\
& 1 & 26.15 & 0.848 & 0.196 & +0.23 {\scriptsize[0.21, 0.26]} \\
& 2 & \textbf{26.17} & \textbf{0.848} & \textbf{0.195} & +0.26 {\scriptsize[0.23, 0.28]} \\
\midrule
\multirow{3}{*}{64}
& 0 & 26.79 & 0.866 & 0.176 & -- \\
& 1 & 27.15 & 0.871 & 0.173 & +0.36 {\scriptsize[0.33, 0.39]} \\
& 2 & \textbf{27.20} & \textbf{0.871} & \textbf{0.172} & +0.41 {\scriptsize[0.38, 0.44]} \\
\bottomrule
\end{tabular}
\label{tab:psnr-k}
\end{table}

\paragraph{First and second loops.}
The first loop brings 88 to 100\% of the gain. With 16 views, the second loop has no effect on average, while with 32 and 64 views it adds another 0.03 and 0.05\,dB and further improves 118 and 121 of the 140 scenes. The benefit of each loop thus grows with the number of input views, likely because more views give the loop more residuals to correct the Gaussians with.

\begin{figure*}[htbp]
\centering
\setlength{\tabcolsep}{1pt}
\renewcommand{\arraystretch}{0.6}
\newcommand{\kimg}[2]{\begin{tikzpicture}
  \node[anchor=south west, inner sep=0] (img) {\includegraphics[width=0.2\textwidth]{figures/suppl_k/#1}};
  \if\relax\detokenize{#2}\relax\else
  \node[anchor=north east, fill=white, fill opacity=0.85, text opacity=1, rounded corners=1.5pt,
        inner xsep=3pt, inner ysep=2pt, font=\tiny] at ([xshift=-1.5pt, yshift=-1.5pt]img.north east) {#2};
  \fi
\end{tikzpicture}}
\begin{tabular}{cccc}
GT & $K\!=\!0$ & $K\!=\!1$ & $K\!=\!2$ \\
\kimg{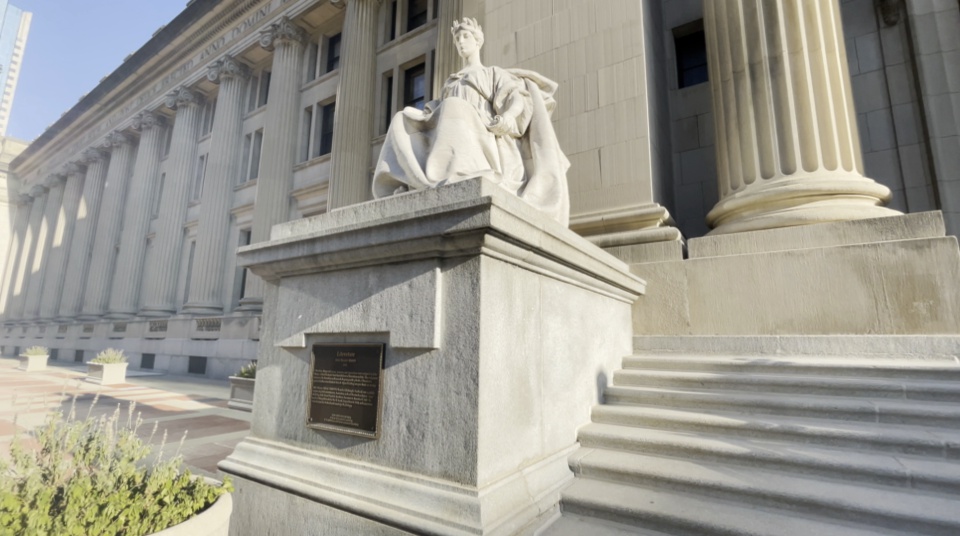}{} & \kimg{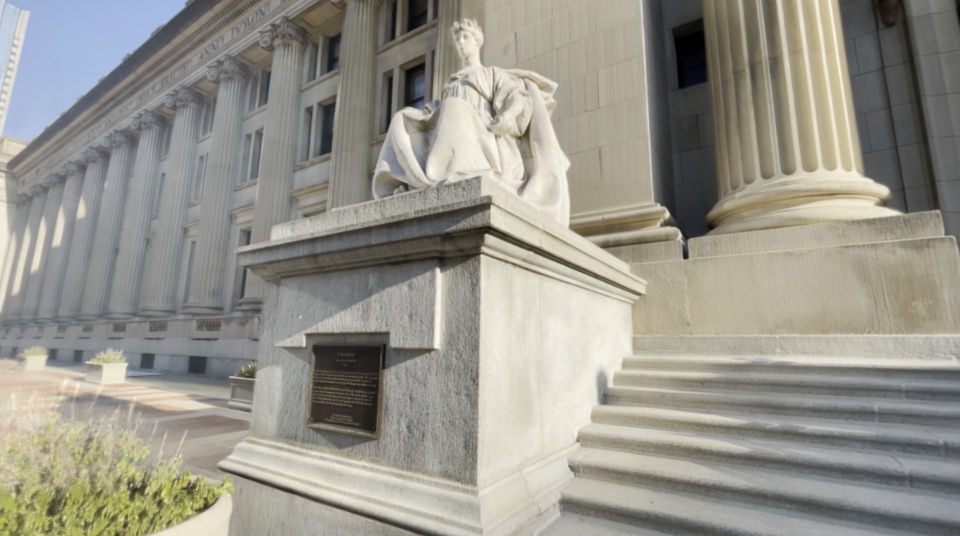}{PSNR: 29.27} & \kimg{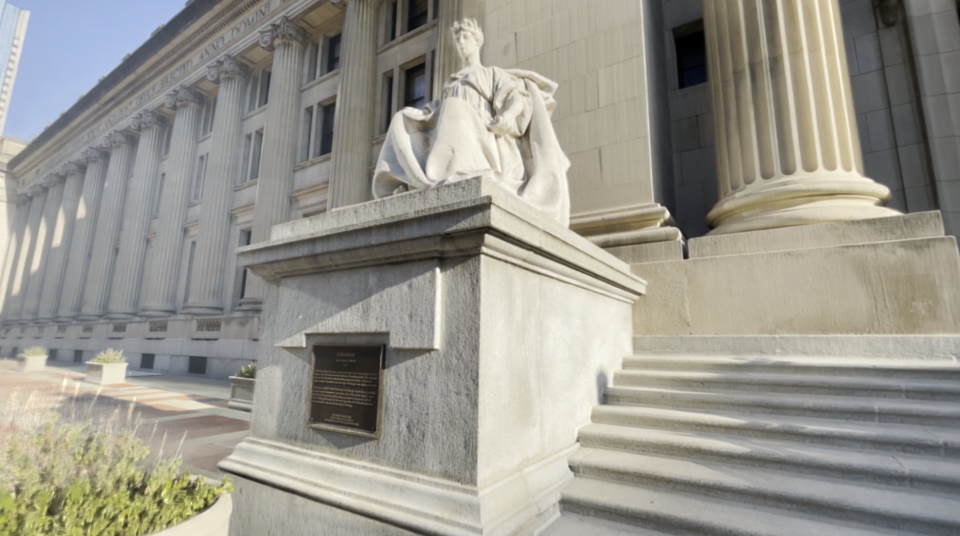}{PSNR: 30.00} & \kimg{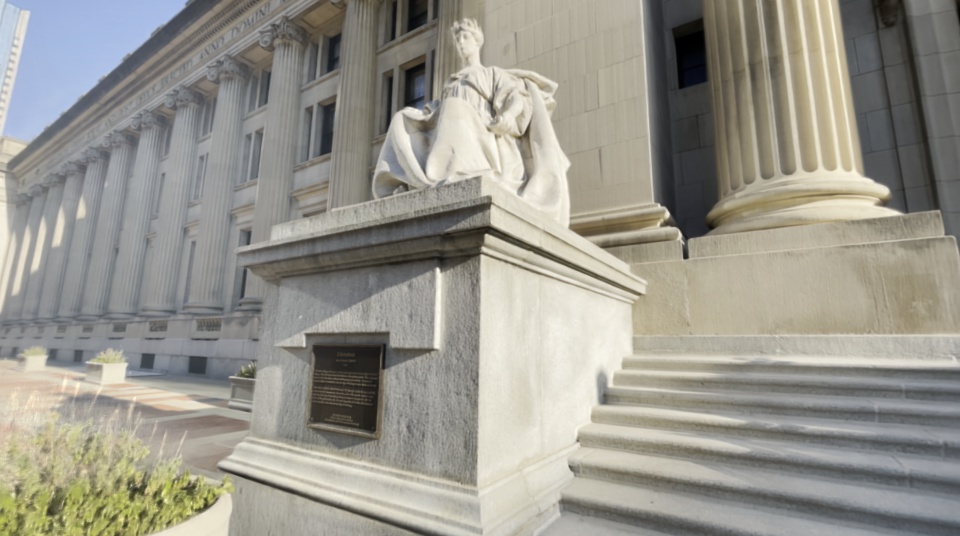}{PSNR: 30.04} \\
\kimg{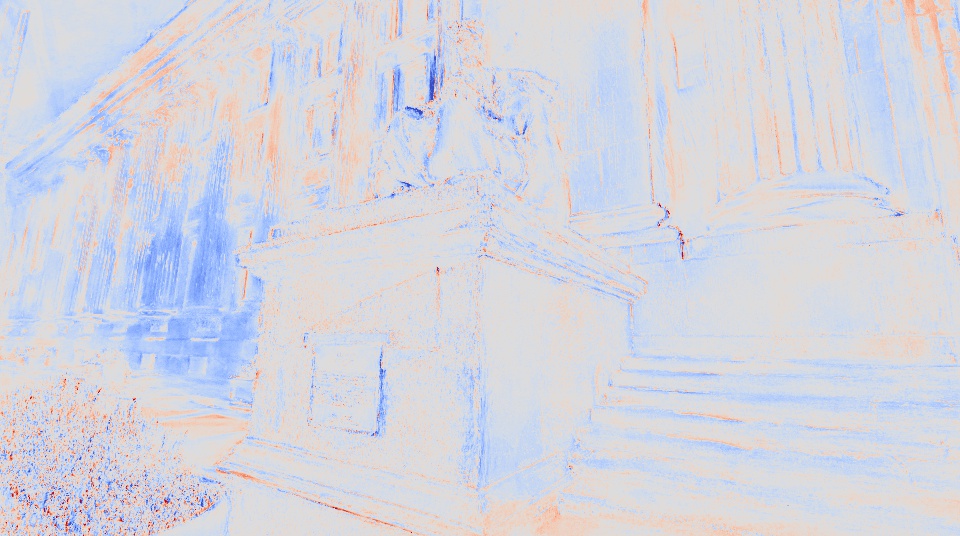}{$K\!=\!0\to2$} & \kimg{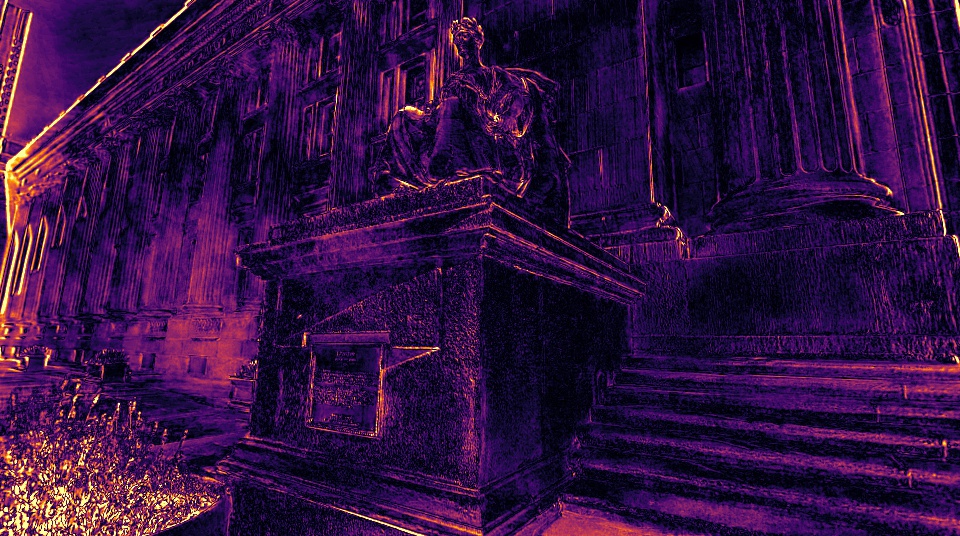}{MAE: 0.0236} & \kimg{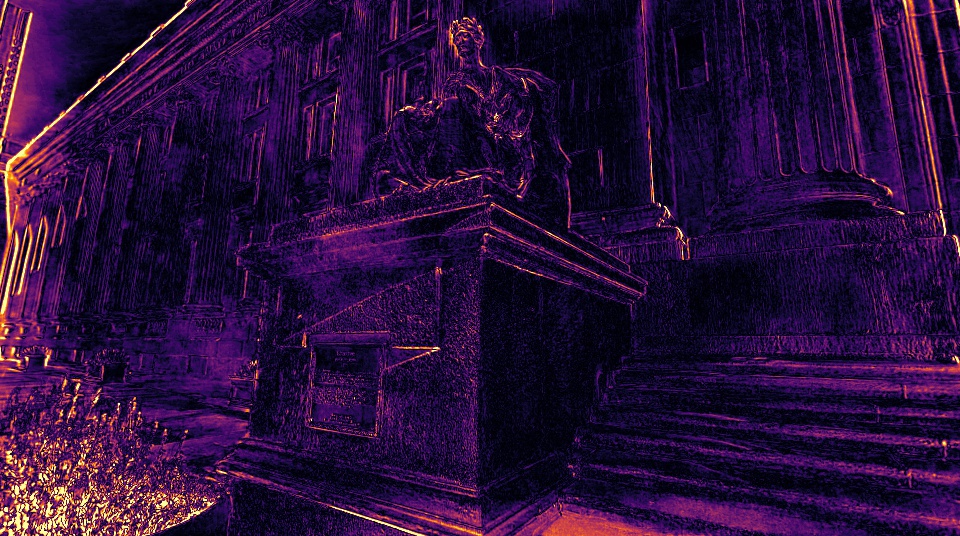}{MAE: 0.0204} & \kimg{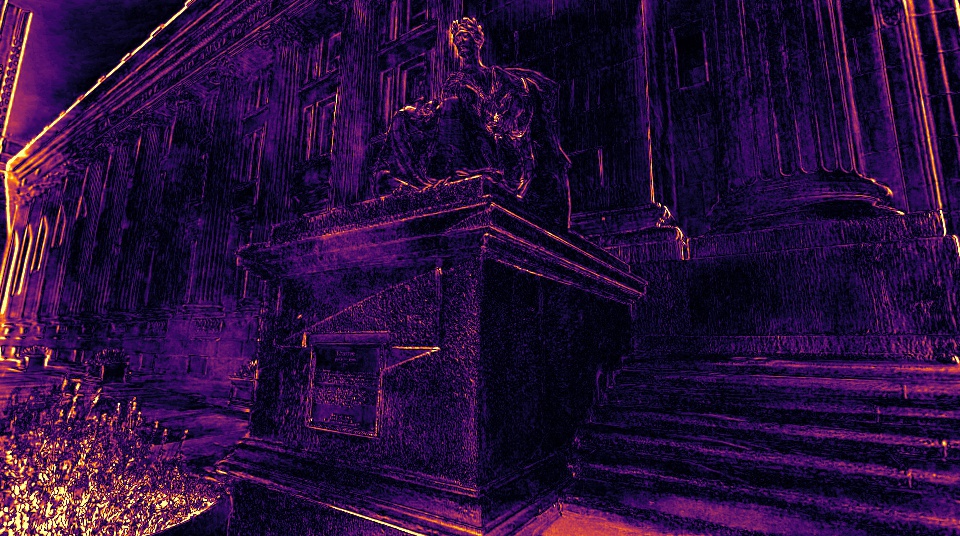}{MAE: 0.0203} \\[1pt]
\kimg{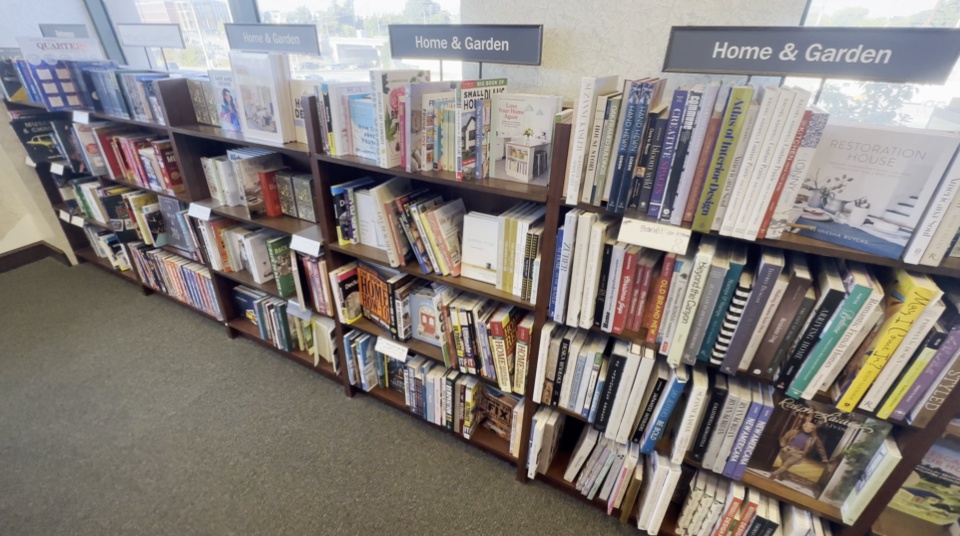}{} & \kimg{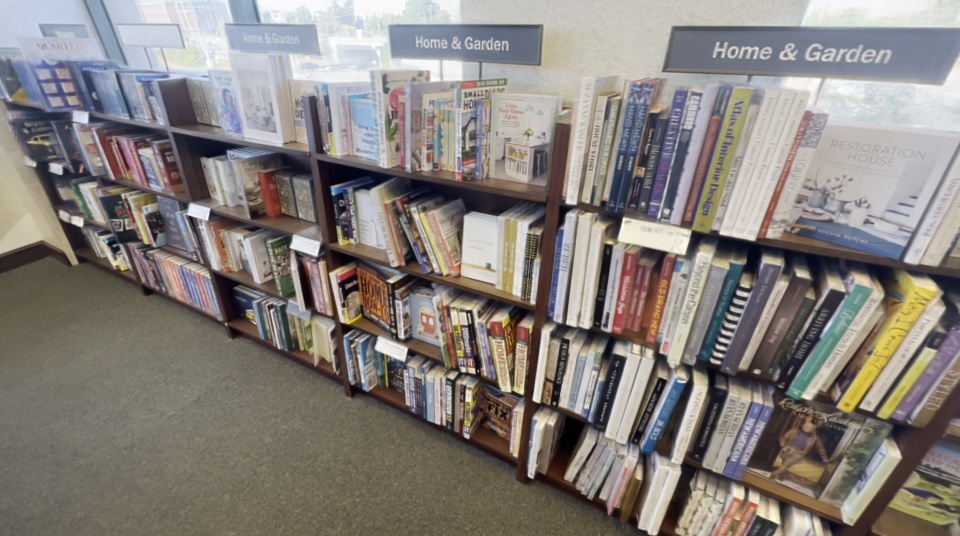}{PSNR: 28.96} & \kimg{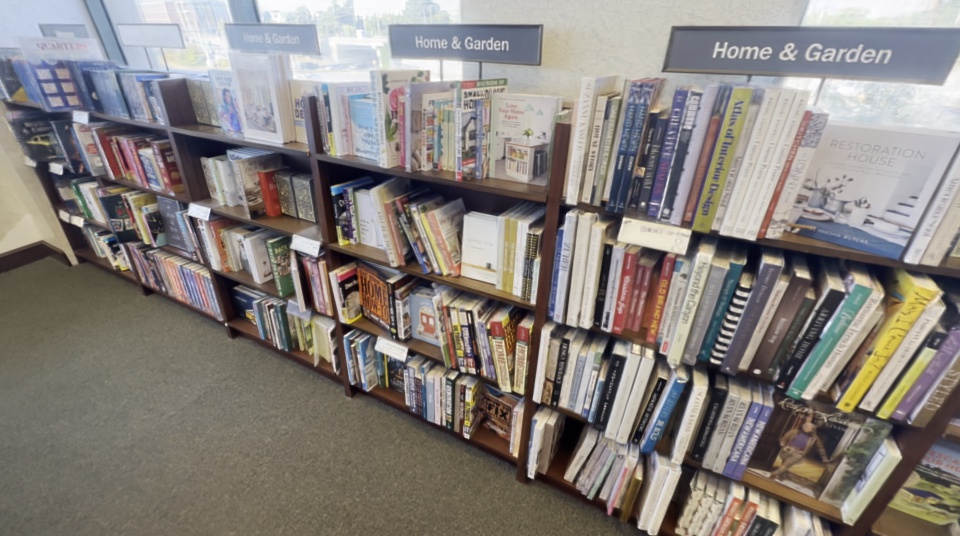}{PSNR: 30.16} & \kimg{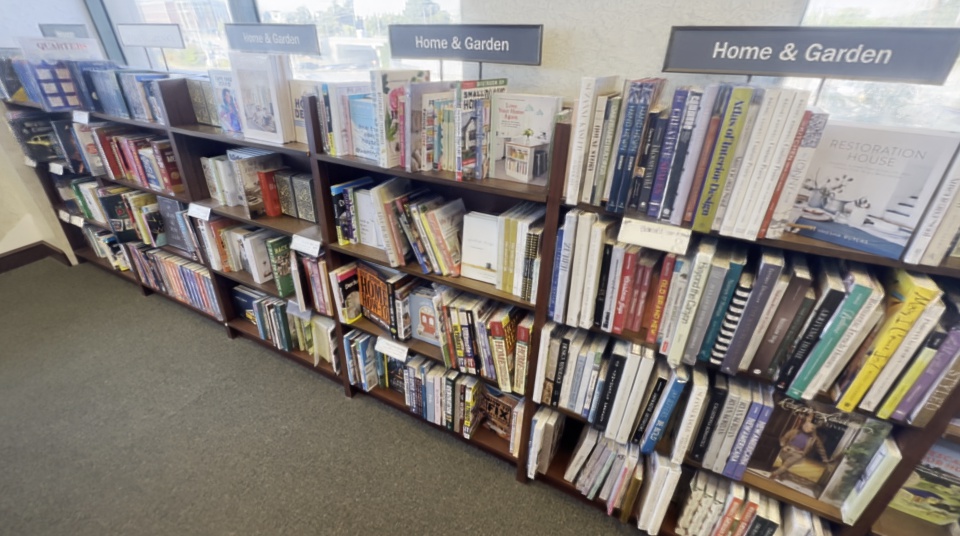}{PSNR: 30.29} \\
\kimg{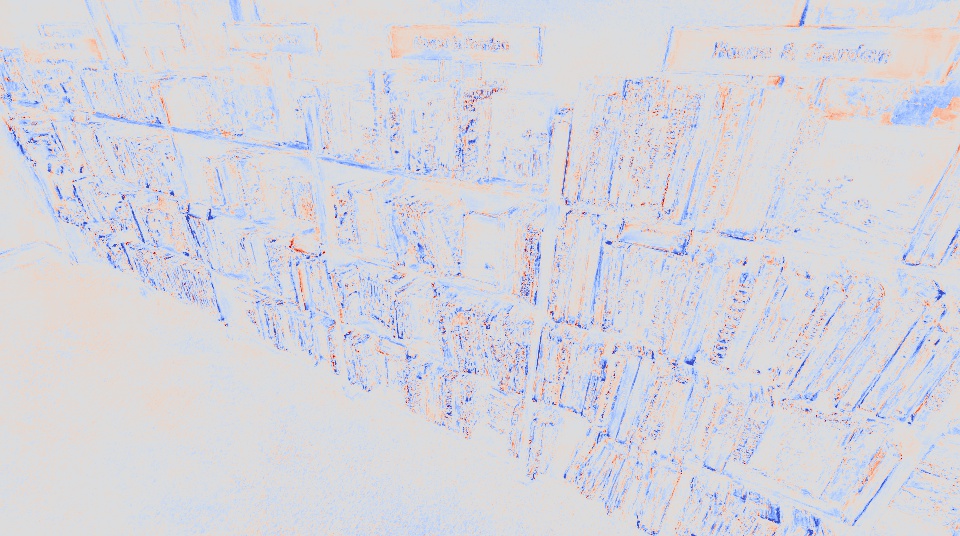}{$K\!=\!0\to2$} & \kimg{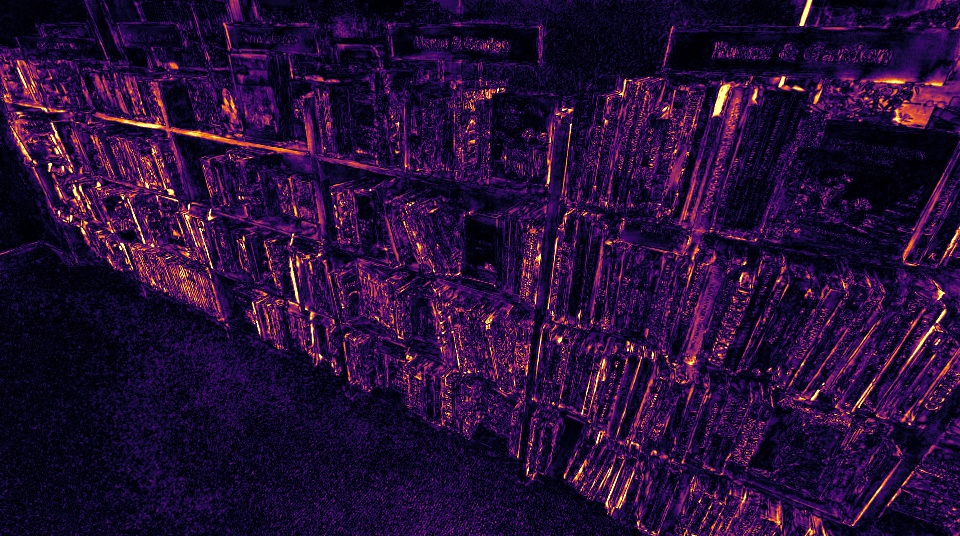}{MAE: 0.0232} & \kimg{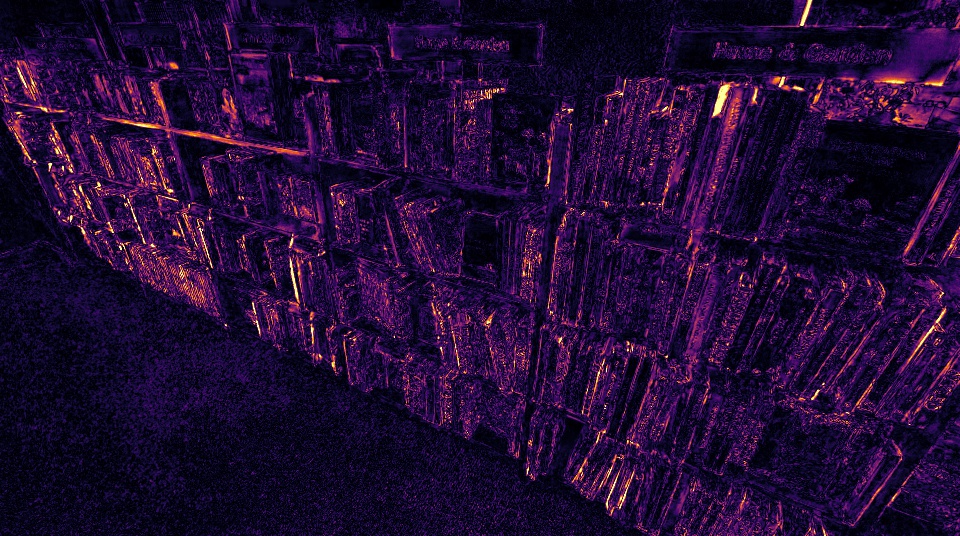}{MAE: 0.0203} & \kimg{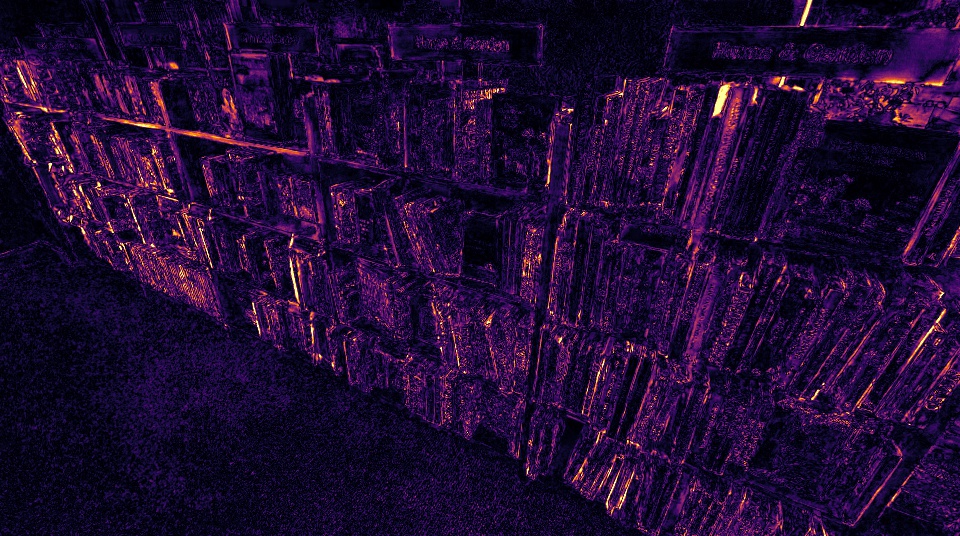}{MAE: 0.0201} \\[1pt]
\kimg{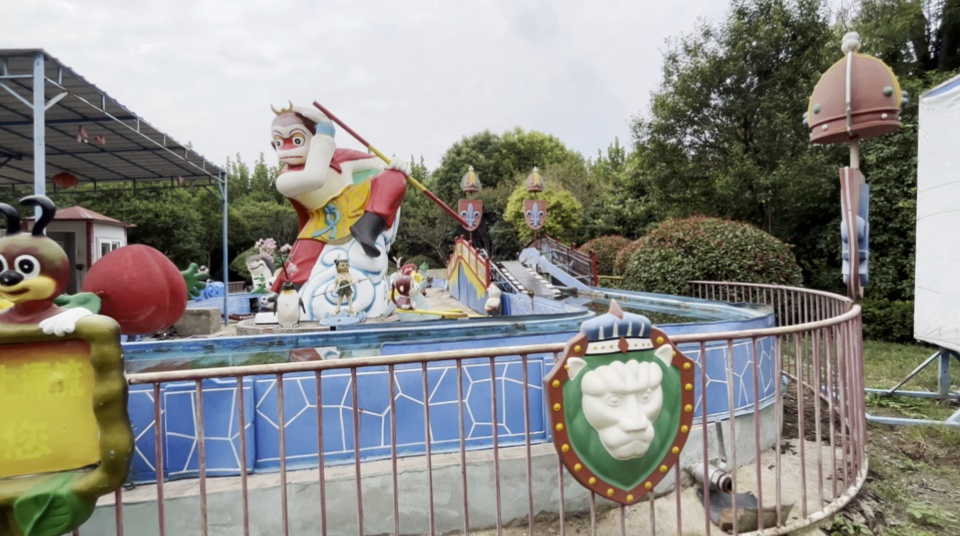}{} & \kimg{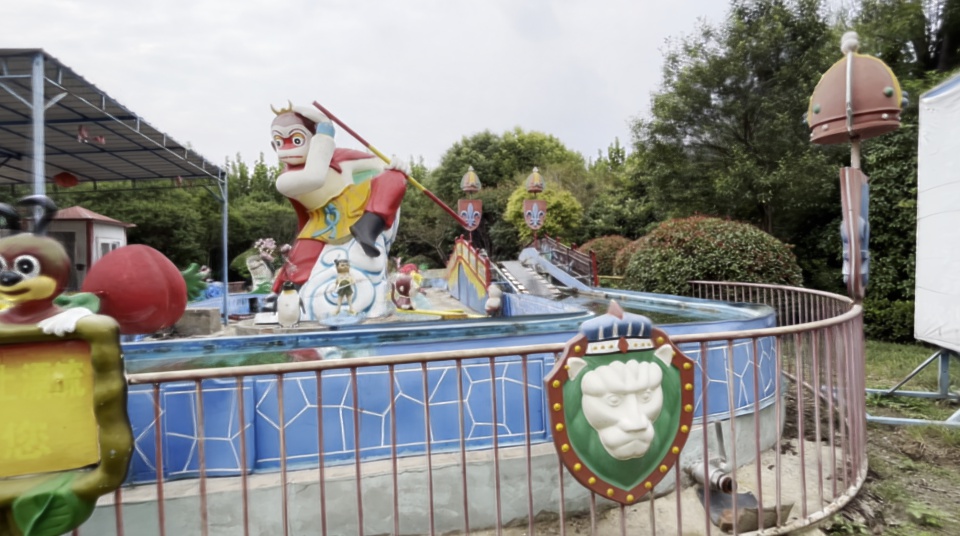}{PSNR: 28.44} & \kimg{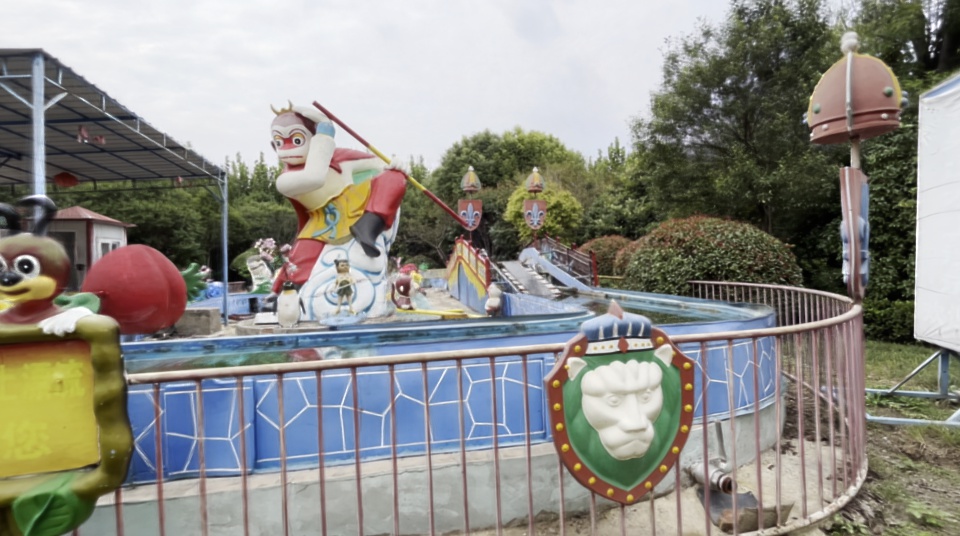}{PSNR: 29.42} & \kimg{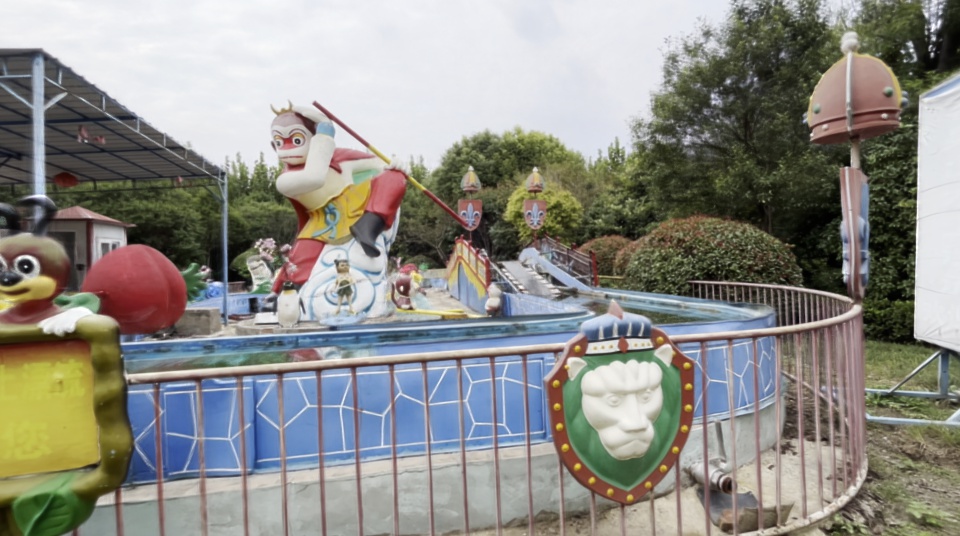}{PSNR: 29.55} \\
\kimg{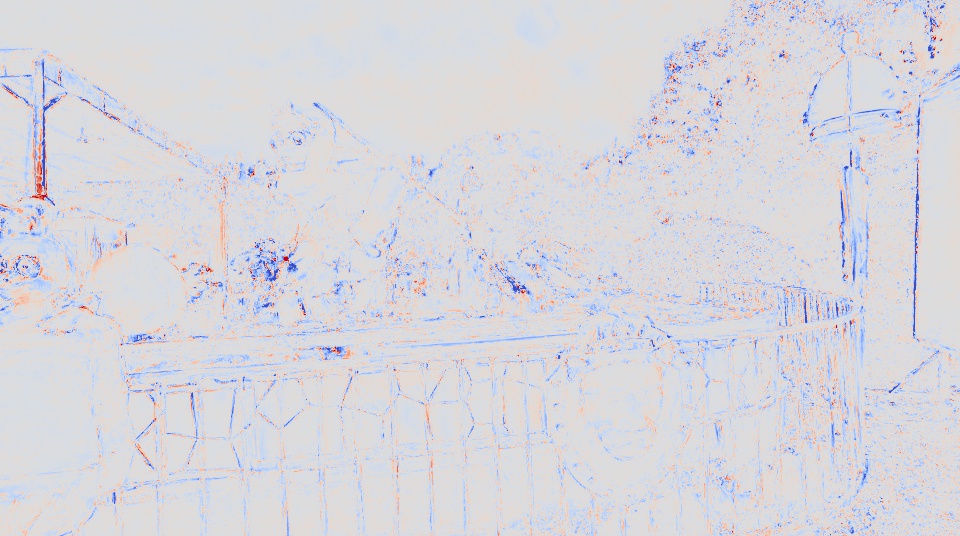}{$K\!=\!0\to2$} & \kimg{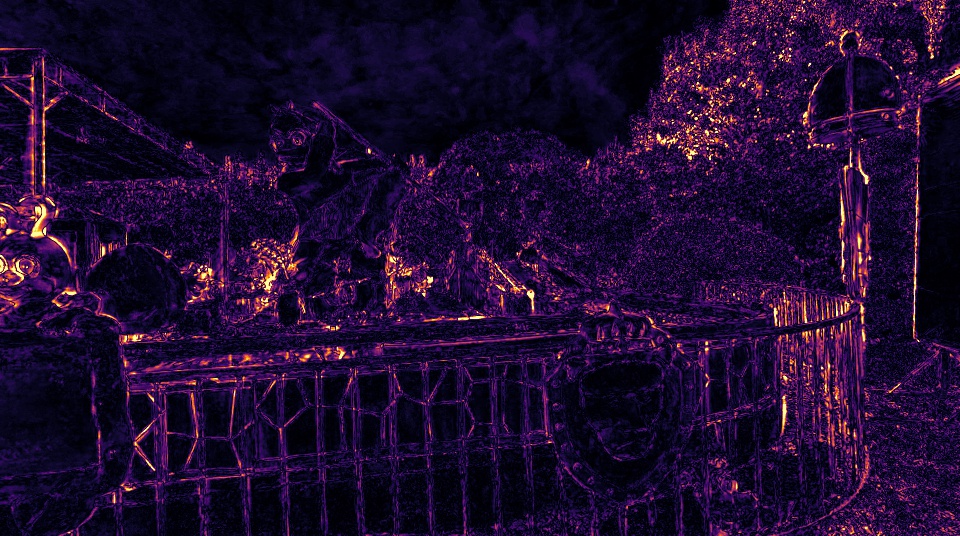}{MAE: 0.0231} & \kimg{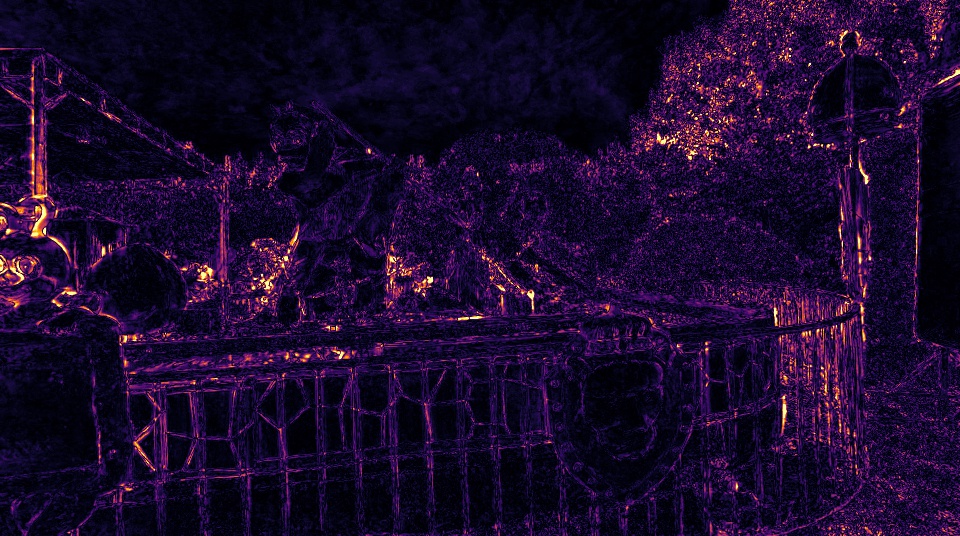}{MAE: 0.0206} & \kimg{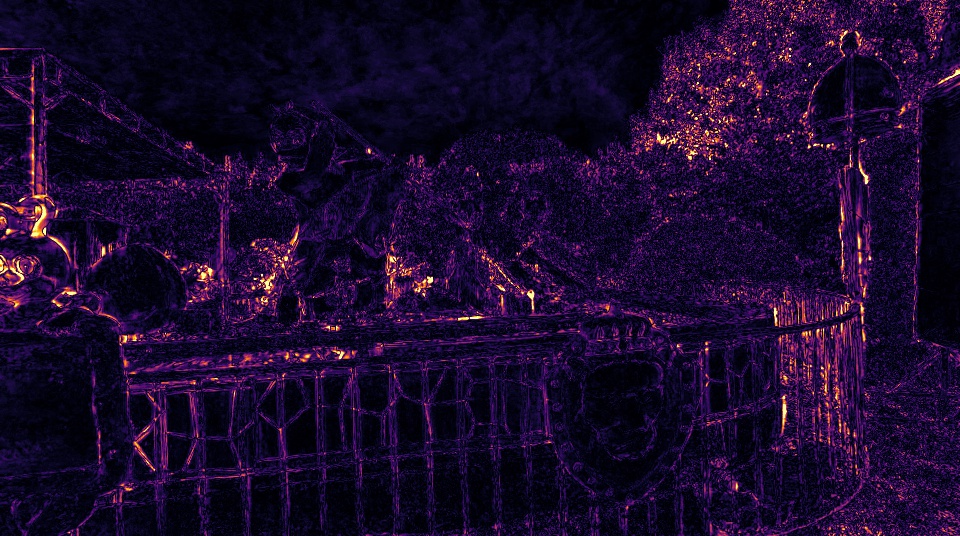}{MAE: 0.0204} \\[1pt]
\kimg{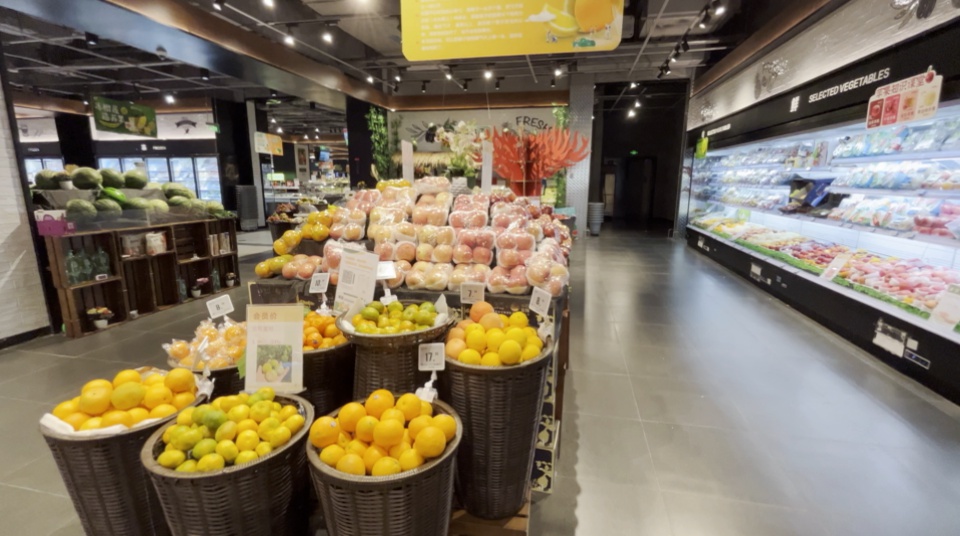}{} & \kimg{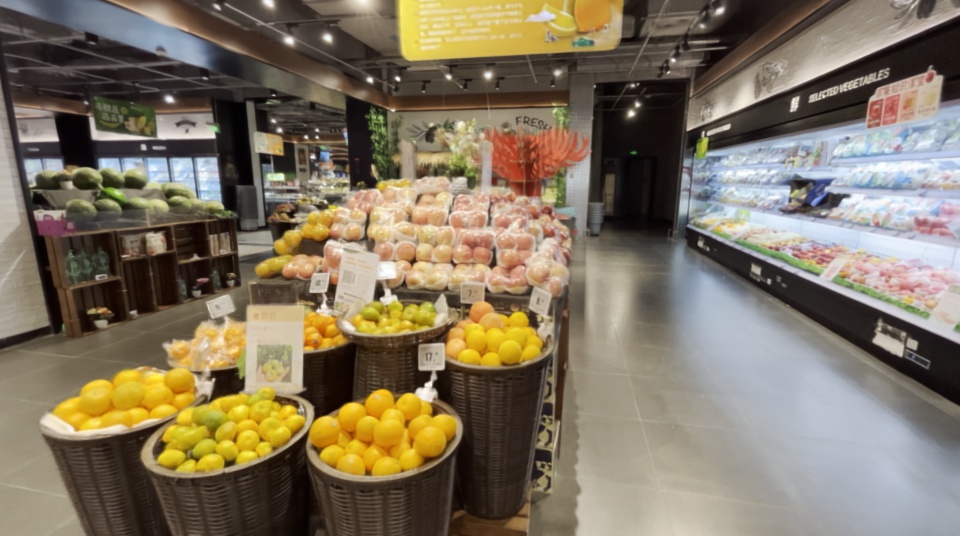}{PSNR: 31.21} & \kimg{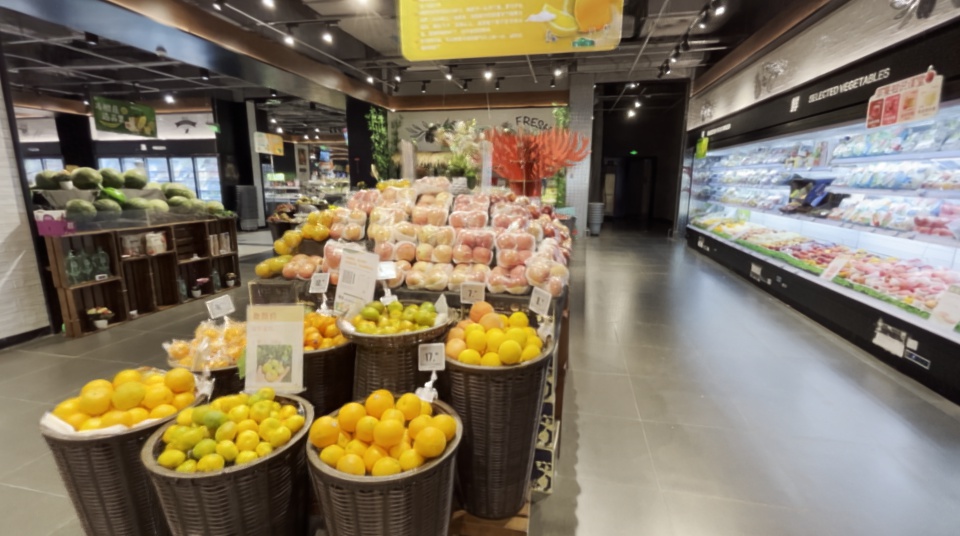}{PSNR: 32.32} & \kimg{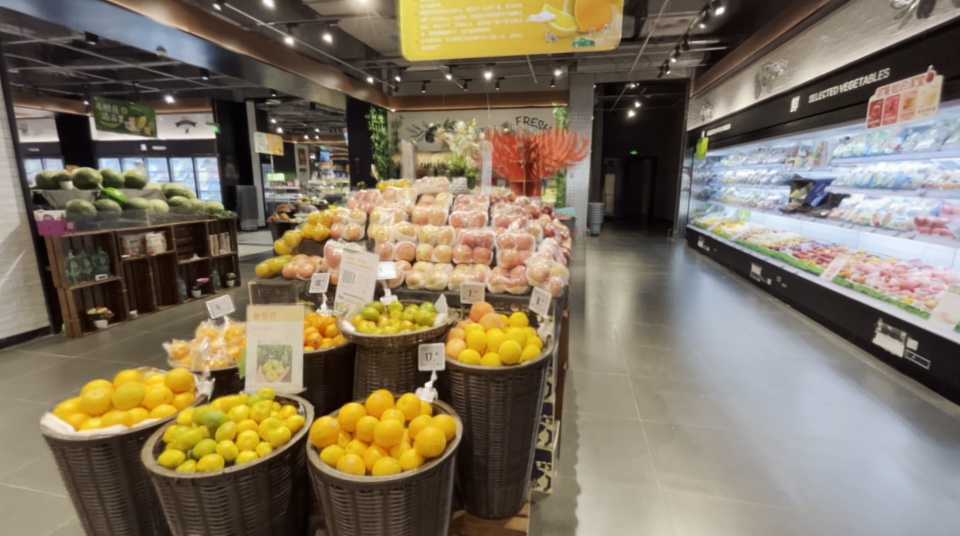}{PSNR: 32.41} \\
\kimg{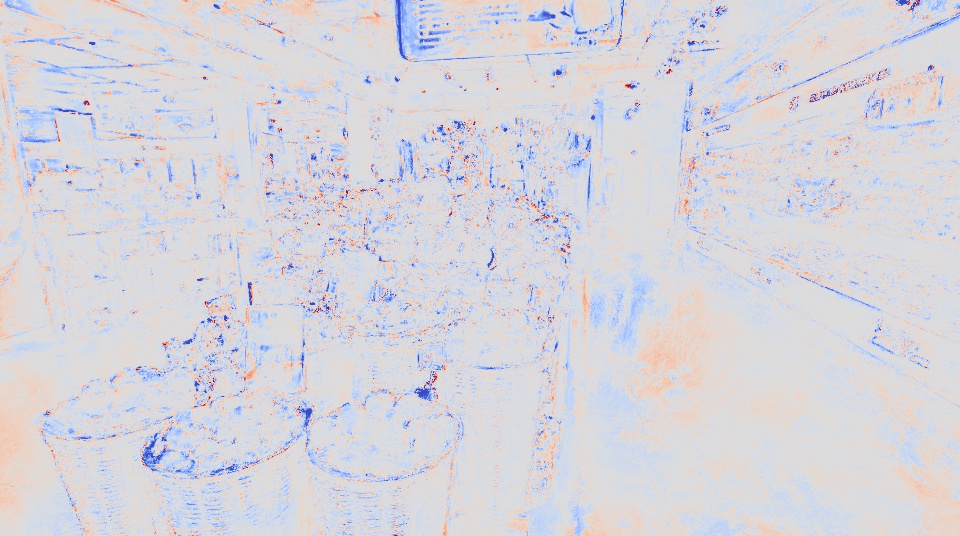}{$K\!=\!0\to2$} & \kimg{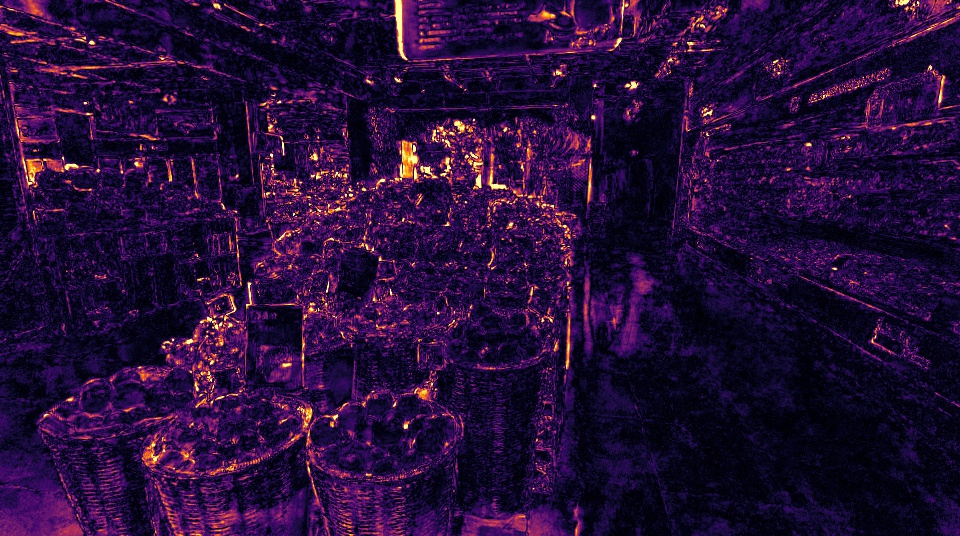}{MAE: 0.0174} & \kimg{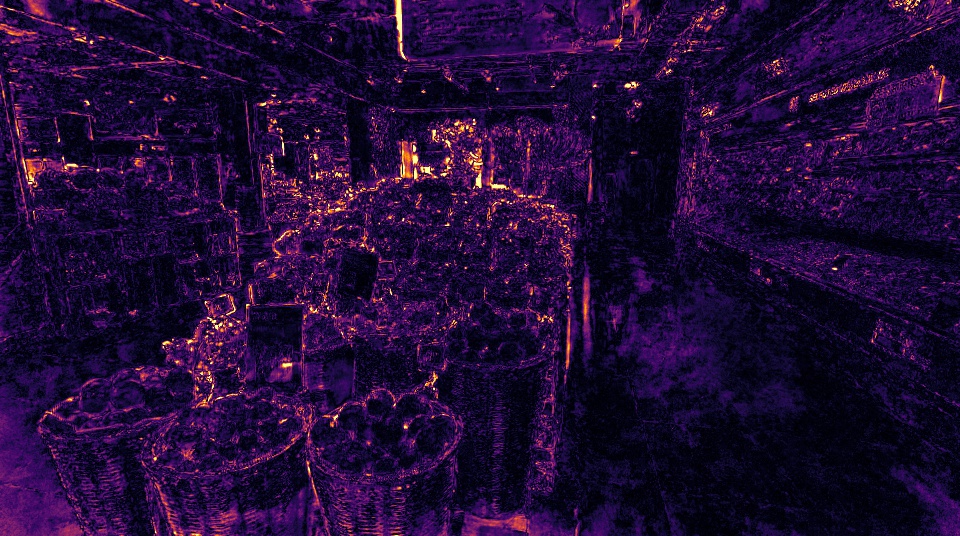}{MAE: 0.0157} & \kimg{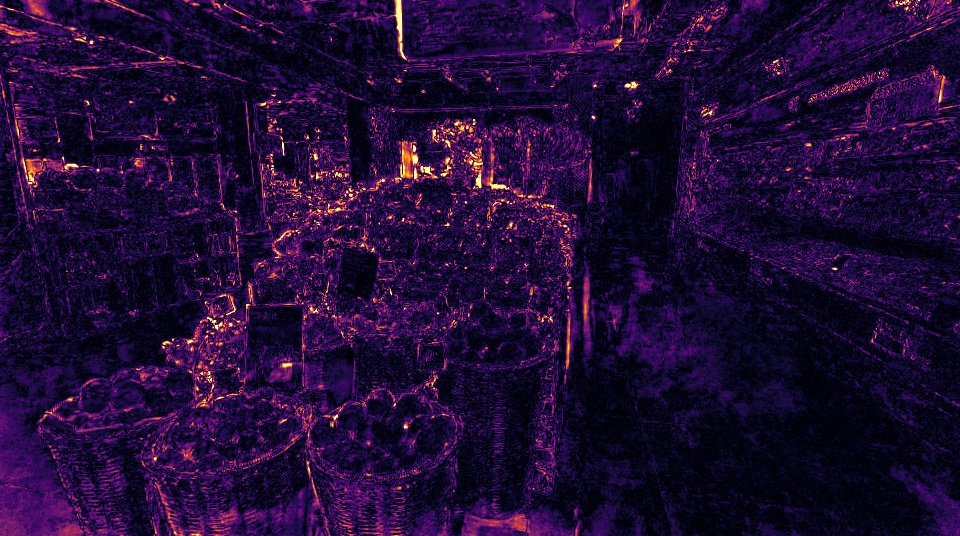}{MAE: 0.0154} \\[1pt]
\kimg{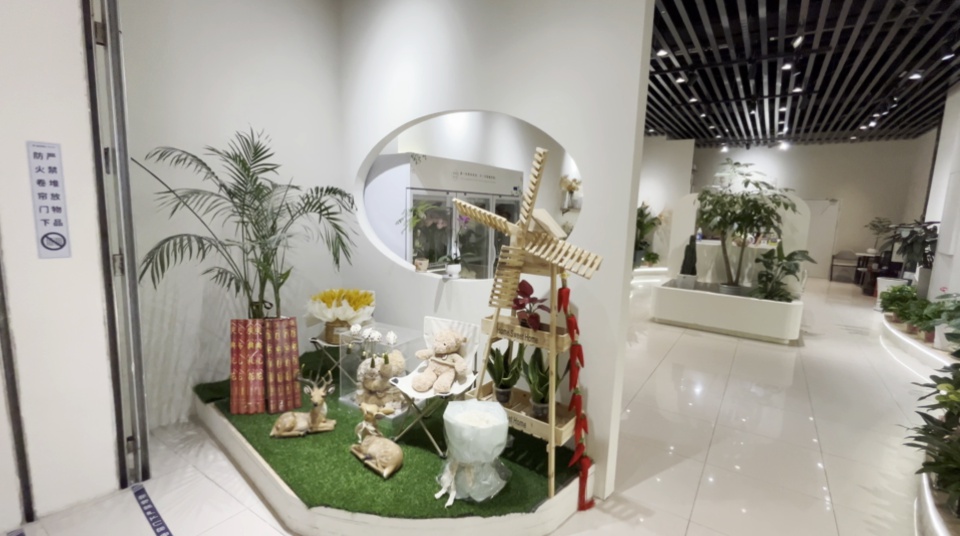}{} & \kimg{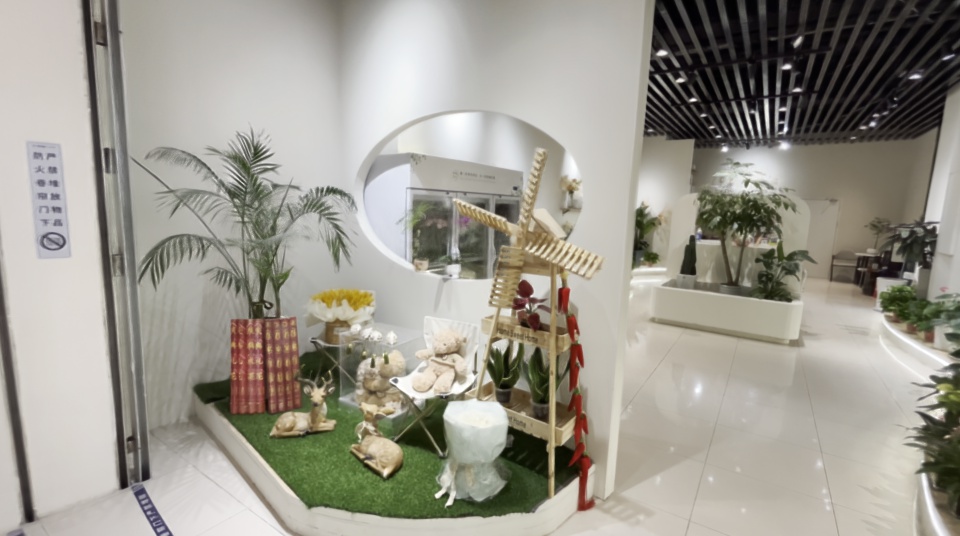}{PSNR: 31.78} & \kimg{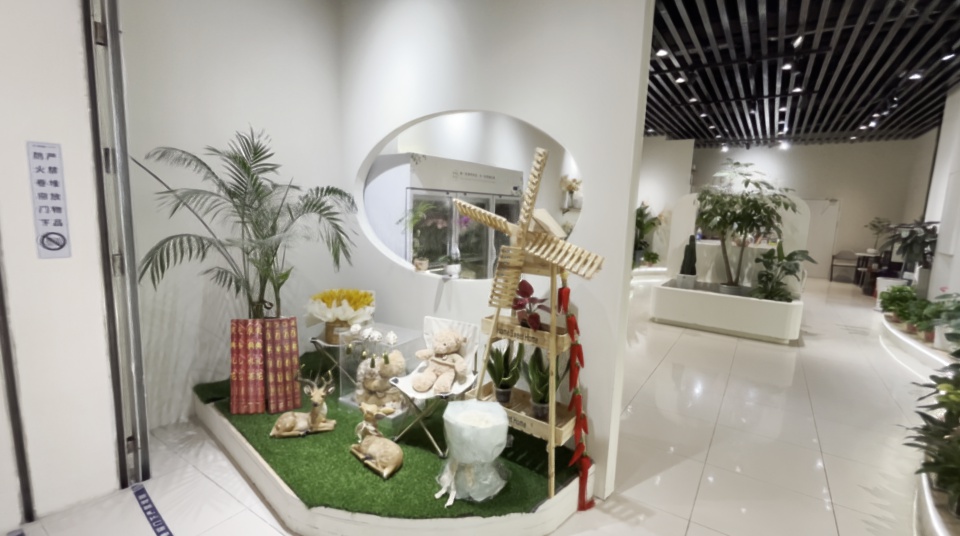}{PSNR: 32.83} & \kimg{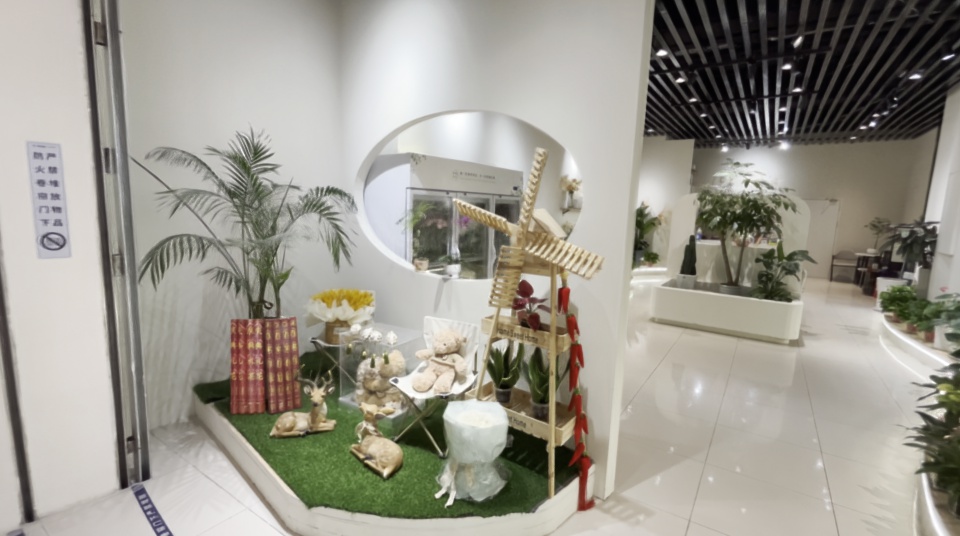}{PSNR: 33.04} \\
\kimg{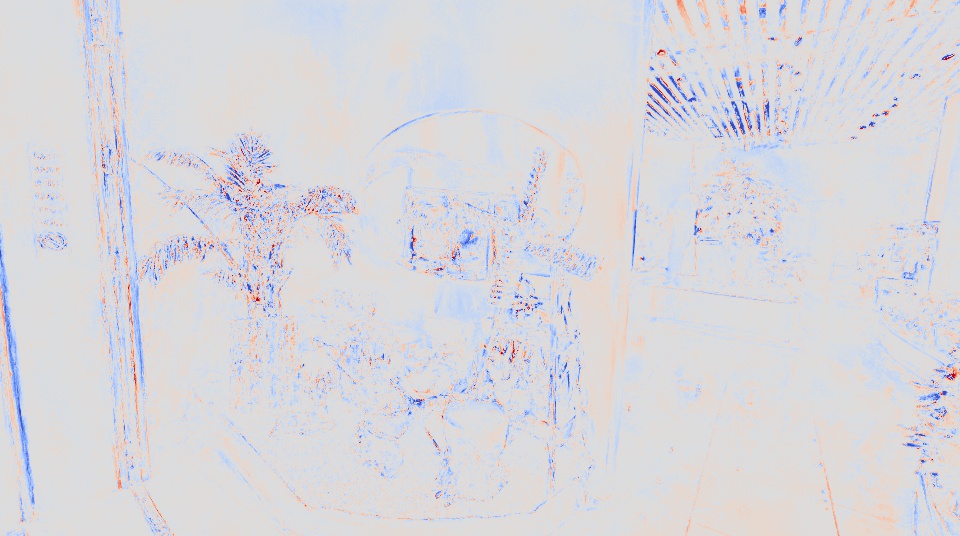}{$K\!=\!0\to2$} & \kimg{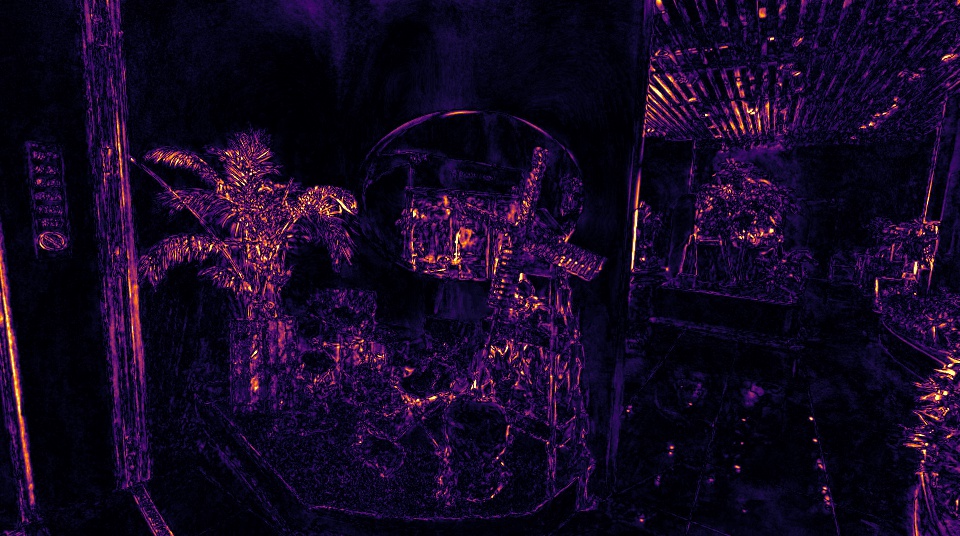}{MAE: 0.0145} & \kimg{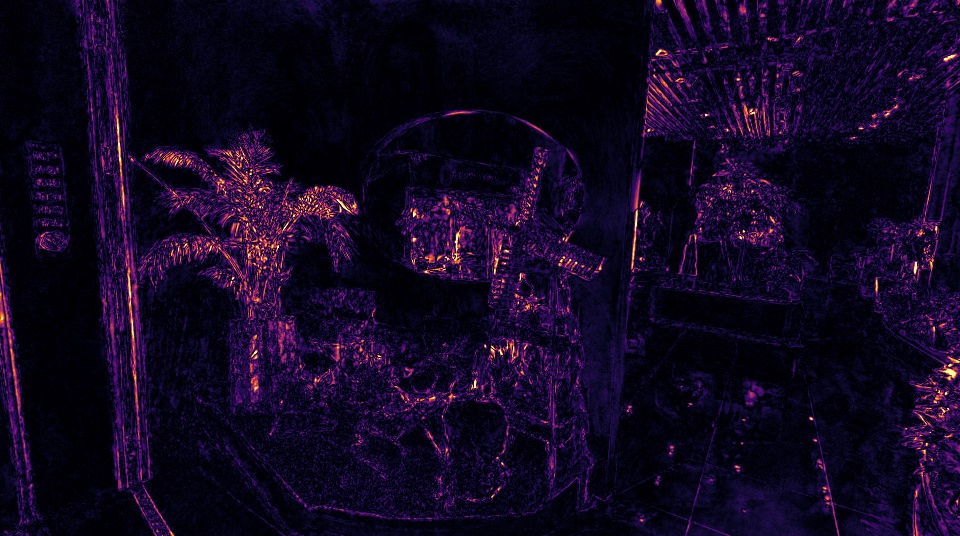}{MAE: 0.0131} & \kimg{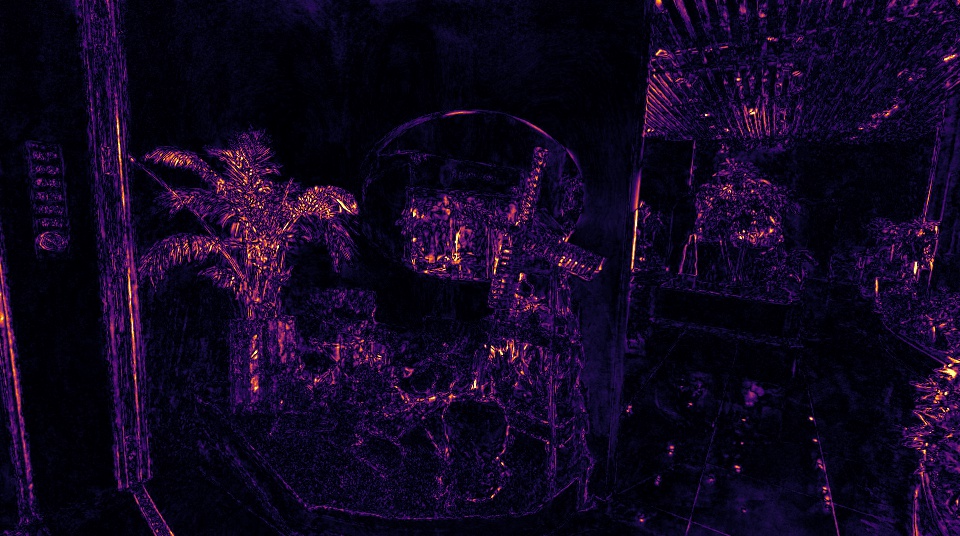}{MAE: 0.0127} \\
\end{tabular}
\vspace{-6pt}
\caption{Renderings of LoopT\textsuperscript{3} with $K\!=\!0,1,2$ looped refinement steps on five DL3DV-140 test scenes with 64 input views. The PSNR of each rendering is in its top-right corner. Below each rendering is its absolute error map with respect to the ground truth, with the mean absolute error (MAE) in the top-right corner. Brighter colors mean larger errors, and the three error maps of each scene share one color scale. Below the ground truth, blue and red mark where the error decreases and increases from $K\!=\!0$ to $K\!=\!2$. Please zoom in for details.}
\label{fig:suppl-k}
\end{figure*}

\paragraph{Qualitative results.}
\Cref{fig:suppl-k} shows renderings of five test scenes with 64 input views for $K\!=\!0,1,2$. In these views, the loop improves PSNR by 0.77 to 1.33\,dB over $K\!=\!0$. The error mainly decreases along object boundaries and fine textures such as book spines, railings and foliage, while flat regions change little. These are the details that the single-pass prediction blurs, and the loop recovers them by checking the renderings against the input views.

\paragraph{Summary.}
The looped refinement thus improves nearly every scene and test view, and its gain grows with the number of input views. The first loop brings most of the gain at about half the time of the main network (\cref{sec:suppl-cost}), and the second loop adds a small further gain with long inputs. We therefore use $K\!=\!2$ in all experiments.

\section{Extrapolated-View Results}
\label{sec:suppl-extrapolation}

\paragraph{Effect of the distance.}
\Cref{tab:extrapolation} compares all methods of \cref{tab:scene} on the extrapolated views and adds LoopT\textsuperscript{3} with restored views, whose gains are plotted in \cref{fig:extrapolation-gain}. All methods degrade as the views move away from the inputs. Without restored views, PSNR drops by 3.2 to 4.1\,dB from the nearest to the farthest group, since these views are poorly constrained by the inputs and must rely on priors.

\begin{table*}[htbp]
\centering
\footnotesize
\setlength{\tabcolsep}{7pt}
\renewcommand{\arraystretch}{1.15}
\caption{\textbf{Extrapolated-view results on DL3DV-140} (140 scenes, 1,889 held-out views, 32 input views). PSNR (dB) is grouped by the distance in frames beyond the central segment covered by the inputs (\cref{fig:traj}). All methods use the same inputs and targets, and metrics are averaged within each scene, then equally across scenes. \textbf{Restored only}: renderings of LoopT\textsuperscript{3} at the extrapolated views restored by ArtiFixer-14B, without updating the 3D scene. \textbf{LoopT\textsuperscript{3} (w/ restored views)}: reconstruction from the 32 inputs plus the restored views. The best and second-best results are in bold and underlined. Differences in the text are computed before rounding.}
\vspace{-6pt}
\begin{tabular}{lccccccc}
\toprule
& \multicolumn{5}{c}{\textbf{PSNR}$\uparrow$ by distance (frames)} & & \\
\cmidrule(lr){2-6}
\textbf{Method} & 1--10 & 11--20 & 21--40 & 41+ & All & \textbf{SSIM}$\uparrow$ & \textbf{LPIPS}$\downarrow$ \\
\#Views & 344 & 362 & 694 & 489 & 1,889 & & \\
\midrule
3DGS & 19.94 & 17.99 & 17.05 & 16.04 & 17.53 & 0.625 & 0.402 \\
Mip-Splatting & 19.81 & 17.99 & 17.03 & 16.12 & 17.52 & 0.615 & 0.409 \\
Scaffold-GS & 20.98 & 18.88 & 17.79 & 16.85 & 18.38 & 0.639 & 0.396 \\
\midrule
Long-LRM & 20.80 & 19.13 & 18.05 & 17.24 & 18.59 & 0.636 & 0.405 \\
ReSplat & 22.74 & 21.14 & 20.29 & 19.53 & 20.74 & 0.711 & 0.345 \\
tttLRM & 22.40 & 20.67 & 19.57 & 18.69 & 20.11 & 0.708 & 0.327 \\
LoopT\textsuperscript{3} (ours) & 22.97 & \underline{21.23} & 20.18 & 19.33 & 20.71 & \underline{0.724} & \underline{0.321} \\
\midrule
Restored only & \underline{22.98} & 21.09 & \underline{20.50} & \underline{19.92} & \underline{20.93} & 0.694 & 0.337 \\
LoopT\textsuperscript{3} (w/ restored views) & \textbf{23.25} & \textbf{21.69} & \textbf{20.87} & \textbf{20.14} & \textbf{21.30} & \textbf{0.728} & \textbf{0.310} \\
\bottomrule
\end{tabular}
\label{tab:extrapolation}
\end{table*}

\paragraph{Learned priors.}
Feed-forward methods hold up better than optimization-based methods on these views. Without restored views, LoopT\textsuperscript{3} reaches 20.71\,dB overall, which is 2.33\,dB above the best optimization-based method Scaffold-GS, likely because its learned prior fills in regions that the inputs barely observe. ReSplat is on par with LoopT\textsuperscript{3} in PSNR and slightly better beyond 20 frames, while LoopT\textsuperscript{3} is better within 20 frames. Among all methods without restored views, LoopT\textsuperscript{3} also has the best SSIM and LPIPS, so its renderings are the most faithful to the scene in both structure and perception.

\paragraph{Restoration alone.}
The restored images raise PSNR beyond 20 frames, where the renderings are most blurry, but give no gain within 20 frames. They also lower SSIM from 0.724 to 0.694 and raise LPIPS from 0.321 to 0.337, because the restored details are plausible but not always consistent with the scene or across views.

\paragraph{Restored views as constraints.}
Feeding the restored views back into LoopT\textsuperscript{3} gives the best result at every distance and in every metric. It reaches 21.30\,dB overall, 0.60\,dB above LoopT\textsuperscript{3} without restored views. It also surpasses the restored images by 0.37\,dB and ReSplat without restored views by 0.57\,dB, and it raises SSIM to 0.728 and lowers LPIPS to 0.310. Since the gain grows with the distance, the PSNR drop from the nearest to the farthest group shrinks from 3.64 to 3.11\,dB, so the reconstruction degrades more slowly as the views move away from the inputs.

\paragraph{Cost.}
Restored views add two steps to the reconstruction from the 32 inputs, which takes 12.1\,s (\cref{tab:cost}). ArtiFixer-14B first restores the 11 to 17 extrapolated renderings of each scene in about 44\,s, running 4 denoising steps on two GPUs and conditioning on all 32 input images. It never sees the ground-truth images of these extrapolation views. LoopT\textsuperscript{3} then reconstructs the scene again from the 43 to 49 views in 7.5\,s on average, with $K\!=\!2$ and the views split across two GPUs. The whole process thus takes about 1\,min per scene, more than ten times faster than the optimization-based methods in \cref{tab:scene}, which take 13 to 16\,min per scene.

\paragraph{Summary.}
Restored views thus help most where the inputs provide the least information. By cross-checking them against the captured views in its loop, LoopT\textsuperscript{3} outperforms both the reconstruction from the inputs alone and the restored images themselves at every distance.

\section{Inference Time and Memory}
\label{sec:suppl-cost}

\paragraph{Scaling with the number of views.}
\Cref{tab:cost} lists the inference time and peak GPU memory of LoopT\textsuperscript{3} plotted in \cref{fig:scaling}. Both grow linearly with the number of input views. Doubling the views from 16 to 32 and from 32 to 64 multiplies the time by 1.99 and 2.00 without refinement and by 2.05 and 2.08 with $K\!=\!2$. The time per input view thus stays at about 0.19\,s without refinement and between 0.37 and 0.39\,s with $K\!=\!2$.

\begin{table}[htbp]
\centering
\footnotesize
\setlength{\tabcolsep}{6pt}
\renewcommand{\arraystretch}{1.2}
\caption{\textbf{Inference time and peak GPU memory} of LoopT\textsuperscript{3} for different numbers of input views and looped refinement steps $K$.}
\vspace{-6pt}
\begin{tabular}{ccccccc}
\toprule
\multirow{2}{*}{\textbf{Views}} & \multicolumn{3}{c}{\textbf{Time (s)}} & \multicolumn{3}{c}{\textbf{Memory (GiB)}} \\
\cmidrule(lr){2-4}\cmidrule(lr){5-7}
& $K\!=\!0$ & $K\!=\!1$ & $K\!=\!2$ & $K\!=\!0$ & $K\!=\!1$ & $K\!=\!2$ \\
\midrule
16 & 3.11 & 4.51 & 5.90 & 11.9 & 17.7 & 18.1 \\
32 & 6.19 & 9.14 & 12.07 & 21.5 & 32.5 & 33.2 \\
64 & 12.35 & 18.76 & 25.08 & 40.6 & 62.0 & 63.5 \\
\bottomrule
\end{tabular}
\label{tab:cost}
\end{table}

\paragraph{Cost of each loop.}
\Cref{tab:cost-breakdown} splits the time into the main network and each looped refinement step. Each step costs 45 to 52\% of the main network, because the fast weights are computed once and only read by the refinement network. The refinement network takes 82 to 92\% of each step, and its time doubles with the number of views. The leave-one-out rendering is the only part that grows faster, by about 3.4$\times$ per doubling of the views, since each view is rendered from the Gaussians of all other views. It still takes only 1.14\,s per step with 64 views, which is 9\% of the total time with $K\!=\!2$, so the total time still grows linearly.

\begin{table}[htbp]
\centering
\small
\setlength{\tabcolsep}{5pt}
\renewcommand{\arraystretch}{1.2}
\caption{\textbf{Breakdown of the inference time} (s) of LoopT\textsuperscript{3}. \textbf{Main}: the main network, \ie, $K\!=\!0$ in \cref{tab:cost}. \textbf{Per loop step}: the time added by each looped refinement step, split into the leave-one-out rendering and the refinement network. The total time with $K$ steps in \cref{tab:cost} differs from Main $+\,K \times$ Total by at most 0.05\,s.}
\vspace{-6pt}
\resizebox{\columnwidth}{!}{%
\begin{tabular}{ccccc}
\toprule
\multirow{2}{*}{\textbf{Views}} & \multirow{2}{*}{\textbf{Main}} & \multicolumn{3}{c}{\textbf{Per loop step}} \\
\cmidrule(lr){3-5}
& & Total & Leave-one-out render & Refinement network \\
\midrule
16 & 3.11  & 1.40 & 0.10 & 1.29 \\
32 & 6.19  & 2.94 & 0.34 & 2.60 \\
64 & 12.35 & 6.36 & 1.14 & 5.22 \\
\bottomrule
\end{tabular}
}
\label{tab:cost-breakdown}
\end{table}

\paragraph{Memory.}
The peak memory grows by about 0.60\,GiB per input view without refinement and 0.95\,GiB per view with $K\!=\!2$. The linear fits intercept at 2.4 and 3.0\,GiB, which mostly hold the model weights. The first refinement step adds about 50\% memory, because it keeps the fast weights and the intermediate tensors of the refinement network. The second step reuses this memory and adds only 0.4 to 1.5\,GiB, so the second step mainly costs time and needs almost no additional GPU memory.

\paragraph{Summary.}
The cost of LoopT\textsuperscript{3} is thus dominated by parts that scale linearly with the number of views, and the only superlinear part stays small. With 64 views and $K\!=\!2$, LoopT\textsuperscript{3} reconstructs a scene in 25.1\,s with 63.5\,GiB of memory. This is over 30$\times$ faster than the optimization-based methods in \cref{tab:scene}, which take 13 to 16\,min per scene.

\section{Further Comparison with ReSplat}
\label{sec:suppl-resplat}

\paragraph{Common subset.}
With 64 input views, ReSplat runs out of GPU memory on 8 of the 140 DL3DV-140 scenes, so \cref{tab:scene} gives no 64-view DL3DV-140 result for it. We therefore compare the two methods on the other 132 scenes, where ReSplat fits into an 80\,GB H100 GPU with a peak memory of 67.0 to 77.7\,GiB. On these scenes, \cref{tab:resplat} compares both methods with 16, 32 and 64 input views, using the same input and test views as in \cref{tab:scene}.

\begin{table}[htbp]
\centering
\footnotesize
\setlength{\tabcolsep}{3.45pt}
\renewcommand{\arraystretch}{1.15}
\caption{\textbf{Comparison with ReSplat on the 132 DL3DV-140 scenes} that ReSplat can process with 64 input views. Metrics are averaged within each scene, then equally across the 132 scenes. The 64-view row of LoopT\textsuperscript{3} uses the model trained further with 64 input views (\cref{sec:suppl-training}). $\Delta$PSNR: gain of LoopT\textsuperscript{3} over ReSplat, with its 95\% scene-level bootstrap confidence interval.}
\vspace{-6pt}
\begin{tabular}{clcccc}
\toprule
\textbf{Views} & \textbf{Method} & \textbf{PSNR}$\uparrow$ & \textbf{SSIM}$\uparrow$ & \textbf{LPIPS}$\downarrow$ & $\boldsymbol{\Delta}$\textbf{PSNR} \\
\midrule
\multirow{2}{*}{16}
& ReSplat & 23.29 & 0.760 & 0.289 & -- \\
& LoopT\textsuperscript{3} (ours) & \textbf{24.28} & \textbf{0.804} & \textbf{0.238} & +0.99 {\scriptsize[0.88, 1.11]} \\
\midrule
\multirow{2}{*}{32}
& ReSplat & 24.55 & 0.796 & 0.251 & -- \\
& LoopT\textsuperscript{3} (ours) & \textbf{25.92} & \textbf{0.843} & \textbf{0.200} & +1.37 {\scriptsize[1.23, 1.51]} \\
\midrule
\multirow{2}{*}{64}
& ReSplat & 25.16 & 0.815 & 0.233 & -- \\
& LoopT\textsuperscript{3} (ours) & \textbf{26.96} & \textbf{0.867} & \textbf{0.176} & +1.80 {\scriptsize[1.62, 1.97]} \\
\bottomrule
\end{tabular}
\label{tab:resplat}
\end{table}

\paragraph{Quality with 64 views.}
On these 132 scenes, LoopT\textsuperscript{3} reaches 26.96\,dB with 64 views, which is 1.80\,dB above ReSplat with a 95\% confidence interval of [1.62, 1.97]\,dB. It is better than ReSplat on 127 of the 132 scenes in PSNR, and on 128 and 129 scenes in SSIM and LPIPS. With a median gain of 1.67\,dB per scene, its advantage is consistent across scenes rather than driven by a few of them.

\paragraph{Growth with the number of views.}
On the same scenes, the gap between the two methods widens from 0.99\,dB with 16 views to 1.37 and 1.80\,dB with 32 and 64 views. From 32 to 64 views, ReSplat gains only 0.61\,dB and becomes worse on 13 scenes, while LoopT\textsuperscript{3} gains 1.04\,dB and improves all 132 scenes. This faster growth does not come from the further training with 64 views, since the 32-view model of LoopT\textsuperscript{3} also gains 1.00\,dB with 64 views. Part of the growth of LoopT\textsuperscript{3} comes from the loop, whose gain over the single pass rises from 0.26\,dB with 32 views to 0.41\,dB with 64 views (\cref{tab:psnr-k}).

\paragraph{Excluded scenes.}
The 8 excluded scenes are easier than the others for both methods. LoopT\textsuperscript{3} reaches 31.30\,dB on them with 64 views, which is 4.34\,dB above its average on the other 132 scenes. ReSplat reaches 28.33\,dB on them with 32 views, 3.78\,dB above its own average on the other scenes. Their views likely overlap strongly, which makes these scenes easy to reconstruct. Strong overlap also raises the memory of ReSplat, since its memory grows with the number of input views that see each Gaussian (\cref{sec:exp-zeroshot}).

\paragraph{Summary.}
On the scenes that ReSplat can process with 64 views, LoopT\textsuperscript{3} outperforms it by 1.80\,dB, and the gap grows with the number of input views. LoopT\textsuperscript{3} thus makes better use of additional input views than ReSplat.

\section{Ablation Study}
\label{sec:suppl-ablation}

We ablate LoopT\textsuperscript{3} in two ways. Inference-time ablations change one input of the loop in the trained model, and a controlled training ablation trains the model with and without the loop from the same initialization.

\begin{figure}[htbp]
\centering
\includegraphics[width=\linewidth]{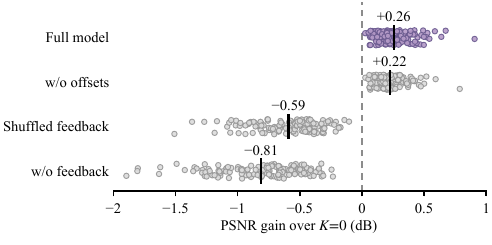}
\caption{\textbf{Per-scene PSNR gain over the single pass} in the inference-time ablations on DL3DV-140 with 32 input views. Each dot is one of the 140 scenes and shows the PSNR of the final output with $K\!=\!2$ minus that of the unmodified single pass with $K\!=\!0$. Black ticks mark the means. Without feedback or with shuffled feedback, the loop lowers PSNR in every scene.}
\label{fig:ablation-feedback}
\end{figure}

\paragraph{Inference-time ablations.}
We run LoopT\textsuperscript{3} with $K\!=\!2$ on DL3DV-140 with 32 input views as in \cref{tab:scene}, changing one input of the loop at a time. Without feedback, $\mathrm{Enc}$ in \cref{eq:refine} still receives the Gaussians and the input views but neither the residuals $\mathbf{r}^{(k)}$ nor the accumulated opacity $\mathbf{a}^{(k)}$. Shuffled feedback gives each view the residual and the accumulated opacity of another input view of the same scene. Without offsets, we set the free 3D offsets to zero in every rendering, including those for the residuals, so each Gaussian center stays on its pixel ray. \Cref{tab:ablation-inference} lists the results, and \cref{fig:ablation-feedback} shows the gain of each variant over $K\!=\!0$ in every scene.

\begin{table}[htbp]
\centering
\footnotesize
\setlength{\tabcolsep}{2.24pt}
\renewcommand{\arraystretch}{1.15}
\caption{\textbf{Inference-time ablations of LoopT\textsuperscript{3}} on DL3DV-140 with 32 input views. Each variant changes one input of the loop. Metrics are averaged within each scene, then equally across the 140 scenes. $\Delta$PSNR: difference from the full model with $K\!=\!2$, with its 95\% scene-level bootstrap confidence interval. Differences in the text are computed before rounding.}
\vspace{-6pt}
\begin{tabular}{lccccc}
\toprule
\textbf{Variant} & $\boldsymbol{K}$ & \textbf{PSNR}$\uparrow$ & \textbf{SSIM}$\uparrow$ & \textbf{LPIPS}$\downarrow$ & $\boldsymbol{\Delta}$\textbf{PSNR} \\
\midrule
Full model & 0 & 25.91 & 0.845 & 0.197 & $-$0.26 {\scriptsize[$-$0.28, $-$0.23]} \\
Full model & 2 & \textbf{26.17} & \textbf{0.848} & \textbf{0.195} & -- \\
\midrule
w/o feedback & 2 & 25.10 & 0.832 & 0.204 & $-$1.07 {\scriptsize[$-$1.14, $-$0.99]} \\
Shuffled feedback & 2 & 25.32 & 0.834 & 0.204 & $-$0.85 {\scriptsize[$-$0.91, $-$0.78]} \\
w/o offsets & 2 & 26.14 & 0.847 & 0.197 & $-$0.03 {\scriptsize[$-$0.04, $-$0.03]} \\
\bottomrule
\end{tabular}
\label{tab:ablation-inference}
\end{table}

\paragraph{Residual feedback.}
Without feedback, the PSNR of the final output drops from 26.17 to 25.10\,dB, 0.81\,dB below the single pass with $K\!=\!0$. The loop still runs twice but now makes all 140 scenes worse than the single pass, so its gain comes from the residuals rather than from the extra computation. Shuffled feedback keeps real residuals from the same scene and loop, but their errors no longer match the pixels of each view. The final output is then still 0.59\,dB below the single pass and worse in every scene, recovering only 0.22 of the 1.07\,dB lost without feedback. The loop thus uses where each view is rendered wrongly, not merely whether an error exists. Leave-one-out residuals are therefore the key to the gain of the loop.

\paragraph{Free offsets.}
Without offsets, the PSNR of the final output is only 0.03\,dB lower, although the drop occurs in 134 of the 140 scenes. The final output still exceeds the single pass in every scene, by 0.22\,dB on average. Most of the gain of the loop thus comes from updating the other Gaussian parameters, while the free offsets add a small but consistent improvement in all three metrics.

\begin{figure}[htbp]
\centering
\includegraphics[width=\linewidth]{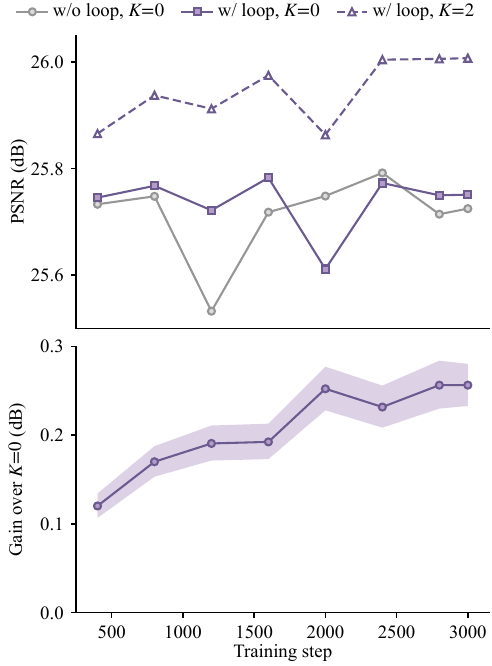}
\caption{\textbf{Training with and without the loop} on DL3DV-140 with 32 input views. The top panel shows the PSNR of the two models in \cref{tab:ablation-training} during training. Solid lines show the single pass with $K\!=\!0$, and the dashed line shows the final output with $K\!=\!2$ of the model trained with the loop. The bottom panel shows the gain of this final output over the single pass of the same model, with its 95\% scene-level bootstrap confidence interval shaded.}
\label{fig:ablation-training}
\end{figure}

\paragraph{Training with the loop.}
The ablations above test the trained model. To see how the gain of the loop develops in training, we train two models from the released tttLRM model~\cite{wang2026tttlrm} with the same data and optimizer. One model trains only the single pass with all losses on $K\!=\!0$, while the other is LoopT\textsuperscript{3} trained with $K\!=\!2$ as in \cref{sec:training}. Both models use 32 input views at $536\times960$ and see the same 4 scenes, frames and target views at every step. They train for 3000 steps at a constant learning rate, and we evaluate them on DL3DV-140 with 32 input views every 400 steps and at step 3000. \Cref{fig:ablation-training} and \cref{tab:ablation-training} show the PSNR of both models at every evaluated checkpoint.

\begin{table}[htbp]
\centering
\footnotesize
\setlength{\tabcolsep}{9.80pt}
\renewcommand{\arraystretch}{1.15}
\caption{\textbf{PSNR of two models trained from tttLRM with and without the loop} on DL3DV-140 with 32 input views. Both models start from the released tttLRM model and see the same scenes, frames and target views at every step. w/o loop: only the single pass is trained, with all losses on $K\!=\!0$. w/ loop: LoopT\textsuperscript{3} trained with $K\!=\!2$. Avg.: mean over the last three checkpoints at steps 2400, 2800 and 3000, since single checkpoints fluctuate under the constant learning rate. PSNR is averaged within each scene, then equally across the 140 scenes. $\Delta$PSNR: gain of $K\!=\!2$ over $K\!=\!0$ for the model trained with the loop, with its 95\% scene-level bootstrap confidence interval, computed before rounding.}
\vspace{-6pt}
\begin{tabular}{ccccc}
\toprule
\multirow{2}{*}{\textbf{Step}} & \textbf{w/o loop} & \multicolumn{2}{c}{\textbf{w/ loop}} & \multirow{2}{*}{$\boldsymbol{\Delta}$\textbf{PSNR}} \\
\cmidrule(lr){2-2} \cmidrule(lr){3-4}
& $K\!=\!0$ & $K\!=\!0$ & $K\!=\!2$ & \\
\midrule
400 & 25.73 & 25.75 & 25.87 & +0.12 {\scriptsize[0.11, 0.13]} \\
800 & 25.75 & 25.77 & 25.94 & +0.17 {\scriptsize[0.15, 0.19]} \\
1200 & 25.53 & 25.72 & 25.91 & +0.19 {\scriptsize[0.17, 0.21]} \\
1600 & 25.72 & 25.78 & 25.98 & +0.19 {\scriptsize[0.17, 0.21]} \\
2000 & 25.75 & 25.61 & 25.86 & +0.25 {\scriptsize[0.23, 0.28]} \\
2400 & 25.79 & 25.77 & 26.00 & +0.23 {\scriptsize[0.21, 0.26]} \\
2800 & 25.71 & 25.75 & 26.01 & +0.26 {\scriptsize[0.23, 0.28]} \\
3000 & 25.72 & 25.75 & 26.01 & +0.26 {\scriptsize[0.23, 0.28]} \\
\midrule
Avg. & 25.74 & 25.76 & 26.01 & +0.25 {\scriptsize[0.22, 0.27]} \\
\bottomrule
\end{tabular}
\label{tab:ablation-training}
\end{table}

\paragraph{Gain of the loop.}
In \cref{fig:ablation-training} (bottom), the final output with $K\!=\!2$ of the model trained with the loop exceeds its single pass by 0.12\,dB at step 400. This gain grows to about 0.25\,dB from step 2000 on, and its 95\% confidence interval excludes zero at every checkpoint. The final output is also better than the single pass in at least 137 of the 140 scenes at every checkpoint. Over the last three checkpoints, the single pass trained with the loop is only 0.01\,dB higher than that trained without it. The final output of LoopT\textsuperscript{3} thus exceeds the model trained without the loop mainly through the gain of the loop, by 0.26\,dB and in all 140 scenes.

\paragraph{Summary.}
Leave-one-out residuals are the key to the gain of the loop, since removing or shuffling them makes the loop lower PSNR in every scene. The free offsets add a small but consistent improvement on top of this gain. In the controlled training ablation, the gain of the loop grows from 0.12 to about 0.25\,dB during training. By the end of training, LoopT\textsuperscript{3} outperforms the model trained without the loop by 0.26\,dB in all 140 scenes, mainly through this gain.

\section{Limitations and Future Work}
\label{sec:suppl-limitations}

\paragraph{Limitations.}
Two limitations remain. The leave-one-out rendering is the only step whose cost grows faster than linearly with the number of views, although it takes 9\% of the inference time with 64 views. The gain from restored views is also bounded by the diffusion model, since no captured view can check the restorations in unobserved regions.

\paragraph{Future work.}
LoopT\textsuperscript{3} treats feed-forward reconstruction as solving an optimization problem with a learned optimizer, which suggests several directions for future work. The residuals could decide when to stop, so that easy scenes stop after one loop while hard scenes run more loops. Other measurements such as sensor depth or sparse points from structure from motion could enter the loop as additional residuals. Restoration and reconstruction could also alternate for several rounds, so that each model corrects the errors of the other. The diffusion model could then be conditioned on the residuals to focus on regions that the captured views leave uncertain, instead of restoring every pixel.

\end{document}